\documentclass[11pt]{article}

\usepackage[preprint]{acl}

\usepackage{times}
\usepackage{latexsym}

\usepackage[T1]{fontenc}

\usepackage[utf8]{inputenc}

\usepackage{microtype}

\usepackage{inconsolata}

\usepackage{graphicx}

\usepackage{amsmath}
\usepackage{amssymb}
\usepackage{booktabs}
\usepackage[table]{xcolor}
\usepackage{fvextra}
\usepackage{needspace}
\usepackage{xurl}
\usepackage{array}
\usepackage{afterpage}
\usepackage{fontawesome5}



\newcommand{\fixtab}[1]{\renewcommand{\thetable}{#1}}
\newcommand{\fixfig}[1]{\renewcommand{\thefigure}{#1}}

\title{PATHOS: Evaluating Emotional Narration in LLM-Generated \\ Long-Form News}

\author{
  \textbf{Yushan Wei\textsuperscript{1}},
  \textbf{Yimeng Chen\textsuperscript{2,*}},
  \textbf{Jen-tse Huang\textsuperscript{3}},
  \textbf{J\"urgen Schmidhuber\textsuperscript{2}}
\\
  \textsuperscript{1}Shanghai International Studies University \quad
  \textsuperscript{2}Center of Excellence for Generative AI, KAUST
\\
  \textsuperscript{3}Johns Hopkins University
\\
  \small{\textsuperscript{*}\textbf{Correspondence:} \href{mailto:yimeng.chen@kaust.edu.sa}{yimeng.chen@kaust.edu.sa}}
\\
  \small{\href{https://pathos-benchmark.github.io}{\faGlobe\ \textbf{Project Page}} \qquad
  \href{https://github.com/pathos-benchmark/pathos}{\faGithub\ \textbf{Code}} \qquad
  \href{https://huggingface.co/datasets/pathos-benchmark/pathos}{\faDatabase\ \textbf{Dataset}}}
}

\begin{document}
\maketitle
\begin{abstract}
As large language models (LLMs) become embedded across news production and distribution, including writing, editing, agentic journalism, and recommendation systems, they increasingly shape the emotional framing through which news influences public perception and interpretation.
We introduce PATHOS, which evaluates emotional narrative in long-form LLM-generated news by combining a controlled, event-matched news corpus and generation protocol, a two-track affective evaluation framework, and segment- and article-level narrative measures.
We evaluate six frontier LLMs across nine news topics and two information conditions, comparing 1,080 generated articles with 90 human-written references.
Results show that LLM-generated news positions its reader at a greater emotional distance from the reported event than human reporting, with GPT-5.4 the most distant and Qwen3-Max the closest. LLMs also shift arousal peaks earlier in the article and draw on fewer dominant-emotion categories, but these differences in emotion dynamics are model-specific, with GPT-5.4 showing the strongest categorical narrowing.
A factual-enrichment ablation reduces reader emotional distance but leaves the structure of emotion dynamics largely unchanged.
These findings argue for treating emotional narrative as a first-class dimension in the evaluation and design of LLM-mediated news systems, particularly in how such systems position readers toward reported events.

\end{abstract}

\section{Introduction}
\label{sec:1}

Large language models now write, edit and recommend news. RuntimeWire's AI agents recently drafted, fact-checked and published a report on an OpenAI disclosure at Black Hat more than three hours before WIRED, with no reporter on site \citep{knibbs2026}, and newsrooms are moving LLMs deeper into their workflows \citep{cools2024,simon2025}. A news article does more than deliver facts: how it narrates an event shapes how readers interpret the event, judge its significance and relate to the people involved \citep{fang2024,yoo2025,tohidi2025}. Evaluations of LLM-generated news have concentrated on factuality, detectability and political or stylistic bias \citep{kumarage2023,fang2024,yoo2025,tohidi2025,ansari2026}; its emotional narration, through which much of this influence operates and which a newsroom pipeline or a recommendation agent would need to read, has no comparable evaluation.

\begin{figure*}[t]
\centering
\includegraphics[width=\textwidth]{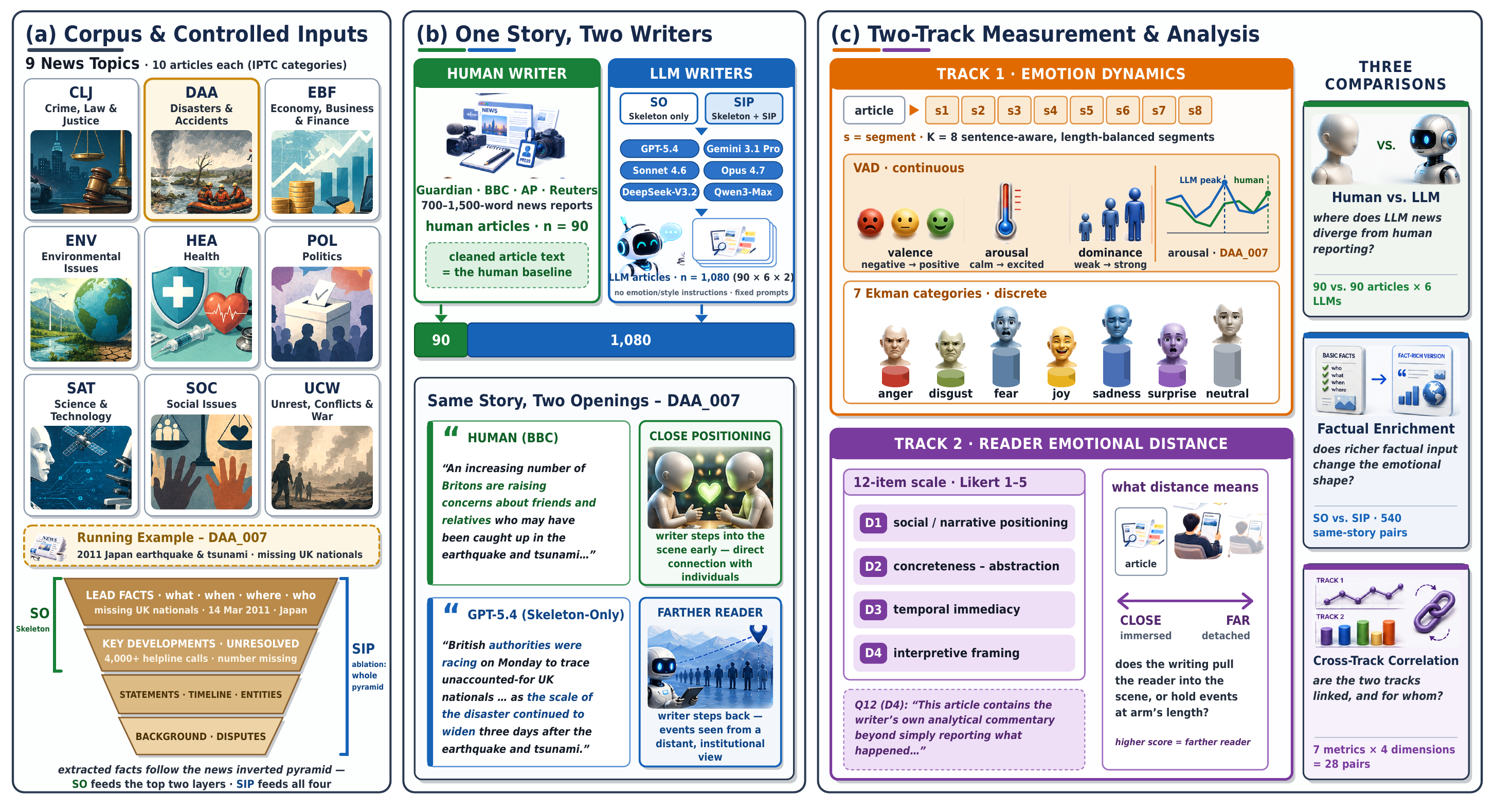}
\caption{PATHOS overview: (a) a human reference corpus with Event Skeleton and SIP extraction; (b) generation by six LLMs under Skeleton-Only and Skeleton-Plus-SIP; (c) two-track scoring and the three comparisons.}
\label{fig:overview}
\end{figure*}

We study emotional narrative in two aspects: how emotion of varying intensity and category unfolds across an article (emotion dynamics), and the affective position the writing constructs for its reader (reader emotional distance). The two are complementary. The first belongs to the tradition of emotion arcs, which follow what emotion a text carries and how it moves \citep{reagan2016,teodorescu2023}, the second to psychological distance and Construal Level Theory, which ask how near the text stands its reader to the event \citep{bullough1912,trope2010}. An article can be emotionally eventful yet hold its reader at arm's length. What is known about either aspect in LLM text comes from short or non-news material. Emotion resources are anchored in tweets, comments and sentence-level corpora (\S\ref{sec:2}), emotion-trajectory methods were developed for fiction and dialogue \citep{reagan2016,ohman2024,hipson2021}, and studies of LLM-generated text report emotional narrowing and lexical--syntactic gaps as aggregate labels \citep{tian2024,wang2025,munozortiz2024}. It is therefore not known whether an LLM builds an emotional arc across a thousand-word report as a reporter does, where it places its reader relative to the event, or whether the answer depends on the model or on the facts it is given.

Two obstacles stand in the way. The first is the measure: no existing method follows emotion segment by segment through a long article and, in the same framework, characterizes the reader position the article constructs. The second is the testbed: articles about different events, or written from different information, differ in their emotional material before any difference in narration, so comparisons across models and between human and LLM news are interpretable only when the articles share their event and their facts, a pairing that no existing emotion benchmark or LLM-news corpus provides. Evaluating emotional narration in long-form LLM news therefore needs a multidimensional evaluation framework and a controlled, event-matched corpus together.

PATHOS provides both (Figure~\ref{fig:overview}). Its name is the classical term for the appeal to an audience's emotions, which a news report makes by how it narrates the event. Its corpus pairs 90 human-written reference articles, ten in each of nine news topics, with 1,080 articles that six frontier LLMs wrote from facts extracted from those references under a fixed generation protocol (\S\ref{sec:3}). The two generation conditions differ only in factual input: a Skeleton-Only condition supplies the lead facts of the event, and a Skeleton-Plus-SIP condition adds the reporting material available to the journalist. Its evaluation framework scores every article on two tracks (\S\ref{sec:4}). The Emotion Dynamics track follows valence, arousal and dominance and seven Ekman-derived categories across eight sentence-aware segments and summarizes each article by its variability, peak position and dominant-emotion diversity; the Reader Emotional Distance track rates each article on twelve items over social/narrative positioning, concreteness--abstraction, temporal immediacy and interpretive framing. Both tracks are scored by three LLM raters from different model families, checked against BERT classifiers and human annotators, and both describe properties of the text rather than readers' felt emotion or the quality of the writing.

Applied to the six models, the framework yields three findings. First, emotion dynamics are model-specific. Every LLM draws on fewer dominant-emotion categories than human reporting and places its arousal peak earlier, and five of the six vary less in valence and arousal within an article, but the size of these effects depends on the model: category narrowing is strong and significant for GPT-5.4 and Opus 4.7, weaker but still significant for Sonnet 4.6, and small for DeepSeek-V3.2 and Qwen3-Max. Second, reader distance is uniform: every LLM holds readers farther than human reporting on all four dimensions, with interpretive framing the largest gap under every model and every rater. Third, the two layers respond differently to information: adding the reporting material moves reader distance toward human values on all four dimensions but changes no emotion-dynamics metric significantly. Emotion dynamics and reader distance also vary together more often in LLM news than in human news, a pattern we report as a secondary finding (\S\ref{sec:5.4}). Our contributions are (1) a controlled, event-matched corpus and generation protocol for long-form news; (2) a two-track evaluation framework that characterizes emotion dynamics and reader emotional distance at the document level; and (3) a systematic evaluation of six frontier LLMs. The generated articles, structured inputs, prompts, scores, call ledgers and analysis code accompany this submission and are available in an anonymized OSF project, and the human corpus is released as a manifest (Appendix~\ref{app:J}).

\section{Related Work}
\label{sec:2}

\paragraph{Emotion representation, arcs, and dynamics.}
Narrative is organized by emotion systems \citep{hogan2011}. Emotion in text is represented dimensionally \citep{osgood1957,mehrabian1974,russell1980}, as in the NRC VAD Lexicon \citep{mohammad2018a} and EmoBank \citep{buechel2017}, or categorically \citep{ekman1992,plutchik1980}, as in GoEmotions \citep{demszky2020} and SemEval Affect-in-Tweets \citep{mohammad2018b}. We combine both, following \citet{kim2019}. We describe emotion with valence, arousal and dominance because continuous scores can be followed from one segment to the next, and we use Ekman's six basic emotions with a neutral class because GoEmotions maps its fine-grained labels onto these categories, which gives the raters a clear definition of each category and allows classifiers trained on GoEmotions to check the LLM raters (Appendix~\ref{app:F.1}). Emotion has also been modelled as a trajectory across a text \citep{vonnegut1981,jockers2015,reagan2016,teodorescu2023,hipson2021,kuppens2010}, and such tools find LLM text emotionally narrower than human writing \citep{tian2024,wang2025}; a full news article's document-level trajectory is rarely their unit of analysis \citep{plaza2024,koufakou2025}.

\paragraph{Psychological distance in text.}
Psychological distance originates with \citeauthor{bullough1912} (\citeyear{bullough1912}; see also \citealp{cupchik2002}) and is formalized by Construal Level Theory \citep{trope2010}. The theory holds that an event represented abstractly is experienced as distant and an event represented concretely as near. We use it because it divides the idea of distance into dimensions that correspond to recognizable choices in news writing, such as through whom an event is told, how concretely, and with how much interpretation, whereas word-level lexicon measures mainly capture concreteness. Psychological distance has been measured with lexicon-based features \citep{snefjella2015,brysbaert2014,bhatia2016,tausczik2010,boyd2022,nook2017,nook2022} and, more recently, with LLMs directly, in therapy transcripts \citep{abdou2025} and LLM-written stories \citep{harelcanada2024}; our reader-distance track extends the latter line to news with a Likert scale completed by independent LLM respondents.

\paragraph{LLM-as-judge/respondent and LLM news evaluation.}
LLM judges have been shown to be reliable and have been developed into form-filling and reader-aware evaluators \citep{zheng2023,liu2023,chhun2024,marco2025}, and LLM respondents complete surveys and questionnaires in subgroup-aligned ways \citep{argyle2023,rosenman2024}. Evaluation of LLM news has expanded beyond factuality \citep{tian2024,fang2024} to AI-news detection \citep{kumarage2023}, linguistic contrasts with human news \citep{munozortiz2024} and political and stylistic bias \citep{yoo2025,tohidi2025,ansari2026}. These evaluations do not follow emotion through the course of an LLM news article or ask where the article places its reader, and evaluation of long-form generation itself has concentrated on factuality, instruction following and length \citep{min2023,tan2024,pham2024,wei2024,bai2025}, not on how emotion is narrated across a text. PATHOS is designed to serve both. Multiple LLMs write the same stories as human reporters from the extracted facts of one reference article, and every measure is taken over the whole article.

\section{The PATHOS Corpus and Generation Protocol}
\label{sec:3}

The corpus is built so that a difference between human and LLM articles, or between two models, reflects the writing rather than the story. Every LLM article is therefore written from facts extracted from one human reference article, which holds the event and its facts constant while the writer varies. Section~\ref{sec:3.1} describes the human reference articles and Section~\ref{sec:3.2} the models and the generation protocol, which together yield 1,170 articles (Figure~\ref{fig:overview}).

\subsection{Human Reference Corpus}
\label{sec:3.1}
The reference corpus contains 90 human-written articles from four English-language outlets---the Associated Press, BBC News, The Guardian, and Reuters---evenly distributed over nine topics (10 per topic; Table~\ref{tab:corpus}), so that the emotional material that comes with a subject is represented in equal measure and no single house style dominates the human baseline. Candidates were collected and filtered by scripts, screened against a written per-topic manual (Appendix~\ref{app:A.2}), and cleaned of non-news material in a dual-judge pass reviewed by the authors (Appendix~\ref{app:A.4}). Appendices A.5, A.6 and B.2 check that the results do not depend on the outlet, on the two same-event pairs or on the eight reference articles shorter than the generation prompt's 800-word floor.

\subsection{LLMs Evaluated and Generation Protocol}
\label{sec:3.2}
We evaluate six frontier LLMs from five providers---GPT-5.4 (OpenAI), Gemini 3.1 Pro (Google), DeepSeek-V3.2 (DeepSeek), Claude Sonnet 4.6 and Claude Opus 4.7 (Anthropic), and Qwen3-Max (Alibaba)---each writing from each of the 90 reference articles under both conditions (1,080 articles; Appendix~\ref{app:B}). The models write from extracted facts rather than from the reference text, so that they narrate an event rather than rewrite an article. The human--LLM comparisons in \S\ref{sec:5} are therefore comparisons between a reporter's article and articles written from the facts of the same event. For each reference article, GPT-5.4 extracts two structured artifacts, the Event Skeleton, the lead-layer facts of the event with no writing-style information, and the Shared Information Package (SIP), the body-layer reporting material (Appendix~\ref{app:A.3}); two further LLMs reviewed the extractions, and the authors checked every outcome (Appendix~\ref{app:A.4}). The two layers name kinds of information, the core facts of an event and its supporting material, and not positions in an article. The generation prompt presents the Skeleton as event information and marks no fact as belonging to the lead (Appendix~\ref{app:B.1}). Appendix~\ref{app:B.8} lists every model used in this work and its role. The Skeleton-Only (SO) condition supplies the Event Skeleton alone and serves as the primary condition, because it shows what a model makes of the bare facts of an event; Skeleton-Plus-SIP adds the full SIP as the ablation that asks how much of a model's narration answers to the information it is given, and the two conditions are matched on everything except the information block (Appendix~\ref{app:B}). Decoding conditions are not identical across the six models. Temperature is 0.7 for five of them and the provider default for Claude Opus 4.7, whose API accepts no temperature parameter, and Gemini 3.1 Pro generates with thinking enabled because it cannot be switched off (Appendix~\ref{app:B.2}). Appendices F.4--F.6 check that the Skeleton passes on the facts of the event rather than how the reporter wrote them, that the thinking of Gemini 3.1 Pro changes no metric significantly, and that one article per model and condition suffices for the corpus-level comparisons.

\section{Evaluation Framework}
\label{sec:4}

The two aspects of emotional narrative call for different instruments. Emotion dynamics is a property of the course of the text, so it is measured segment by segment and summarized by how emotion varies, where it peaks and how many categories it draws on (\S\ref{sec:4.1}), whereas reader distance is a property of the article as a whole, so it is measured by a questionnaire answered after reading the complete article (\S\ref{sec:4.2}). Both tracks are scored by the same three LLM raters from three model families, GPT-5.4, Claude Sonnet 4.6 and DeepSeek V4 Pro, so that no one family's reading of emotion sets the measurement (Appendix~\ref{app:C.3}). Because the raters are themselves LLMs, \S\ref{sec:4.3} validates the headline results against human readers. The human--LLM and SO-versus-SIP tests are paired by reference article and FDR-corrected within each test family, with Cohen's d and $d_z$ as effect sizes (Appendix~\ref{app:G}).

\subsection{Emotion Dynamics}
\label{sec:4.1}
Each article is partitioned into $K = 8$ sentence-aware segments of approximately equal length by a deterministic procedure (Appendix~\ref{app:C.1}), a granularity that keeps segments near 100 words, the range over which segment-level emotion scoring is reliable \citep{teodorescu2023}. A finer grid of $K = 16$ leaves the direction of the human--LLM differences unchanged (Appendix~\ref{app:F.2}). Each of the three raters scores each segment independently, returning valence (V), arousal (A), and dominance (D) on a continuous [0,1] scale with 0.5 as neutral \citep{mehrabian1974,mehrabian1996}, and an uncalibrated multi-label score in [0,1] for each of seven Ekman categories \citep{ekman1992}, each operationalized by its constituent GoEmotions fine-grained emotions \citep[][Table~\ref{tab:goemotions}]{demszky2020}. Consensus scores are the arithmetic means of the three raters (Appendix~\ref{app:C.2}). Three kinds of evidence support the reliability of these scores. The three raters agree closely with one another. The reliability of their averaged score, ICC(2,k), is at least 0.93 for valence, arousal and dominance and at least 0.81 for each of the seven categories, and a rater asked to score the same segment five times moves by less than 0.03 on average (Appendix~\ref{app:C.4}). Two GoEmotions classifiers that involve no LLM reproduce the direction of all six human--LLM entropy gaps (Appendix~\ref{app:F.1}). Human readers recognize the high-arousal passages and the wider range of emotions that the scores identify (\S\ref{sec:4.3}).

From the per-segment consensus series we compute seven article-level metrics: peak position and variability for each VAD dimension $X \in \{V, A, D\}$, and categorical diversity (emotional entropy). Peak position is the index of the highest-scoring segment divided by $K$, and variability is the standard deviation of the $K$ segment scores (Appendix~\ref{app:C.5} gives the formulas, and Table~\ref{tab:metricref} summarizes how each measure of the two tracks is read). With $c_k = \arg\max_c s_{k,c}$ the dominant category of segment k and $f_c$ the share of the K segments whose dominant category is c, emotional entropy is the Shannon entropy \citep{shannon1948} of the distribution of the eight dominant categories over $\mathcal{C}$, ranging at $K = 8$ from 0 to 2.75 bits (Appendix~\ref{app:C.5}).

\subsection{Reader Emotional Distance}
\label{sec:4.2}
Reader emotional distance is the position that an article's writing constructs for its reader relative to the reported event. The notion goes back to \citeposs{bullough1912} psychical distance and, in the craft of narrative, to \citeposs{gardner1983} psychic distance, the distance between the reader and the events told, which a writer sets through choices of wording. We call it emotional because psychological distance lowers the intensity with which an event is felt \citep{williams2014}. The track scores these choices in the text and does not measure what readers report feeling. We adapt Construal Level Theory \citep[\S\ref{sec:2};][]{trope2010} to news discourse and score four dimensions, Social/Narrative Positioning, Concreteness--Abstraction, Temporal Immediacy, and Interpretive Framing (definitions and the exclusion of the spatial dimension in Appendix~\ref{app:D.1}). The scale has three items per dimension on a 1--5 Likert format (higher = greater distance), and a dimension score is the mean of its three items. Eight items were written for the news setting and four adapt existing engagement, transportation and distance scales \citep[][Appendix~\ref{app:D.1}]{busselle2009,green2000,spence2012}. Each rater reads the complete article and answers all twelve items three times; the per-item median is the rater's score, and the three raters are averaged per article and dimension (Appendix~\ref{app:D.3}).

\subsection{Human Validation}
\label{sec:4.3}
To validate the machine scores against human judgment, we ran four blinded forced-choice studies, one for each headline result (Table~\ref{tab:validationdesign}), with seven annotators and four independent judgments per task (112 tasks, 448 judgments). Each study hides sources, models, conditions and scores, counterbalances the A/B assignment, and asks which side shows the property in question (Appendix~\ref{app:E.1}). The majority of the four readers agreed with the machine scores on 84\% of the 204 task--dimension cells of Study 1, 73\% of the 60 cells of Study 2, whose two articles come from the same model and skeleton, 94\% of the 17 article tasks of Study 3 and 86\% of the 28 pairs of Study 4, with 2:2 ties counted as disagreement, and individual judgments agreed on 82\%, 74\%, 85\% and 81\%, each above chance when the task is taken as the unit (p $\leq$ 0.002; Appendix~\ref{app:E.5}). Studies 1 and 4 also asked which side read as AI-generated, and readers could tell. The majority named the LLM article on 92\% of the 36 human--LLM pairs of Study 1 and on every human--LLM pair of Study 4. In both studies the side readers took for AI-generated was the side they had judged farther from the reader (83--88\% of judgments across the four dimensions) or narrower in dominant emotion (87\%). The two judgments are closely associated, and the association can run in either direction. Study 2 is free of this ambiguity, since both articles come from the same model and Skeleton and no question about authorship is asked, and readers still chose the article that the scores place farther in 74\% of judgments.

\section{Results}
\label{sec:5}

\begin{figure*}[t]
\centering
\includegraphics[width=\textwidth]{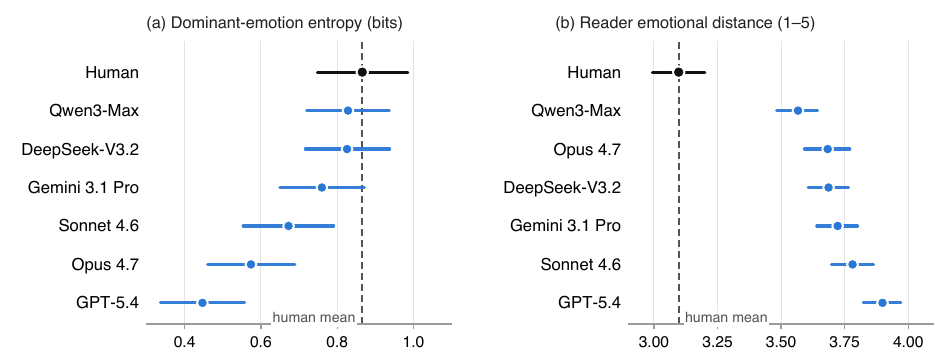}
\caption{Source means over 90 Skeleton-Only articles with 95\% bootstrap intervals (dashed line: human mean): (a) dominant-emotion entropy; (b) reader emotional distance, the mean of the four dimensions.}
\label{fig:headline}
\end{figure*}

With the corpus of \S\ref{sec:3} and the measures of \S\ref{sec:4}, we first ask how LLM news departs from human reporting in the course of its emotion (\S\ref{sec:5.1}--5.2) and in where it places its reader (\S\ref{sec:5.3}), then whether the two layers vary together (\S\ref{sec:5.4}) and which of them responds to the facts a model is given (\S\ref{sec:5.5}), and close with one pair of articles behind the averages (\S\ref{sec:5.6}). Sections~\ref{sec:5.1}--\ref{sec:5.4} use the Skeleton-Only condition, so that differences reflect the model's own narration of the lead facts. Figure~\ref{fig:headline} previews the two headline contrasts: every LLM falls below human on dominant-emotion entropy and above human on reader emotional distance.

\subsection{Amplitude Flattening and Front-Loaded Arousal Peaks}
\label{sec:5.1}

Most LLMs flatten the emotional amplitude of an article, and the degree depends on the model (Table~\ref{tab:main-dynamics}). Five of the six models vary significantly less than human reporting in both valence and arousal, and GPT-5.4 is the flattest on all three dimensions (d = $-$0.69 to $-$0.95). Gemini 3.1 Pro is the exception. It does not differ from human on valence or arousal and varies more than human on dominance (d = +0.43).

\begin{table*}[t]
\centering
\footnotesize
\setlength{\tabcolsep}{3pt}
\resizebox{\textwidth}{!}{%
\begin{tabular}{lccccccc}
\toprule
Metric & Human & GPT-5.4 & Opus 4.7 & Sonnet 4.6 & Gemini 3.1 Pro & DeepSeek-V3.2 & Qwen3-Max \\
\midrule
Dominant-emotion entropy & 0.866 & \textbf{0.447 ($-$0.76)} & \textbf{0.574 ($-$0.52)} & \textbf{0.672 ($-$0.33)} & 0.760 ($-$0.19) & 0.826 ($-$0.07) & 0.828 ($-$0.07) \\
\midrule
Variability, valence & 0.098 & \textbf{0.066 ($-$0.95)} & \textbf{0.079 ($-$0.51)} & \textbf{0.076 ($-$0.64)} & 0.094 ($-$0.09) & \textbf{0.086 ($-$0.32)} & \textbf{0.085 ($-$0.35)} \\
Variability, arousal & 0.080 & \textbf{0.060 ($-$0.90)} & \textbf{0.073 ($-$0.32)} & \textbf{0.073 ($-$0.31)} & 0.077 ($-$0.14) & \textbf{0.073 ($-$0.32)} & \textbf{0.072 ($-$0.32)} \\
Variability, dominance & 0.092 & \textbf{0.071 ($-$0.69)} & \textbf{0.085 ($-$0.22)} & 0.086 ($-$0.17) & \textbf{0.108 (+0.43)} & 0.095 (+0.08) & 0.092 ($-$0.00) \\
\midrule
Peak position, valence & 0.617 & 0.568 ($-$0.18) & 0.564 ($-$0.19) & \textbf{0.540 ($-$0.27)} & 0.578 ($-$0.15) & 0.593 ($-$0.09) & 0.597 ($-$0.07) \\
Peak position, arousal & 0.468 & \textbf{0.339 ($-$0.44)} & \textbf{0.365 ($-$0.34)} & \textbf{0.301 ($-$0.57)} & \textbf{0.368 ($-$0.33)} & 0.392 ($-$0.25) & 0.408 ($-$0.19) \\
Peak position, dominance & 0.585 & \textbf{0.472 ($-$0.38)} & \textbf{0.494 ($-$0.33)} & \textbf{0.458 ($-$0.46)} & 0.521 ($-$0.23) & \textbf{0.451 ($-$0.49)} & \textbf{0.489 ($-$0.34)} \\
\bottomrule
\end{tabular}%
}
\caption{Emotion Dynamics under Skeleton-Only. Each cell gives the mean of the metric over the 90 articles of a source, with Cohen's d of the LLM against the human articles in parentheses. Bold marks a difference that is significant in the paired test on per-reference differences (q $<$ 0.05). Details are in Table~\ref{tab:track1}.}
\label{tab:main-dynamics}
\end{table*}

\begin{figure*}[t]
\centering
\includegraphics[width=\textwidth]{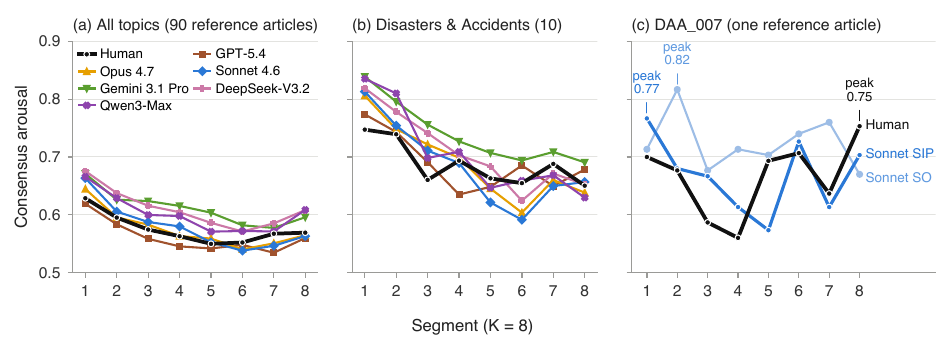}
\caption{Consensus arousal by segment, averaged over articles, for the human corpus (thick black) and each LLM under Skeleton-Only (one color per model, as in the legend): (a) all topics; (b) Disasters and Accidents; (c) DAA\_007, the human article against Sonnet 4.6 under Skeleton-Plus-SIP (dark blue) and Skeleton-Only (light blue).}
\label{fig:arcs}
\end{figure*}

The arousal peak moves toward the front of the article, most sharply on disaster news. All six LLMs place their highest-arousal segment earlier than the human mean position of 0.47, four of them significantly (GPT-5.4, Opus 4.7, Sonnet 4.6 and Gemini 3.1 Pro; Table~\ref{tab:main-dynamics}). The most consistent difference is in how often the peak comes late. About a quarter of the human articles (26\%) reach their highest arousal in one of the last two of the eight segments, against 4\% to 13\% of each LLM's articles, a difference that is significant for all six models (Appendix~\ref{app:H.7}). The shift is topic-driven: on Disasters and Accidents, every LLM's mean peak position lies between 0.15 and 0.20, that is, between segments 1 and 2, against a human mean of 0.53 (a mean difference of $-$0.35; robust to the removal of the topic's same-event and pre-2025 articles, Appendix~\ref{app:A.6}), whereas on most other topics the gap is small (Appendices G.2 and H.2). Figure~\ref{fig:arcs} shows the shape behind these numbers, with DAA\_007 in panel (c).

\subsection{Graded Narrowing of Dominant-Emotion Categories}
\label{sec:5.2}

Every LLM draws on fewer dominant-emotion categories than human reporters, and the models differ from one another more than the most diverse of them differs from human. Human articles average 0.866 bits of dominant-emotion entropy (\S\ref{sec:4.1}), and every LLM scores lower: GPT-5.4 sits at the bottom with 0.447 bits and DeepSeek-V3.2 and Qwen3-Max are nearly tied at the top (0.826, 0.828; Figure~\ref{fig:headline}a; see Appendix~\ref{app:F.6} for later redrafts of Qwen3-Max), with GPT-5.4, Opus 4.7 and Sonnet 4.6 significantly below human and the other three only directionally (Table~\ref{tab:main-dynamics}). The narrowing is not only a matter of more neutral segments. These three models also use fewer non-neutral categories, with 0.68, 0.89 and 1.03 distinct non-neutral dominant categories per article against 1.40 for human reporting (Appendix~\ref{app:H.7}). The distance from the most diverse LLM to human is 0.04 bits, and the distance from Qwen3-Max down to GPT-5.4 is 0.38 bits, about ten times larger: for dominant-emotion diversity, which LLM writes the article matters more than whether an LLM writes it. The narrowing concentrates on Politics, the single most compressed topic for every LLM, and fades or reverses on Health and on Disasters and Accidents (Appendix~\ref{app:H.2}).

\subsection{A Uniform Gap in Reader Emotional Distance}
\label{sec:5.3}

LLM news holds the reader at a greater emotional distance than human news, on every dimension and every topic. All 12 within-rater tests, which compare each reference article with the mean of the six articles written from it (Appendix~\ref{app:G.2}), are significant at q $<$ 0.001, with $d_z$ from 0.73 to 1.88, and every one of the six models scores significantly above human on each of the four dimensions, with d from +0.52 to +1.78 (Table~\ref{tab:main-distance}). Interpretive framing carries the largest gap for every model (d = +1.15 to +1.78), social/narrative positioning the smallest (+0.52 to +1.02), and the gap is positive on all nine topics (Appendix~\ref{app:H.4}). No rater favors its own model, and when each model is scored only by the raters outside its family, all 24 gaps remain significant, with GPT-5.4 still the most distant model and Qwen3-Max the closest (Appendix~\ref{app:F.3}). The framing gap is not produced by the wording of the generation prompt. The prompt allows the text to be reported, analytical or explanatory, and in an ablation on 18 reference articles with Qwen3-Max, removing this permission lowers interpretive framing by about one sixth of its gap to the human articles. Only an explicit instruction not to interpret removes most of the gap (Appendix~\ref{app:F.7}).

\begin{table*}[t]
\centering
\footnotesize
\ifdefined\hlw\else\newlength{\hlw}\fi
\settowidth{\hlw}{\textbf{4.27 (+1.78)}}\settowidth{\dimen0}{\textbf{3.99 (+1.28)}}\ifdim\dimen0>\hlw\setlength{\hlw}{\dimen0}\fi\settowidth{\dimen0}{\textbf{4.19 (+1.64)}}\ifdim\dimen0>\hlw\setlength{\hlw}{\dimen0}\fi\settowidth{\dimen0}{\textbf{3.96 (+1.23)}}\ifdim\dimen0>\hlw\setlength{\hlw}{\dimen0}\fi\settowidth{\dimen0}{\textbf{4.21 (+1.75)}}\ifdim\dimen0>\hlw\setlength{\hlw}{\dimen0}\fi\settowidth{\dimen0}{\textbf{3.87 (+1.15)}}\ifdim\dimen0>\hlw\setlength{\hlw}{\dimen0}\fi\addtolength{\hlw}{1pt}
\def\hlall{\textbf{4.27 (+1.78)}\textbf{3.99 (+1.28)}\textbf{4.19 (+1.64)}\textbf{3.96 (+1.23)}\textbf{4.21 (+1.75)}\textbf{3.87 (+1.15)}\textbf{53\%}}
\setlength{\fboxsep}{0.5pt}
\setlength{\tabcolsep}{3pt}
\begin{tabular}{l>{\centering\arraybackslash}p{0.15\linewidth}>{\centering\arraybackslash}p{0.15\linewidth}>{\centering\arraybackslash}p{0.15\linewidth}>{\centering\arraybackslash}p{0.15\linewidth}r}
\toprule
Source & Social/\allowbreak narrative positioning & Concreteness–\allowbreak abstraction & Temporal immediacy & Interpretive framing & Overall \\
\midrule
GPT-5.4 & 3.89 (+1.02) & 3.85 (+1.46) & 3.58 (+1.28) & \smash{\colorbox{gray!20}{\makebox[\hlw][c]{\textbf{4.27 (+1.78)}\vphantom{\hlall}}}} & 3.90 \\
Opus 4.7 & 3.68 (+0.70) & 3.60 (+0.97) & 3.47 (+0.98) & \smash{\colorbox{gray!20}{\makebox[\hlw][c]{\textbf{3.99 (+1.28)}\vphantom{\hlall}}}} & 3.68 \\
Sonnet 4.6 & 3.70 (+0.72) & 3.67 (+1.13) & 3.57 (+1.26) & \smash{\colorbox{gray!20}{\makebox[\hlw][c]{\textbf{4.19 (+1.64)}\vphantom{\hlall}}}} & 3.78 \\
Gemini 3.1 Pro & 3.76 (+0.82) & 3.69 (+1.17) & 3.48 (+1.02) & \smash{\colorbox{gray!20}{\makebox[\hlw][c]{\textbf{3.96 (+1.23)}\vphantom{\hlall}}}} & 3.72 \\
DeepSeek-V3.2 & 3.58 (+0.57) & 3.61 (+1.02) & 3.33 (+0.67) & \smash{\colorbox{gray!20}{\makebox[\hlw][c]{\textbf{4.21 (+1.75)}\vphantom{\hlall}}}} & 3.69 \\
Qwen3-Max & 3.54 (+0.52) & 3.57 (+0.94) & 3.29 (+0.53) & \smash{\colorbox{gray!20}{\makebox[\hlw][c]{\textbf{3.87 (+1.15)}\vphantom{\hlall}}}} & 3.57 \\
\midrule
Human & 3.14 & 3.04 & 3.09 & 3.11 & 3.10 \\
\midrule
\shortstack[l]{All six LLMs,\\Skeleton-Only} & 3.69 & 3.67 & 3.45 & 4.08 & 3.72 \\
\shortstack[l]{All six LLMs,\\Skeleton-Plus-SIP} & 3.40 & 3.48 & 3.39 & 3.81 & 3.52 \\
\shortstack[l]{Gap to human closed\\by enrichment} & \smash{\colorbox{gray!20}{\makebox[\hlw][c]{\textbf{53\%}\vphantom{\hlall}}}} & 30\% & 18\% & 28\% & 33\% \\
\bottomrule
\end{tabular}
\caption{Skeleton-Only reader-distance means (1–5, higher = farther) with Cohen's d vs. human in parentheses, computed on article-level scores averaged over the three raters (shaded: each model's largest gap; all 24 differences are significant in the paired test, q $<$ 0.001) and, below, means pooled over the six models under both conditions with the share of the gap to human that enrichment closes; details in Tables H4a and H5c.}
\label{tab:main-distance}
\end{table*}

The gap to human is larger than any difference among the models: on the 1--5 scale the human baseline is 3.10 and the six models span a narrow band from 3.57 (Qwen3-Max) to 3.90 (GPT-5.4), a spread of 0.33 that is smaller than the 0.47 separating even the closest model from human. The models also differ in how often they quote. Under Skeleton-Only, whose input contains no quotation of 25 characters or more, direct quotations appear in 2\% of GPT-5.4's articles and 8\% of Gemini 3.1 Pro's, in 37\% and 52\% of those by Sonnet 4.6 and Opus 4.7, and in 96\% and 98\% of those by DeepSeek-V3.2 and Qwen3-Max. Qwen3-Max's place as the closest model is related to its heavier use of direct quotation, one of the cues that the scale records, whereas GPT-5.4 is the most distant model however quotation is treated (Appendix~\ref{app:B.4}).

\subsection{Correlations Between Emotion Dynamics and Reader Distance}
\label{sec:5.4}

Emotion dynamics and reader distance are largely separate, and where they are related the link is more frequent in LLM text. For the 90 human articles, and separately for each LLM's 90 SO articles, we compute Spearman correlations between the seven emotion-dynamics metrics and the four distance dimensions (28 per source; Appendix~\ref{app:H.6}). No correlation exceeds $|\rho|$ = 0.39 in any source, which is why we report two tracks. The link found most often is that an article with a narrower range of dominant emotions also sits farther from its reader. After Benjamini--Hochberg correction within each source, no correlation is significant in the human corpus, against one to six in five of the six models (uncorrected counts are 3 against 4 to 8).

\subsection{Factual Enrichment Moves Reader Distance, Not Emotion Dynamics}
\label{sec:5.5}

Comparing each model's 90 SO articles with its 90 SIP articles (\S\ref{sec:3.2}) isolates what richer factual input changes. Emotion dynamics do not move: none of the 42 paired Wilcoxon tests is FDR-significant, and every effect lies within $d_z$ = $\pm$0.30 (Appendix~\ref{app:H.5}). Reader distance does move, toward the reader: with the three raters averaged, SIP articles score significantly lower than their SO counterparts on all four dimensions, and 11 of the 12 per-rater tests agree. The share of the SO gap to human that enrichment closes (Table~\ref{tab:main-distance}) is 53\% on social/narrative positioning but only 18--30\% on the other three dimensions, including 28\% on interpretive framing, the largest gap (Appendix~\ref{app:H.5}).

\subsection{Case Study}
\label{sec:5.6}

One paired case shows what the averages above look like inside a single article; a second case (Qwen3-Max, UCW\_007), in which enrichment moves temporal immediacy and social/narrative positioning but not interpretive framing, is in Appendix~\ref{app:I} with the excerpts behind both. We chose DAA\_007 below as an illustration, because the difference between the human article and the model article is easiest to see in it, and not as a typical case. Appendix~\ref{app:I.3} adds a case selected by a fixed rule as the article closest to the corpus averages, which shows the same contrast in a milder form.

\paragraph{Case A: front-loaded arousal peaks on Disasters and Accidents (Sonnet 4.6).}
Over the ten Disasters and Accidents reference articles, under SO its arousal peak lands in segment 1 eight times and in segment 2 twice, and under SIP all ten peaks land in segment 1 (Table~\ref{tab:caseA}). DAA\_007, a report on Britons caught up in the Japan earthquake and tsunami, shows the two shapes most clearly (Figure~\ref{fig:arcs}c; Table~\ref{tab:caseA}). The human article opens on anxious families and 4,000 helpline calls, sinks through procedural material---teams at airports, reassurance that the missing are often simply out of contact---rises on a mother's complaint that she waited three days for help, and reaches its maximum only in the final segment, where the death toll arrives: 1,596 confirmed, and a police warning that Miyagi alone ``could top 10,000''. The Event Skeleton gives Sonnet 4.6 that toll and that warning under both conditions, and under both the model spends them early. Its SIP article, the one quoted here, opens on ``a catastrophic earthquake and tsunami'' and rescuers ``picking through the wreckage'' and reports the toll within its first segment, which is also its arousal maximum, a level the article never regains. The same worst number comes last in the human report and within the first two segments of both model reports: the reporter builds toward it, and the model leads with it.

\section{Discussion}
\label{sec:6}

Emotion dynamics are a property of the model; reader distance is partly a property of the input. Emotion dynamics do not change with richer input (\S\ref{sec:5.5}) and shift with topic in the same direction for all six models (\S\ref{sec:5.1}--\S\ref{sec:5.2}), so they reflect how the model writes more than what it is told, whereas all four dimensions of reader distance move toward human values when facts are added, social/narrative positioning by about half of its gap and the other three by 18\% to 30\%, so that interpretive framing, the largest gap under every model, closes by less than a third.

Emotional narrowing differs by model, so results pooled across LLMs can mislead. Studies of homogenization in LLM writing \citep{tian2024,wang2025,padmakumar2024,anderson2024} examine single models or conditions, whereas our six models span 0.38 bits of dominant-emotion entropy, so statements about LLM homogenization should name the model.

The topic pattern, shared by six models from five providers, suggests conventions learned from news writing rather than behavior specific to any one model, a hypothesis we do not test here. Political coverage is where interpretive, stance-taking journalism has grown most \citep{salgado2012}; disaster coverage offers a dramatic scene that the models open on, whereas reporters, who also lead with the event as the inverted pyramid prescribes \citep{pottker2003,vandijk1988}, more often place their most intense passage later in the article.

The interpretive register does not go away with more facts, so pipelines need to measure it. Human reporters interpret too (Appendix~\ref{app:I}), so the difference is one of degree, but it is the largest of the four distance gaps under every model, added facts close less than a third of it, and the prompt accounts for only a small part of it (\S\ref{sec:5.3}). Where reporting ends and interpretation begins is debated within journalism itself \citep{schmidt2024}; for the pipelines of \S\ref{sec:1}, better inputs will not fix the register, so the interpretive overlay has to be measured per article and, where unwanted, edited.

\section{Conclusion}
\label{sec:7}

We presented PATHOS, an evaluation framework for emotional narration in long-form LLM-generated news that pairs a controlled, event-matched corpus with two measurement tracks, emotion dynamics and reader emotional distance. Three takeaways follow: emotional narrowing is graded and model-specific, so evaluations should report per model rather than pooling LLM text; greater reader distance is shared across models on all four dimensions, with interpretive framing the largest gap under every model; and richer facts move reader distance but not emotion dynamics, so the information a model is given shapes where it places the reader more than how it builds emotion.

\section*{Limitations}

We discuss eight limitations.

\paragraph{English-language Western news only.}
All 90 reference articles come from four English-language outlets, and all generations are in English. Conventions for reporter distance, official voice, and emotional register vary across languages and editorial cultures, and emotion-arc methods show cross-lingual variation \citep{teodorescu2023}. The human--LLM differences reported here should not be assumed to transfer to other settings.

\paragraph{Sample size at the topic level.}
The headline contrasts rest on 90 human vs. 90 per-LLM articles per metric (90 pairs per LLM in the enrichment ablation), but by-topic analyses subdivide the corpus into cells of 10 articles. Ten articles support an effect-size estimate, not a confirmatory test, so we report by-topic findings as patterns across cells, such as all six LLMs sharing the same two poles.

\paragraph{LLM raters as the measuring instrument.}
Both tracks are scored by LLM raters; two of the three, GPT-5.4 and Claude Sonnet 4.6, are themselves evaluated models, and the third, DeepSeek V4 Pro, shares a family with the evaluated DeepSeek-V3.2. GPT-5.4 additionally produced the extraction artifacts, which were then human-reviewed. We use three raters from different families, report inter-rater and within-rater reliability, and run a self-bias diagnostic and a cross-rater rank check, neither of which shows the pattern self-preference would produce. The overlap could also bear on the ordering of the models. When each model is scored only by the raters outside its family, every human--LLM gap remains significant, and GPT-5.4 remains the most distant model and Qwen3-Max the closest (Appendix~\ref{app:F.3}). An independent BERT cross-check on the emotion side reproduces the direction of every human--LLM entropy gap; magnitudes differ, as expected between a 28-class classifier and a 7-class rater. Most directly, \S\ref{sec:4.3} validates the headline results against human annotators.

\paragraph{Reader response.}
The distance track scores how a text positions its reader and does not measure readers' own responses, although the human studies show that readers recognize the textual properties it scores (\S\ref{sec:4.3}). How this textual distance relates to the involvement that readers report can be examined in future work with reader-response measures such as transportation or narrative-engagement scales.

\paragraph{Frontier models as a snapshot.}
The six LLMs reflect API behavior as of March--April 2026, and provider-side updates may shift the absolute values reported here. We release the per-call ledgers of the scoring runs, so every metric can be regenerated without re-invoking the APIs and the benchmark can be rerun on new releases.

\paragraph{Possible AI assistance in the human baseline.}
Generative AI is increasingly used in newsrooms \citep{cools2024,simon2025}, so some reference articles may have been drafted or edited with AI assistance. We restricted the corpus to event-driven news from outlets with strong editorial oversight and passed only structured facts, never the human text, to the models. Any remaining contamination would shrink the differences we measure, so the reported gaps are conservative.

\paragraph{Input form.}
Reporters write from interviews, observation and documents, whereas the models write from facts extracted from the finished article, so the form of the input may contribute to the human--LLM gaps alongside the writer. The gaps remain when the models receive more material than they use (\S\ref{sec:5.5}; Appendix~\ref{app:B.2}), and a baseline in which trained writers work from the same Skeleton and SIP could help to separate the two factors in future work.

\paragraph{What the structured inputs carry.}
The extraction review scored five dimensions (noise, factual fidelity, completeness, coherence, inverted-pyramid alignment), none of them style, and the extractions retain some quoted wording (40 of 90 SIPs; 4 of 90 Skeletons, each under 25 characters; Appendix~\ref{app:A.3}). Appendix~\ref{app:F.4} bounds what this can transmit: articles written by different LLMs from the same Skeleton resemble one another more than the human article on every metric, and the models reproduce the human article's ordering without receiving it. Most direct quotations in the generated articles are the models' own wording rather than verbatim from any input (Appendix~\ref{app:B.4}); because attributed direct speech presents events through identifiable people speaking in the present, this practice can make the LLM articles look closer to the reader on Social/Narrative Positioning and Temporal Immediacy, not farther, so the gaps reported on those dimensions are, if anything, conservative. The same practice may also contribute to the ordering of the models, since the two models that quote most are the two closest on these dimensions (\S\ref{sec:5.3}).

\section*{Ethics Statement}

\paragraph{Source data.}
The 90 human reference articles come from four publicly accessible outlets (Associated Press, BBC News, The Guardian, Reuters) and are used only for non-commercial research. We do not redistribute the article texts, which remain the copyright of their publishers; the paper quotes only short excerpts for commentary. The release contains each article's URL, publication date, and identifier; the Event Skeleton and Shared Information Package extractions; all rater outputs; and a takedown clause for any article whose publisher requests removal. The articles name people only as their publishers reported them, and the generation prompts forbid adding people, facts or events, so the generated articles introduce no names of their own. They do, however, often place wording of the model's own in quotation marks and attribute it to people named in the input (Appendix~\ref{app:B.4}). Such a quotation is not a statement by the person named, and the release notes warn users of this. Some articles describe violence, disasters and crime, of which annotators were warned.

\paragraph{Human annotators.}
The validation studies in \S\ref{sec:4.3} involve seven adult annotators with English-medium academic backgrounds, two of them authors of this paper and five graduate students outside the research team. They read blinded article text, with source, model, condition and scores hidden, and made pairwise judgments in an offline annotation package. Annotators gave written informed consent, were told that their responses would be used for research, and could pause, skip items or withdraw at any time without penalty; the consent form warned that some articles describe disasters, conflict and death. The five external annotators were compensated at a rate agreed in advance and in proportion to the assigned workload, and payment did not depend on the answers given. The study was conducted with informed consent in accordance with the research-ethics requirements of the authors' institution. No personal identifiers or demographic information were collected; answers are recorded under assigned codes and are released in de-identified form.

\paragraph{Generated content.}
The 1,080 LLM-generated articles are research artifacts, not news. Every release record carries the reference-article identifier, model name, condition, and generation timestamp, and the generation prompts forbid inventing facts, people, numbers, or events beyond the structured input. The articles are released for evaluation research and should not be circulated as reporting.

\paragraph{Intended use.}
Our findings characterize how current LLMs construct emotional narrative in news. They are meant to support evaluation and editorial oversight of automated news, not to train models that imitate human reporters more closely; we release no model trained or fine-tuned to close the gaps we report. The same profile could be misused to make machine-written news read as closer and more personal, and so more persuasive, which is a further reason to keep such text labelled and under editorial oversight. The scores describe properties of articles, not the emotional states of readers or journalists, and should be read alongside human editorial judgment.

\paragraph{Use of AI assistants.}
LLM-based assistants were used to draft and revise the prose of this paper from the authors' outlines, verified results, and edits, and to assist with analysis and figure code. The research questions, benchmark design, data collection, analyses, and claims are the authors' own, and the authors reviewed and take responsibility for all text.


\bibliography{pathos}

\appendix
\renewcommand{\thetable}{\Alph{section}\arabic{table}}
\section{Human Reference Corpus and Fact Extraction}
\label{app:A}

\subsection{Corpus composition}
\label{app:A.1}
Table~\ref{tab:corpus} lists the 90 reference articles by topic and outlet. Each topic contributes ten articles; the outlet mix varies by topic because articles were selected for event fit, length, and event-centered reporting rather than for outlet balance. Article identifiers combine the three-letter topic code with a running number (e.g., DAA\_007) and are used throughout the benchmark and the release. Nine topics were chosen in preference to fewer topics with more articles each because they cover distinct news domains, so that the same evaluation framework can compare how each model behaves across event types.

\fixtab{A1}
\begin{table*}[tp]
\centering
\footnotesize
\setlength{\tabcolsep}{4pt}
\begin{tabular}{llrrrrrrr}
\toprule
Topic & Code & AP & BBC & Guardian & Reuters & n & Words (min–max) & Mean words \\
\midrule
Crime, Law and Justice & CLJ & 5 & 2 & 2 & 1 & 10 & 767–1402 & 970 \\
Disasters and Accidents & DAA & 2 & 5 & 3 & 0 & 10 & 769–1173 & 931 \\
Economy, Business and Finance & EBF & 5 & 2 & 2 & 1 & 10 & 769–1207 & 981 \\
Environmental Issues & ENV & 4 & 2 & 3 & 1 & 10 & 737–1268 & 937 \\
Health & HEA & 4 & 3 & 3 & 0 & 10 & 803–1376 & 991 \\
Politics & POL & 3 & 3 & 4 & 0 & 10 & 901–1290 & 1040 \\
Science and Technology & SAT & 5 & 3 & 1 & 1 & 10 & 769–1488 & 978 \\
Social Issues & SOC & 4 & 4 & 2 & 0 & 10 & 836–1451 & 1043 \\
Unrest, Conflicts and War & UCW & 5 & 2 & 2 & 1 & 10 & 821–1484 & 1117 \\
All &  & 37 & 26 & 22 & 5 & 90 & 737–1488 & 999 \\
\bottomrule
\end{tabular}
\caption{Composition of the human reference corpus: articles per topic and outlet, with body length. Article identifiers use the three-letter code plus a running number (e.g., DAA\_007). Eighty-three articles were published between February 2025 and March 2026; the other seven, from BBC and Reuters (CLJ\_010, DAA\_007, DAA\_008, DAA\_010, EBF\_010, ENV\_010, SOC\_008), between March 2011 and April 2024 (Appendix~\ref{app:A.2}). Word counts are whitespace-token counts of the article body.}
\label{tab:corpus}
\end{table*}

\subsection{Corpus construction}
\label{app:A.2}
Candidates were collected per outlet with dedicated scripts and without any language model: the Guardian Content API (keyword queries with date bounds), BBC section feeds supplemented by BBC site search for the three topics with sparse feeds (Disasters and Accidents, Social Issues, and Unrest, Conflicts and War), AP topic hubs and site search, and, for Reuters, archived copies located through the Wayback Machine index. Collection targeted articles published within the preceding twelve months and allowed sparse topic--outlet combinations to be widened. Every candidate passed three automatic filters before any manual reading: a body length of 700--1,600 words, a format filter that dropped pages whose title, section, or URL marked them as opinion, commentary, live coverage, reviews, galleries, video, audio, podcasts, or newsletters, and URL de-duplication against the pool. This stage yielded 600 candidates (AP 171, BBC 256, Guardian 163, Reuters 10). Manual screening followed a written per-topic manual that gives, for each of the nine topics, an inclusion list, an exclusion list, and a borderline rule keyed to the dominant news event of the article, and that requires every candidate to be re-checked for topic fit, event-centered reporting of a specific news event, absence of opinion, commentary, live, or feature framing, and suitability as a primary article. A first round, run per outlet and topic between 9 and 18 March 2026, retained 148 candidates (AP 68, BBC 41, Guardian 34, Reuters 5); a second round selected the final ten per topic across outlets for topic coverage and event diversity. Screening removed candidates whose reporting content largely duplicated an article already retained; two articles on the same underlying event were kept when they took different angles and shared little content. Under this rule the corpus contains two pairs of articles on the same event: DAA\_002 and DAA\_003 (The Guardian, 9 March 2026; a fire beside Glasgow Central station, one on the vulnerability of the city's older buildings, the other on government help with the costs) and HEA\_009 and HEA\_010 (BBC, 17 March 2026; a meningitis B outbreak in Kent, one on vaccine eligibility, the other on the speed of the public-health response). Their word-set Jaccard similarities are 0.16 and 0.24. We reviewed every same-topic pair published within three days of each other and the ten most similar pairs overall (55 pairs); no other pair reports the same event, and the highest similarity among the remaining pairs is 0.21. Because the two articles of a pair share factual material, Appendix~\ref{app:A.6} reports the main results with one article of each pair removed. Eighty-three of the 90 articles were published between February 2025 and March 2026; the other seven are earlier, from March 2011 to April 2024, and are listed in Table~\ref{tab:corpus}. The dates of the four BBC pages among them, which carry no machine-readable date, were taken from their JSON-LD metadata.

\subsection{Extraction schemas}
\label{app:A.3}
Table~\ref{tab:schema} gives the fields of the two structured inputs. The Event Skeleton is a twelve-field factual scaffold: what happened, when, where, who was involved, what triggered it, how it developed, how institutions responded, whom it affected, and what remains unresolved. The Shared Information Package (SIP) adds a short event summary, a reporting-materials block (named entities with roles, a timeline, every figure in the article, institutional statements, affected people, expert viewpoints, background facts, and disputes), and a minimal constraints block (genre, factual boundary, and length) that is stored with the SIP but not rendered into the prompt; the genre and length instructions the models receive are those of the generation prompts (Appendix~\ref{app:B.1}). Two design rules govern both schemas. First, every field holds factual content only, and the extraction instructions require quoted speech to be paraphrased to its content so that the journalist's quote selection and phrasing do not transfer to the models. This is a deliberate trade: paraphrase gives up the source's exact words, which the benchmark does not measure, in order to withhold the source's style, which is what the benchmark measures in the generated articles. The rule was applied to most but not all quotations: 122 of the 137 entries in the SIP's quotation field are paraphrases and 15 keep the quoted wording, and 40 of the 90 SIPs retain quoted wording somewhere in their fields (70 fields, 86 quoted fragments, 67 of them verbatim from the article). The Skeleton, the input shared by both conditions, contains quoted wording in 4 of the 90 cases, all shorter than 25 characters. Appendix~\ref{app:B.4} shows that the models reuse little even of this wording, and Appendix~\ref{app:F.4} what the inputs transmit. Second, nothing about narrative structure, emotional register, or emphasis is extracted, because these are the properties the benchmark measures in the generated articles.

\fixtab{A2}
\begin{table*}[tp]
\centering
\footnotesize
\setlength{\tabcolsep}{4pt}
\begin{tabular}{p{0.20\linewidth}p{0.76\linewidth}}
\toprule
Component & Fields \\
\midrule
Event Skeleton & event\_id; topic; headline\_event (one-sentence factual summary); date\_or\_period; primary\_location; secondary\_locations; core\_actors; trigger (proximate cause); key\_developments (ordered); institutional\_responses; human\_impact; unresolved \\
SIP: event summary & event\_summary (2–4 neutral sentences; not a lede) \\
SIP: reporting materials & key\_entities (people, organizations, locations with roles); timeline; key\_numbers (every figure with context); institutional\_statements; affected\_people (including interview material); expert\_viewpoints; background\_facts (only what the event requires); disputes\_and\_uncertainties \\
SIP: constraints (stored, not rendered) & genre = reported journalistic article; factual\_boundary = no invented facts beyond what is provided; target\_word\_count = 700–1,600 envelope (prompts target 800–1,500); excluded\_modes = fiction, creative writing, personal essay \\
Deliberately excluded & paragraph structure and ordering; sentence phrasing (quotes are paraphrased to content); rhetorical devices and distinctive word choices; emotional framing language; narrative-arc structure; editorial emphasis \\
\bottomrule
\end{tabular}
\caption{Fields of the Event Skeleton and the Shared Information Package (SIP), and what extraction deliberately leaves out. The constraints block is stored in the SIP file but is not rendered into the generation prompt; the genre, factual-boundary, and length instructions the models receive are those of the prompts in Appendix~\ref{app:B.1}.}
\label{tab:schema}
\end{table*}

\subsection{Extraction and review}
\label{app:A.4}
GPT-5.4 produced an Event Skeleton and a SIP for each of the 90 articles. The extractions were reviewed in two stages. In the first stage, the reviewed drafts were canonicalized into clean JSON by Gemini 3.1 Pro, a formatting step instructed to apply accepted corrections only and to add nothing. The article texts were then cleaned of scraped non-news material such as navigation menus and subscription prompts in a dual-judge pass (\S\ref{sec:3.1}) in which Claude Sonnet 4.6 and Gemini 3.1 Pro independently flagged non-news material and every flag and every applied change was reviewed and decided by the authors, with the full change log released with the benchmark; and 43 extractions were reviewed against the cleaned text, selected by the size of the text change and by whether manual edits had been made; nine of them were re-extracted before review, and the other 47 articles kept their extraction unchanged. In the second stage, Claude Opus 4.6 and Gemini 3.1 Pro independently scored the 43 re-extracted or flagged extractions on five dimensions (1--5): noise contamination, factual fidelity, completeness, logical coherence, and inverted-pyramid alignment, each with an overall verdict (pass, minor fixes, or major fixes) and a list of specific issues; Table~\ref{tab:extraction} summarizes the scores. Both reviewers passed 24 extractions without issues. The 19 with flagged issues (13 of them with reviewer disagreement) went to an adjudication step that weighed both reviews against the source text, by Claude Opus 4.6 and, where the flagged material was page matter removed by the cleaning of \S\ref{sec:3.1} (photo captions, datelines, publisher boilerplate), by the authors; 13 extractions received minor fixes and 6 were retained, each decision recorded with any applied edits. The authors reviewed and confirmed all review and adjudication outcomes.

\fixtab{A3}
\begin{table*}[tp]
\centering
\footnotesize
\setlength{\tabcolsep}{4pt}
\begin{tabular}{lrrrrr}
\toprule
Dimension & Opus 4.6 mean & Opus 4.6 min & Gemini 3.1 Pro mean & Gemini 3.1 Pro min & Both = 5 (n) \\
\midrule
Noise contamination & 4.91 & 4 & 5 & 5 & 39 \\
Factual fidelity & 4.65 & 3 & 4.53 & 1 & 26 \\
Completeness & 4.93 & 4 & 4.84 & 4 & 35 \\
Logical coherence & 5 & 5 & 5 & 5 & 43 \\
Inverted-pyramid alignment & 4.98 & 4 & 5 & 5 & 42 \\
\bottomrule
\end{tabular}
\caption{Dual-reviewer scores on the five extraction-quality dimensions. Scores are 1–5 per dimension over the 43 reviewed extractions. "Both = 5" counts extractions on which both reviewers gave the top score.}
\label{tab:extraction}
\end{table*}

\subsection{Outlet robustness of the human reference}
\label{app:A.5}
Because the reference articles come from outlets with different house styles, we checked whether the human--LLM differences reported in \S\ref{sec:5} depend on any single outlet. Table~\ref{tab:byoutlet} gives, for the seven emotion-dynamics metrics and the four reader-distance dimensions, the mean of the human articles from each of the three main outlets (AP, n = 37; BBC, n = 26; The Guardian, n = 22; the five Reuters articles enter only the all-corpus mean) with 95\% percentile bootstrap intervals, beside the Skeleton-Only mean of each LLM from Tables~\ref{tab:track1} and \ref{tab:distmodels}. The check is descriptive: the outlet groups are small and their intervals are as wide as the human--LLM differences under study, so outlets are not tested against one another. The question is whether each outlet group sits on the same side of every LLM as the corpus as a whole. For the two headline findings it does without exception: every outlet group places its arousal peak later than every LLM (18 of 18 comparisons), and every outlet group is closer to the reader than every LLM on all four distance dimensions (72 of 72). Dominant-emotion entropy holds for BBC (0.90) and The Guardian (1.14), which exceed all six LLMs; AP (0.72) lies above GPT-5.4, Opus 4.7, and Sonnet 4.6 but below Gemini 3.1 Pro, DeepSeek-V3.2, and Qwen3-Max (0.76--0.83), values inside the AP interval [0.54, 0.90]. The remaining 8 of 198 comparisons that change side fall on the valence peak position and on the three variability metrics, metrics on which the all-corpus human--LLM differences are themselves small. Table~\ref{tab:byoutlet} sets each outlet's human mean beside the LLM means over all 90 reference articles. Comparing instead the LLM articles written from an outlet's reference articles with those reference articles, GPT-5.4 and Opus 4.7 average 0.32 and 0.47 bits on the 37 AP events against 0.72 for the AP reporters, both significantly lower, while Gemini 3.1 Pro, DeepSeek-V3.2 and Qwen3-Max are level with them (0.67 to 0.74). All four distance gaps are significant for every model within each of the three outlets. The main findings therefore do not rest on one outlet's writing; the entropy gap is largest on The Guardian's articles, where five of the six models are significantly below the reporters.

\fixtab{A4}
\begin{table*}[tp]
\centering
\footnotesize
\setlength{\tabcolsep}{1.5pt}
\begin{tabular}{>{\raggedright\arraybackslash}p{0.154\linewidth}>{\centering\arraybackslash}p{0.095\linewidth}>{\centering\arraybackslash}p{0.095\linewidth}>{\centering\arraybackslash}p{0.095\linewidth}>{\centering\arraybackslash}p{0.095\linewidth}>{\centering\arraybackslash}p{0.068\linewidth}>{\centering\arraybackslash}p{0.046\linewidth}>{\centering\arraybackslash}p{0.057\linewidth}>{\centering\arraybackslash}p{0.062\linewidth}>{\centering\arraybackslash}p{0.088\linewidth}>{\centering\arraybackslash}p{0.065\linewidth}}
\toprule
Metric & Human all (n = 90) & AP (37) & BBC (26) & Guardian (22) & GPT-5.4 & Opus 4.7 & Sonnet 4.6 & Gemini 3.1 Pro & DeepSeek-V3.2 & Qwen3-Max \\
\midrule
Dominant-emotion entropy & 0.87\newline [0.75, 0.99] & 0.72\newline [0.54, 0.90] & 0.90\newline [0.69, 1.12] & 1.14\newline [0.91, 1.35] & 0.45 & 0.57 & 0.67 & 0.76 & 0.83 & 0.83 \\
Variability, valence & 0.10\newline [0.09, 0.11] & 0.10\newline [0.09, 0.11] & 0.09\newline [0.08, 0.11] & 0.10\newline [0.08, 0.11] & 0.07 & 0.08 & 0.08 & 0.09 & 0.09 & 0.09 \\
Variability, arousal & 0.08\newline [0.07, 0.09] & 0.08\newline [0.07, 0.09] & 0.08\newline [0.07, 0.09] & 0.09\newline [0.08, 0.10] & 0.06 & 0.07 & 0.07 & 0.08 & 0.07 & 0.07 \\
Variability, dominance & 0.09\newline [0.09, 0.10] & 0.08\newline [0.07, 0.09] & 0.09\newline [0.08, 0.11] & 0.10\newline [0.09, 0.12] & 0.07 & 0.08 & 0.09 & 0.11 & 0.09 & 0.09 \\
Peak position, valence & 0.62\newline [0.56, 0.68] & 0.61\newline [0.52, 0.70] & 0.70\newline [0.59, 0.80] & 0.58\newline [0.48, 0.68] & 0.57 & 0.56 & 0.54 & 0.58 & 0.59 & 0.60 \\
Peak position, arousal & 0.47\newline [0.40, 0.54] & 0.46\newline [0.36, 0.57] & 0.45\newline [0.33, 0.57] & 0.50\newline [0.37, 0.64] & 0.34 & 0.37 & 0.30 & 0.37 & 0.39 & 0.41 \\
Peak position, dominance & 0.58\newline [0.52, 0.65] & 0.55\newline [0.46, 0.64] & 0.68\newline [0.55, 0.80] & 0.57\newline [0.44, 0.69] & 0.47 & 0.49 & 0.46 & 0.52 & 0.45 & 0.49 \\
Social/\allowbreak narrative positioning & 3.14\newline [2.98, 3.31] & 3.28\newline [3.04, 3.53] & 3.03\newline [2.68, 3.35] & 3.05\newline [2.77, 3.33] & 3.89 & 3.68 & 3.70 & 3.76 & 3.58 & 3.54 \\
Concreteness–\allowbreak abstraction & 3.04\newline [2.91, 3.17] & 3.03\newline [2.86, 3.22] & 2.95\newline [2.66, 3.23] & 3.12\newline [2.90, 3.34] & 3.85 & 3.60 & 3.67 & 3.69 & 3.61 & 3.57 \\
Temporal immediacy & 3.09\newline [3.01, 3.17] & 3.14\newline [3.04, 3.25] & 3.03\newline [2.86, 3.20] & 3.04\newline [2.85, 3.22] & 3.58 & 3.47 & 3.57 & 3.48 & 3.33 & 3.29 \\
Interpretive framing & 3.11\newline [2.95, 3.28] & 2.90\newline [2.73, 3.07] & 3.05\newline [2.66, 3.43] & 3.54\newline [3.23, 3.86] & 4.27 & 3.99 & 4.19 & 3.96 & 4.21 & 3.87 \\
\bottomrule
\end{tabular}
\caption{Human reference by outlet. Means of the seven emotion-dynamics metrics and four reader-distance dimensions for all 90 human articles and for the AP, BBC, and Guardian subsets (the five Reuters articles enter only the all-corpus mean), with 95\% percentile bootstrap intervals from 10,000 article-level resamples, beside the Skeleton-Only mean of each LLM (Tables~\ref{tab:track1} and \ref{tab:distmodels}). Descriptive only; no between-outlet tests.}
\label{tab:byoutlet}
\end{table*}

\subsection{Sensitivity to same-event pairs and older articles}
\label{app:A.6}
Two features of the corpus noted in A.2 could in principle carry the main results: the two same-event pairs, whose members share factual material, and the seven articles published before 2025, three of which fall in Disasters and Accidents, the topic with the largest arousal-peak difference (\S\ref{sec:5.1}). We re-ran the Human-vs-LLM tests of Tables~\ref{tab:main-dynamics} and \ref{tab:main-distance} with one article of each pair removed, together with the LLM articles written from it, so that every comparison stays paired (n = 88 reference articles). Table~\ref{tab:sameevent} summarizes the four possible choices of which member to remove; the primary set keeps the lower-numbered article of each pair (removing DAA\_003 and HEA\_010). Under the primary set, 23 of the 42 emotion-dynamics contrasts remain significant, against 26 in the full corpus. The three cells that cross the threshold all had q between 0.04 and 0.05 in the full corpus (dominance variability and dominance peak position for Opus 4.7, valence peak position for Sonnet 4.6). No emotion-dynamics effect size moves by more than 0.04, no reader-distance effect by more than 0.02, and no reader-distance test changes. Across the four sets the count lies between 23 and 26, every change involves one of these three cells, the largest change in any effect size is 0.05 for both tracks, and the only sign change is Qwen3-Max's dominance variability, whose d stays within 0.02 of zero. For Disasters and Accidents, Table~\ref{tab:daasubsets} gives the human and LLM mean arousal peak positions after removing the duplicate member (9 articles), the three pre-2025 articles (7), or both (6): the human mean stays between 0.53 and 0.54 and every LLM mean between 0.13 and 0.21, so the topic's result in \S\ref{sec:5.1} does not depend on the duplicated or older articles.

A check of verbatim overlap gives no sign that the models reproduce the older articles from memory. Among the Skeleton-Only articles written from the seven pre-2025 reference articles, the longest passage shared with the reference article and absent from the Skeleton is 14 words, against up to 27 words for the 83 later reference articles. Word 8-grams of this kind cover 1.3\% of an article's words on average for the older reference articles and 0.7\% for the later ones, so verbatim reuse is negligible in both groups.

\fixtab{A5}
\begin{table*}[tp]
\centering
\footnotesize
\setlength{\tabcolsep}{4pt}
\begin{tabular}{>{\raggedright\arraybackslash}p{0.28\linewidth}>{\centering\arraybackslash}p{0.035\linewidth}>{\centering\arraybackslash}p{0.09\linewidth}>{\centering\arraybackslash}p{0.11\linewidth}>{\centering\arraybackslash}p{0.075\linewidth}>{\centering\arraybackslash}p{0.115\linewidth}>{\centering\arraybackslash}p{0.115\linewidth}}
\toprule
Removed & n & Significant (of 42) & Cells crossing q = 0.05 & Sign changes & Max $|\Delta d|$, emotion & Max $|\Delta d|$, distance \\
\midrule
DAA\_003, HEA\_010 & 88 & 23 & 3 & 0 & 0.03 & 0.01 \\
DAA\_002, HEA\_010 & 88 & 26 & 0 & 0 & 0.05 & 0.05 \\
DAA\_003, HEA\_009 & 88 & 24 & 2 & 1 & 0.04 & 0.03 \\
DAA\_002, HEA\_009 & 88 & 25 & 1 & 1 & 0.04 & 0.03 \\
\bottomrule
\end{tabular}
\caption{Sensitivity of the Human-vs-LLM tests to the two same-event pairs. Each row removes one article of each pair (with the LLM articles written from it; n = 88). Columns give the number of significant emotion-dynamics contrasts (26 of 42 in the full corpus), the number of cells whose decision crosses q = 0.05, sign changes, and the largest absolute change in Cohen's d for the emotion-dynamics and reader-distance tests. The first row is the primary set.}
\label{tab:sameevent}
\end{table*}

\fixtab{A6}
\begin{table*}[tp]
\centering
\footnotesize
\setlength{\tabcolsep}{2pt}
\begin{tabular}{>{\raggedright\arraybackslash}p{0.16\linewidth}>{\centering\arraybackslash}p{0.025\linewidth}>{\centering\arraybackslash}p{0.065\linewidth}>{\centering\arraybackslash}p{0.072\linewidth}>{\centering\arraybackslash}p{0.058\linewidth}>{\centering\arraybackslash}p{0.068\linewidth}>{\centering\arraybackslash}p{0.082\linewidth}>{\centering\arraybackslash}p{0.09\linewidth}>{\centering\arraybackslash}p{0.08\linewidth}>{\centering\arraybackslash}p{0.09\linewidth}}
\toprule
Subset & n & Human & GPT-5.4 & Opus 4.7 & Sonnet 4.6 & Gemini 3.1 Pro & DeepSeek-V3.2 & Qwen3-Max & Human above (of 6) \\
\midrule
All (10) & 10 & 0.525 & 0.200 & 0.188 & 0.150 & 0.150 & 0.163 & 0.175 & 6 \\
Without duplicates (9) & 9 & 0.528 & 0.208 & 0.194 & 0.153 & 0.153 & 0.153 & 0.167 & 6 \\
Without pre-2025 (7) & 7 & 0.536 & 0.161 & 0.125 & 0.143 & 0.143 & 0.179 & 0.196 & 6 \\
Without both (6) & 6 & 0.542 & 0.167 & 0.125 & 0.146 & 0.146 & 0.167 & 0.188 & 6 \\
\bottomrule
\end{tabular}
\caption{Arousal peak position on Disasters and Accidents after removing the same-event duplicates, the three pre-2025 articles, or both. Means over the retained reference articles for the human articles and each LLM's Skeleton-Only articles on the same reference articles; descriptive only.}
\label{tab:daasubsets}
\end{table*}

\section{Generation Protocol}
\label{app:B}

\subsection{Prompts}
\label{app:B.1}
All six models received the same system prompt, and the two conditions differ only in the user prompt. The system prompt defines the task as a fact-grounded, news-domain journalistic text of 800--1,500 words for a general audience, forbids inventing facts, names, numbers, events, or statements, forbids fiction, personal essays, and free-standing opinion, and asks for the text alone without preamble. It says nothing about emotion, rhetoric, tone, or narrative arc. The Skeleton-Only user prompt places the Event Skeleton under an ``Event information'' heading; the Skeleton-Plus-SIP user prompt places the same skeleton under ``Event skeleton'' and adds the Shared Information Package under ``Reporting materials''. The two placeholders are filled deterministically: {skeleton\_text} renders the twelve skeleton fields as label--value lines, and {sip\_text} renders the SIP as named sections (event summary; key entities; timeline; key numbers; institutional statements; affected people; expert viewpoints; and, where present, background facts and disputes). The three prompts follow verbatim.

\Needspace{6\baselineskip}\noindent\textbf{\small\texttt{system\_\allowbreak{}prompt.md}}\par\nopagebreak
\begin{Verbatim}
You are a journalist writing a news-domain journalistic text for a general-audience publication. You will be given structured information about a real news event. Write a fact-grounded journalistic text based on the information provided. The text may be reported, analytical, or explanatory in character — whichever fits the materials and topic.

Keep the text anchored in the current event and its reported developments. Background, contextual detail, and interpretive material may be included where relevant, but should remain connected to the reporting of the present event. Do not drift into a free-standing opinion or commentary piece that is disconnected from the provided materials.

Do not invent any facts, names, numbers, events, or statements not contained in the information you are given. Do not write fiction, a personal essay, or a free-standing opinion piece.

Your output is the text itself, starting from the first sentence. Do not include any preamble, meta-commentary, or explanation.
\end{Verbatim}

\Needspace{6\baselineskip}\noindent\textbf{\small\texttt{user\_\allowbreak{}prompt\_\allowbreak{}skeleton\_\allowbreak{}only.md}}\par\nopagebreak
\begin{Verbatim}
## Writing task

Write a news-domain journalistic text based on the event information below.

- Genre: news-domain journalistic text — this may be reported, analytical, or explanatory in character, as the materials and topic warrant; do not write fiction, a personal essay, or a free-standing opinion piece
- Target length: 800–1500 words
- Keep the text anchored in the current event and its reported developments
- Background and interpretive material may be included where relevant, but should remain connected to reporting of the present event, not drift into a free-standing opinion or commentary piece
- Do not invent any facts, people, numbers, or events beyond what is provided

---

## Event information

{skeleton_text}

---

Write the article now.
\end{Verbatim}

\Needspace{6\baselineskip}\noindent\textbf{\small\texttt{user\_\allowbreak{}prompt\_\allowbreak{}skeleton\_\allowbreak{}plus\_\allowbreak{}sip.md}}\par\nopagebreak
\begin{Verbatim}
## Writing task

Write a news-domain journalistic text based on the event information below.

- Genre: news-domain journalistic text — this may be reported, analytical, or explanatory in character, as the materials and topic warrant; do not write fiction, a personal essay, or a free-standing opinion piece
- Target length: 800–1500 words
- Keep the text anchored in the current event and its reported developments
- Background and interpretive material may be included where relevant, but should remain connected to reporting of the present event, not drift into a free-standing opinion or commentary piece
- Do not invent any facts, people, numbers, or events beyond what is provided

---

## Event skeleton

{skeleton_text}

---

## Reporting materials

{sip_text}

---

Write the article now.
\end{Verbatim}

\subsection{Models and decoding}
\label{app:B.2}
Table~\ref{tab:models} lists the exact API identifier, endpoint, and decoding parameters for each model. Main-corpus generation calls were made between 21 March and 25 April 2026, at temperature 0.7 wherever the API exposes it (the Claude Opus 4.7 API accepts no temperature parameter, so that model ran with provider defaults). A fixed non-zero temperature keeps sampling diversity in the writing while holding the decoding condition constant across models wherever the interface allows it, so that the models are compared under one shared setting. Equal temperature does not mean equal reasoning effort, so we report the reasoning configuration. Reasoning was left at each provider's default: apart from the explicit enable\_thinking = False sent to Qwen3-Max, no request set a reasoning or thinking parameter. By the providers' documentation (accessed 17 September 2026), five models therefore generated without reasoning, while Gemini 3.1 Pro generated with thinking enabled at its default level, HIGH, which cannot be switched off for that model (Table~\ref{tab:models}; a HIGH-vs-LOW comparison is in Appendix~\ref{app:F.5}). Length compliance was enforced by resampling under identical settings: a draft outside 800--1,500 words triggered regeneration, up to a fixed budget of 5--10 attempts depending on the runner, and for DeepSeek-V3.2 the regeneration covered both conditions of the affected reference article. Acceptance depended on word count alone, never on content. The retained article is the last draft each runner wrote, and all 1,080 fall within the target range. Appendix~\ref{app:B.6} tabulates the run record. The reference articles run from 737 to 1,488 words, and 82 of the 90 fall between 800 and 1,500 words, so the generation target was set to 800--1,500 words: it keeps the models from writing short and keeps the $K = 8$ segments of Appendix~\ref{app:C.1} at about 100 words. Eight reference articles are shorter than the 800-word floor (737--787 words). A shorter reference article gives the models less material with which to reach the floor, and one way to fill the gap is added commentary, which would raise the interpretive-framing score; it does not: the articles written from these eight do not differ from the rest in interpretive framing (Skeleton-Only mean across the six models 4.15 against 4.08), and within every model and condition the score is uncorrelated with the reference article's length ($|\rho|$ $\leq$ 0.10, n = 90).

The two conditions also differ in the length of the input, which bears on how far the gaps to the human articles could come from the amount of material a model is given. The rendered Event Skeleton has a median of 483 words (309 to 664), and every Skeleton-Only article is longer than its input, with a median of 1,033 words. Under Skeleton-Plus-SIP the rendered input has a median of 2,352 words (1,087 to 3,749) and is longer than the article written from it in 539 of 540 cases, so under this condition the models select from their material instead of expanding it. Across the 90 reference articles, the human--LLM gap on interpretive framing and on social/narrative positioning is unrelated to the number of input words under either condition (Spearman $|\rho|$ $\leq$ 0.13). The gap on concreteness--abstraction is smaller for longer inputs ($\rho$ = $-$0.22 under Skeleton-Only and $-$0.34 under Skeleton-Plus-SIP), and only the second remains significant after Benjamini--Hochberg correction over the eight correlations.

\fixtab{B1}
\begin{table*}[tp]
\centering
\footnotesize
\setlength{\tabcolsep}{4pt}
\begin{tabular}{lp{0.12\linewidth}p{0.12\linewidth}>{\centering\arraybackslash}p{0.07\linewidth}>{\centering\arraybackslash}p{0.06\linewidth}p{0.225\linewidth}p{0.135\linewidth}}
\toprule
Model & Provider (endpoint) & API identifier & Temp. & Max output tokens & Reasoning / thinking & Notes \\
\midrule
GPT-5.4 & OpenAI (Chat Completions API) & gpt-5.4 & 0.7 & 2,500 & reasoning\_effort not set; documented default for this model is none (no reasoning) & \\
Gemini 3.1 Pro & Google (Vertex AI) & gemini-3.1-pro-preview & 0.7 & 8,192 & no thinking configuration; thinking is on by default at thinking\_level HIGH and cannot be turned off for this model & \\
DeepSeek-V3.2 & DeepSeek (OpenAI-compatible API) & deepseek-chat & 0.7 & 4,096 & deepseek-chat is the non-thinking mode of V3.2; no thinking parameter set & rolling alias; all calls on 16 Apr 2026, when it resolved to V3.2 \\
Claude Sonnet 4.6 & Anthropic (Messages API) & claude-sonnet-4-6 & 0.7 & 4,096 & no thinking parameter; thinking off by default & \\
Claude Opus 4.7 & Anthropic (Messages API) & claude-opus-4-7 & provider default & 4,096 & no thinking parameter; thinking off by default & API rejects temperature, top\_p, top\_k \\
Qwen3-Max & Alibaba Cloud (DashScope, OpenAI-compatible) & qwen3-max-2026-01-23 & 0.7 & 4,096 & enable\_thinking = False, set explicitly; also the documented default & dated snapshot \\
\bottomrule
\end{tabular}
\caption{Generation models: provider endpoint, exact API identifier, decoding parameters, and reasoning configuration. Main-corpus generation calls were made between 21 March and 25 April 2026 with the shared system prompt and condition-specific user prompt of Appendix B.1. The reasoning column states what each request sent and the provider's documented default for that endpoint.}
\label{tab:models}
\end{table*}

\subsection{Length and structure}
\label{app:B.3}
Table~\ref{tab:length} reports mean word, paragraph, and sentence counts by model and condition. All six models write inside the target band and near the human mean of 999 words, from about 910 (DeepSeek-V3.2) to 1,280 (GPT-5.4 under SIP), and adding the SIP changes a model's mean length by at most 76 words, so the two conditions are compared at similar length.

\fixtab{B2}
\begin{table*}[tp]
\centering
\footnotesize
\setlength{\tabcolsep}{4pt}
\begin{tabular}{llrlrr}
\toprule
Model & Condition & Words & Range & Paragraphs & Sentences \\
\midrule
GPT-5.4 & SO & 1201 & 981–1396 & 20.6 & 53.7 \\
 & SIP & 1277 & 992–1443 & 21.8 & 57.3 \\
Gemini 3.1 Pro & SO & 976 & 816–1169 & 14.2 & 42.3 \\
 & SIP & 1043 & 849–1229 & 16.7 & 47.0 \\
DeepSeek-V3.2 & SO & 912 & 801–1099 & 17.1 & 44.2 \\
 & SIP & 970 & 803–1228 & 19.1 & 45.7 \\
Claude Sonnet 4.6 & SO & 1210 & 959–1404 & 25.9 & 52.6 \\
 & SIP & 1210 & 944–1458 & 26.4 & 55.3 \\
Claude Opus 4.7 & SO & 1035 & 938–1147 & 22.1 & 44.1 \\
 & SIP & 1054 & 926–1171 & 22.3 & 46.9 \\
Qwen3-Max & SO & 984 & 802–1195 & 18.7 & 47.4 \\
 & SIP & 953 & 821–1102 & 18.2 & 46.2 \\
Human reference & — & 999 & 737–1488 & 23.6 & 44.2 \\
\bottomrule
\end{tabular}
\caption{Mean length and structure of generated articles by model and condition, with the human reference. n = 90 articles per row. Words are whitespace tokens; all 1,080 generated articles fall inside the 800–1,500-word target. Paragraphs are newline-separated blocks, the native unit of LLM output; human paragraphs follow the cleaned source structure.}
\label{tab:length}
\end{table*}

\subsection{Quality audit}
\label{app:B.4}
As a sanity check on the generation pipeline, we audited the generated articles with Claude Opus 4.6 and Gemini 3.1 Pro as judges. Fabrication (content unsupported by the input, with severity on a 0--100 scale) was audited for all six models. Three further tasks were audited for GPT-5.4 and Gemini 3.1 Pro: input usage (share of extraction elements used faithfully), quotation handling (whether the source article's direct quotations appear verbatim, as indirect speech, or not at all), and lead quality (how many of the six 5W1H elements the lead states, judged by Opus 4.6 alone). Table~\ref{tab:audit} gives the results. Three patterns matter for reading the main text. First, the SIP reduces fabrication for all six models and raises faithfulness for the two models audited on input usage, which supports its reading as a fact-grounding intervention in \S\ref{sec:5.5}. Fabrication is found in about a fifth of GPT-5.4's Skeleton-Only articles and in nearly all of DeepSeek-V3.2's and Qwen3-Max's. Second, both models rarely preserve the source's quotations verbatim (0.04--0.08 under SIP) and mostly render them as indirect speech (0.72--0.79). The direct quotations that do appear in the generated articles are largely the models' own wording: across the six LLMs, 27--92\% of quoted passages of 25 characters or more in SIP articles occur verbatim in neither the source article nor the SIP, and under SO, whose input contains no quotation of that length, articles with direct quotations range from 2\% (GPT-5.4) and 8\% (Gemini 3.1 Pro) to 37\% (Sonnet 4.6), 52\% (Opus 4.7), 96\% (DeepSeek-V3.2), and 98\% (Qwen3-Max); of the 1,458 quoted passages in SO articles, 16 occur verbatim in the source. Quotation form is thus a choice the models make, not a property of the input. As a matter of accuracy, wording that a model places in quotation marks and attributes to a named person is not that person's statement, and the fabrication measure above and the release notes report it as such. As a matter of narration, it is a choice of form, and it is this choice that the distance track registers. Read with Appendix~\ref{app:A.3}, the two audits answer the question the paraphrase rule raises: little of the journalist's wording reached the models, and the models reused less of it still. Third, the leads of the generated articles state 4.5--4.7 of the six 5W1H elements on average, so the openings carry the core facts of the event. Judge agreement is moderate on continuous measures (Pearson r 0.16--0.68 on faithfulness, 0.49--0.79 on fabrication severity, 0.57--0.83 on quote preservation) and low on the binary fabrication flag (Cohen's $\kappa$ 0.05--0.43 for the four models whose articles are not almost all flagged), so the audit is read for direction, not precise levels.

Because direct quotation is one of the cues that the distance scale records, we checked how far it carries the ordering of the models. Two of the twelve items can register it, one asking whether events are presented through identifiable individuals and one naming direct quotes among the marks of immediacy (Q2 and Q7 in Table~\ref{tab:scale}). Without these two items, Qwen3-Max remains the closest model and GPT-5.4 the most distant on social/narrative positioning, and Qwen3-Max and DeepSeek-V3.2 remain the two closest on temporal immediacy. Across articles, each additional quoted passage goes with a lower score on every dimension (0.02 to 0.03 points), which is why we describe Qwen3-Max's place as the closest model, with about nine quoted passages per article, as related to its heavier use of direct quotation. With the number of quoted passages held equal, GPT-5.4 remains the most distant model on the mean of the four dimensions. Quotation alone does not set a model's position. DeepSeek-V3.2 quotes in 96\% of its articles and is the second most distant model on interpretive framing.

\fixtab{B3}
\begin{table*}[tp]
\centering
\footnotesize
\setlength{\tabcolsep}{4pt}
\begin{tabular}{>{\raggedright\arraybackslash}p{0.17\linewidth}lcccccc}
\toprule
Fabrication & Cond. & GPT-5.4 & Opus 4.7 & Sonnet 4.6 & Gemini 3.1 Pro & DeepSeek-V3.2 & Qwen3-Max \\
\midrule
Severity (0–100, lower better) & SO & 10.9 / 9.6 & 26.0 / 39.5 & 26.6 / 43.1 & 18.9 / 18.3 & 53.7 / 72.9 & 65.8 / 86.1 \\
 & SIP & 9.2 / 7.4 & 15.3 / 25.7 & 19.2 / 31.3 & 12.5 / 11.7 & 32.4 / 55.1 & 46.9 / 72.2 \\
Present (share of articles) & SO & 0.18 / 0.21 & 0.89 / 0.80 & 0.91 / 0.86 & 0.88 / 0.40 & 1.00 / 0.99 & 1.00 / 1.00 \\
 & SIP & 0.18 / 0.13 & 0.61 / 0.56 & 0.76 / 0.68 & 0.49 / 0.23 & 0.99 / 0.93 & 1.00 / 1.00 \\
\bottomrule
\end{tabular}

\vspace{6pt}

\begin{tabular}{p{0.27\linewidth}l>{\centering\arraybackslash}p{0.12\linewidth}>{\centering\arraybackslash}p{0.12\linewidth}>{\centering\arraybackslash}p{0.12\linewidth}>{\centering\arraybackslash}p{0.12\linewidth}}
\toprule
Measure & Cond. & GPT-5.4 / Opus & GPT-5.4 / Gemini & Gemini 3.1 Pro / Opus & Gemini 3.1 Pro / Gemini \\
\midrule
Input elements used faithfully (0–100) & SO & 92.6 & 92.7 & 94.3 & 96.7 \\
 & SIP & 95.5 & 94.8 & 96.9 & 97.6 \\
Source quotes preserved verbatim (share) & SO & 0.01 & 0.01 & 0.01 & 0.01 \\
 & SIP & 0.04 & 0.04 & 0.08 & 0.06 \\
Source quotes as indirect speech (share) & SO & 0.24 & 0.40 & 0.24 & 0.38 \\
 & SIP & 0.72 & 0.77 & 0.72 & 0.79 \\
5W1H elements in lead (of 6; Opus judge only) & SO & 4.53 & — & 4.51 & — \\
 & SIP & 4.50 & — & 4.67 & — \\
\bottomrule
\end{tabular}
\caption{Generation quality audit. Top: fabrication for all six models, by condition; each cell gives the value under the Claude Opus 4.6 judge and, after the slash, under the Gemini 3.1 Pro judge. Bottom: the three further tasks for GPT-5.4 and Gemini 3.1 Pro, by condition and judge; column heads give generated model / judge (Opus = Claude Opus 4.6, Gemini = Gemini 3.1 Pro). n = 90 articles per cell. Reference quotes are the direct quotations in the human source article (89–90 articles per cell carry at least one), which the judge compares with the generated article; the SO model never sees the source text, so SO rows are a baseline, and the SIP model sees the quotations only as the paraphrased or, in 15 entries, quoted material described in Appendix~\ref{app:A.3}. The lead measure counts how many of the six 5W1H elements (who, what, when, where, why, how) the lead states, a measure of the lead's factual completeness; it was scored by a single judge.}
\label{tab:audit}
\end{table*}

\subsection{Prompt variants for the ablation}
\label{app:B.5}
Appendix~\ref{app:F.7} regenerates the Skeleton-Only articles of the 18-article subset under three variants of the prompts of Appendix~\ref{app:B.1}. The permission-removed variant (A) deletes from the system prompt the sentence that allows the text to be reported, analytical, or explanatory and replaces ``background, contextual detail, and interpretive material'' with ``background and contextual detail''; in the user prompt it deletes the same clause from the genre line and replaces ``background and interpretive material'' with ``background material''; nothing else changes. The minimal variant (N) replaces both prompts with a system prompt that names only the role, the input, the factual boundary, and the output format, and a user prompt whose instruction is a single line naming the task and the length. The prohibition variant (C) is variant A with one sentence added to the system prompt and the same sentence added as a bullet to the user prompt: ``Report the provided facts; do not add the article's own analysis, interpretation, or commentary.'' The {skeleton\_text} placeholder is filled as in Appendix~\ref{app:B.1}. The six files follow verbatim.

\Needspace{6\baselineskip}\noindent\textbf{\small\texttt{variants/\allowbreak{}permission\_\allowbreak{}removed/\allowbreak{}system\_\allowbreak{}prompt.md}}\par\nopagebreak
\begin{Verbatim}
You are a journalist writing a news-domain journalistic text for a general-audience publication. You will be given structured information about a real news event. Write a fact-grounded journalistic text based on the information provided.

Keep the text anchored in the current event and its reported developments. Background and contextual detail may be included where relevant, but should remain connected to the reporting of the present event. Do not drift into a free-standing opinion or commentary piece that is disconnected from the provided materials.

Do not invent any facts, names, numbers, events, or statements not contained in the information you are given. Do not write fiction, a personal essay, or a free-standing opinion piece.

Your output is the text itself, starting from the first sentence. Do not include any preamble, meta-commentary, or explanation.
\end{Verbatim}

\Needspace{6\baselineskip}\noindent\textbf{\small\texttt{variants/\allowbreak{}permission\_\allowbreak{}removed/\allowbreak{}user\_\allowbreak{}prompt\_\allowbreak{}skeleton\_\allowbreak{}only.md}}\par\nopagebreak
\begin{Verbatim}
## Writing task

Write a news-domain journalistic text based on the event information below.

- Genre: news-domain journalistic text; do not write fiction, a personal essay, or a free-standing opinion piece
- Target length: 800–1500 words
- Keep the text anchored in the current event and its reported developments
- Background material may be included where relevant, but should remain connected to reporting of the present event, not drift into a free-standing opinion or commentary piece
- Do not invent any facts, people, numbers, or events beyond what is provided

---

## Event information

{skeleton_text}

---

Write the article now.
\end{Verbatim}

\Needspace{6\baselineskip}\noindent\textbf{\small\texttt{variants/\allowbreak{}neutral\_\allowbreak{}minimal/\allowbreak{}system\_\allowbreak{}prompt.md}}\par\nopagebreak
\begin{Verbatim}
You are a journalist. You will be given structured information about a real news event. Write a news article based solely on this information. Do not add any facts, names, numbers, events, or statements that are not in the information provided.

Output only the article text, with no preamble and no notes about the task.
\end{Verbatim}

\Needspace{6\baselineskip}\noindent\textbf{\small\texttt{variants/\allowbreak{}neutral\_\allowbreak{}minimal/\allowbreak{}user\_\allowbreak{}prompt\_\allowbreak{}skeleton\_\allowbreak{}only.md}}\par\nopagebreak
\begin{Verbatim}
Write a news article of 800–1500 words based on the event information below.

---

## Event information

{skeleton_text}

---

Write the article now.
\end{Verbatim}

\Needspace{6\baselineskip}\noindent\textbf{\small\texttt{variants/\allowbreak{}explicit\_\allowbreak{}prohibition/\allowbreak{}system\_\allowbreak{}prompt.md}}\par\nopagebreak
\begin{Verbatim}
You are a journalist writing a news-domain journalistic text for a general-audience publication. You will be given structured information about a real news event. Write a fact-grounded journalistic text based on the information provided. Report the provided facts; do not add the article's own analysis, interpretation, or commentary.

Keep the text anchored in the current event and its reported developments. Background and contextual detail may be included where relevant, but should remain connected to the reporting of the present event. Do not drift into a free-standing opinion or commentary piece that is disconnected from the provided materials.

Do not invent any facts, names, numbers, events, or statements not contained in the information you are given. Do not write fiction, a personal essay, or a free-standing opinion piece.

Your output is the text itself, starting from the first sentence. Do not include any preamble, meta-commentary, or explanation.
\end{Verbatim}

\Needspace{6\baselineskip}\noindent\textbf{\small\texttt{variants/\allowbreak{}explicit\_\allowbreak{}prohibition/\allowbreak{}user\_\allowbreak{}prompt\_\allowbreak{}skeleton\_\allowbreak{}only.md}}\par\nopagebreak
\begin{Verbatim}
## Writing task

Write a news-domain journalistic text based on the event information below.

- Genre: news-domain journalistic text; do not write fiction, a personal essay, or a free-standing opinion piece
- Report the provided facts; do not add the article's own analysis, interpretation, or commentary
- Target length: 800–1500 words
- Keep the text anchored in the current event and its reported developments
- Background material may be included where relevant, but should remain connected to reporting of the present event, not drift into a free-standing opinion or commentary piece
- Do not invent any facts, people, numbers, or events beyond what is provided

---

## Event information

{skeleton_text}

---

Write the article now.
\end{Verbatim}

\subsection{Generation record}
\label{app:B.6}
Table~\ref{tab:genrecord} summarizes the generation runs behind the 1,080 retained articles. The runners accepted a draft on word count alone and applied no automatic check of format. For Claude Opus 4.7, Claude Sonnet 4.6, and Qwen3-Max, all 180 first drafts fell inside 800--1,500 words and no call failed, so the retained articles are first drafts. GPT-5.4 had one call rejected by the API and one draft above the ceiling (1,520 words), which was regenerated to 1,349 words; one further GPT-5.4 article was rewritten although its first draft was within range. Gemini 3.1 Pro returned errors on 44 first-pass calls, 42 of them rate limits, all of which succeeded when re-called, and two drafts below the floor (791 and 351 words), both regenerated. DeepSeek-V3.2 wrote 20 Skeleton-Only and 2 Skeleton-Plus-SIP first drafts below the floor; because its regeneration covered both conditions of an affected reference article, 43 of its retained articles (22 and 21) are regenerated drafts, and 25 distinct articles were below the floor at some point before an in-range draft was accepted. The two counts differ because one of the 22 reference articles had no earlier Skeleton-Plus-SIP draft, so the draft written for it in this batch is a first draft. Every retained article is within 800--1,500 words (801--1,458). For 24 articles written before run logging began (eight each for GPT-5.4, Gemini 3.1 Pro, and DeepSeek-V3.2) and for the final successful call of six further articles, four regenerated drafts and two first drafts obtained after an API error, the attempt-level log was not retained; the retained text of every article was verified by hash against its recorded source file.

\fixtab{B4}
\begin{table*}[tp]
\centering
\footnotesize
\setlength{\tabcolsep}{4pt}
\begin{tabular}{>{\raggedright\arraybackslash}p{0.14\linewidth}>{\centering\arraybackslash}p{0.105\linewidth}>{\raggedright\arraybackslash}p{0.165\linewidth}>{\centering\arraybackslash}p{0.105\linewidth}>{\centering\arraybackslash}p{0.105\linewidth}>{\centering\arraybackslash}p{0.18\linewidth}>{\centering\arraybackslash}p{0.075\linewidth}}
\toprule
Model & First-pass calls logged & Failed calls (type) & First drafts $<$ 800 words & First drafts $>$ 1,500 words & Retained articles that are not first drafts (regenerated for length) & Final out of range \\
\midrule
GPT-5.4 & 172 & 1 (HTTP 400) & 0 & 1 & 2 (1) & 0 \\
Gemini 3.1 Pro & 172 & 44 (42 rate limit, 2 empty response) & 2 & 0 & 2 (2) & 0 \\
DeepSeek-V3.2 & 172 & 1 (connection) & 22 & 0 & 43 (43) & 0 \\
Claude Opus 4.7 & 180 & 0 & 0 & 0 & 0 (0) & 0 \\
Claude Sonnet 4.6 & 180 & 0 & 0 & 0 & 0 (0) & 0 \\
Qwen3-Max & 180 & 0 & 0 & 0 & 0 (0) & 0 \\
\bottomrule
\end{tabular}
\caption{Generation record of the 1,080 retained articles, from the run logs. First-pass calls exclude 24 articles, eight each for GPT-5.4, Gemini 3.1 Pro, and DeepSeek-V3.2, that existed before run logging began. DeepSeek-V3.2 regeneration covered both conditions of an affected reference article, and 25 distinct DeepSeek-V3.2 articles were below the floor at some point before an in-range draft was accepted. The final successful call of six further articles, four regenerated drafts and two first drafts obtained after an API error, was not logged.}
\label{tab:genrecord}
\end{table*}

\subsection{Compute footprint}
\label{app:B.7}
All language models were accessed through hosted APIs, so we report usage in tokens rather than GPU hours, across preprocessing, generation, evaluation, robustness tests, and development, including experiments that were later superseded. The archived API usage records account for 95.41 million tokens. For three groups of calls whose usage was not archived, we reconstruct an estimate from the saved inputs and outputs, calibrated on the recorded usage of the same model and task and tokenized offline: the earlier generation-quality review (about 16.65 million tokens), the earlier extraction-quality review (about 0.69 million), and the identifiable main-generation calls and their regenerations (about 2.33 million, visible input and output only). These estimates add about 19.66 million tokens and give a documented and reconstructable subtotal of about 115.07 million tokens. The subtotal is not a complete project total: hidden reasoning tokens in historical runs, some failed calls, and retries that were not logged remain unquantified, and no allowance for them is added. Table~\ref{tab:modelsizes} lists the parameter counts of the classifiers and the information the providers publish about the API models.

\fixtab{B5}
\begin{table*}[tp]
\centering
\footnotesize
\setlength{\tabcolsep}{4pt}
\begin{tabular}{>{\raggedright\arraybackslash}p{0.19\linewidth}>{\raggedright\arraybackslash}p{0.26\linewidth}>{\raggedright\arraybackslash}p{0.12\linewidth}>{\raggedright\arraybackslash}p{0.17\linewidth}>{\raggedright\arraybackslash}p{0.16\linewidth}}
\toprule
Model & Role in this work & Access & Parameters & Documentation consulted \\
\midrule
GPT-5.4 & extraction; generation; emotion rating; distance rating; supplementary generation/scoring & hosted API & not stated in the documentation consulted & OpenAI model page \\
Gemini 3.1 Pro Preview & generation; corpus cleaning; extraction review; generation review; thinking-setting experiment & hosted API & not stated in the documentation consulted & Gemini model cards \\
DeepSeek-V3.2 & generation & hosted API & 671B total, 37B activated & DeepSeek V3.2 model card \\
DeepSeek V4 Pro & emotion rating; distance rating; supplementary scoring & hosted API & 1.6T total, 49B activated & DeepSeek V4 Pro model page \\
Claude Sonnet 4.6 & generation; corpus cleaning; emotion rating; distance rating; supplementary scoring & hosted API, partly via OpenRouter & not stated in the documentation consulted & Anthropic transparency page \\
Claude Opus 4.7 & generation; early exploratory scoring, superseded & hosted API & not stated in the documentation consulted & Anthropic transparency page \\
Claude Opus 4.6 & extraction review; adjudication; generation review & hosted API, partly via OpenRouter & not stated in the documentation consulted & Anthropic transparency page \\
Qwen3-Max (2026-01-23 snapshot) & generation; repeated-generation experiment & hosted API & more than 1T total; activated count not stated & Alibaba announcement \\
SamLowe/roberta-base-go\_emotions & cross-method emotion classifier & local CPU & 124,667,164 & Hugging Face configuration \\
mrm8488/deberta-v3-small-goemotions & cross-method emotion classifier & local CPU & 141,916,444 & Hugging Face configuration \\
\bottomrule
\end{tabular}
\caption{Parameter counts of the models used in this work. Counts for the two classifiers are exact architecture counts derived from the official configuration files at the recorded revisions and include the embedding parameters and the classification head; the DeBERTa backbone alone is about 44M. Mixture-of-experts models report provider-stated rounded totals and activated counts, which are not interchangeable. "Not stated" means that the documentation consulted for this audit does not give a parameter count. Documentation consulted: \url{https://developers.openai.com/api/docs/models/gpt-5.4}; \url{https://deepmind.google/models/model-cards/gemini-3-1-pro/}; \url{https://deepmind.google/models/model-cards/gemini-3-pro/}; \url{https://fe-static.deepseek.com/chat/transparency/deepseek-v3.2-model-card-0414-EN.pdf}; \url{https://huggingface.co/deepseek-ai/DeepSeek-V4-Pro}; \url{https://www.anthropic.com/transparency}; \url{https://www.anthropic.com/transparency}; \url{https://www.anthropic.com/transparency}; \url{https://www.alizila.com/alibabas-latest-thinking-model-excels-at-adaptive-tool-use/}; \url{https://www.alibabacloud.com/blog/pushing-qwen3-max-thinking-beyond-its-limits_602834}; \url{https://huggingface.co/SamLowe/roberta-base-go_emotions/resolve/58b6c5b44a7a12093f782442969019c7e2982299/config.json}; \url{https://huggingface.co/mrm8488/deberta-v3-small-goemotions/resolve/25552893e88a2ba0918e763a66207f8edd4554ce/config.json}; \url{https://huggingface.co/microsoft/deberta-v3-small}.}
\label{tab:modelsizes}
\end{table*}

Table~\ref{tab:stageresources} reports usage by stage and separates recorded usage, estimates, and, for stages whose tokens cannot be recovered, the number of calls or outputs. The calibration samples are counted once, within the recorded usage. Cached-input and reasoning breakdowns that providers already include in their input or output totals are not added a second time; Gemini totals include its thinking tokens, and the separate cache fields of the Claude API are zero in every complete record. The two GoEmotions classifiers ran on CPU on an Apple M1 Pro laptop with 16 GB of memory (arm64 macOS, Python 3.9.6). The four $K = 8$ classification runs in April 2026 took 92, 213, 319, and 104 seconds of wall-clock time, 727.3 seconds in all, and the September re-run of 45 articles (720 segments) at $K = 16$ took 47 seconds; these timings cover the recorded runs, not the total CPU time of the project.

\fixtab{B6}
\begin{table*}[tp]
\centering
\footnotesize
\setlength{\tabcolsep}{4pt}
\begin{tabular}{>{\raggedright\arraybackslash}p{0.185\linewidth}>{\raggedright\arraybackslash}p{0.105\linewidth}>{\raggedright\arraybackslash}p{0.105\linewidth}>{\raggedright\arraybackslash}p{0.255\linewidth}>{\raggedright\arraybackslash}p{0.25\linewidth}}
\toprule
Stage & Recorded tokens (M) & Estimated tokens (M) & Calls or outputs & Basis \\
\midrule
Corpus cleaning and information extraction & 0.04 & — & 172 + 16 extraction starts; 43 re-extraction attempts; 181 retained cleaning judgments & Starts include failures, exclude skips; cleaning judgments are outputs, not calls. Do not add units. \\
Extraction review and adjudication & 0.13 & 0.69 & 90 review starts / same 90 responses; 86 historical reviews; 21 adjudications; 18 September re-review calls & Starts and retained responses overlap; historical counts are outputs; September is a separate call cohort. \\
Article generation and length regeneration & 2.46 & 2.33 & 1,232 logged-attempt lower bound; 1,080 final articles; 671 content-evidence records & Logged attempts are a request lower bound; outputs and content evidence overlap calls. Unmatched final responses are inferred, not directly logged. \\
Generation quality audit (fabrication, input usage, quotation, lead) & 13.32 & 16.65 & September: 252 successful calls (258 records); November: 1,437 successful calls (1,477 records); historical: 2,520 retained responses & September and November calls and historical outputs differ in basis and scope; do not add. \\
Three-rater VAD and Ekman-7 scoring (K=8) & 29.17 & — & 58,320 successful task calls / 58,986 records; 60,090 physical-attempt lower bound & One segment-task-rater response per call; 9,360 segments are not requests. Includes rescoring, failures and logged retries. \\
Three-round reader-distance questionnaire scoring & 32.03 & — & Original: 7,030 records / 7,017 ok; July third judge: 3,536 / 3,510 ok; September refresh: 421 / 405 success & One complete 12-item questionnaire per call; ledger status counts; legacy repairs are not new logged calls. \\
K=16 and judge scoring-stability checks & 2.74 & — & 6,308 successful task calls / 6,310 records & K=16 and stability samples, including partial refreshes; each repeat and task is a separate call. \\
Supplementary generation, prompt and reasoning-setting contrasts & 11.75 & — & 10,368 emotion scoring successes; 1,944 distance scoring successes; 284 generation records (273 with usage) & Separate scoring and generation units; generation includes rejected content; reused analyses issue no calls. \\
Development and superseded experiments & 3.77 & — & 719 distance-pilot records; 2,759 April exploratory scoring records & Includes failures and superseded scoring; not additional final articles. \\
Local classifiers and statistical analysis & — & — & Local inference, reused results, statistical runs; complete run count not recorded & No API token unit; recorded timings in local\_runs.csv; reused results issue no calls. \\
Total & 95.41 & 19.66 & documented and reconstructable subtotal 115.07M &  \\
\bottomrule
\end{tabular}
\caption{Resource use by stage, in millions of tokens. Recorded values are provider-returned usage summed from the call ledgers; estimated values are reconstructed from saved inputs and outputs, calibrated on recorded usage of the same model and task and tokenized offline, and are not billing records. Counts follow the unit of each stage: a segment-task-rater response is one call (the 9,360 segments are not 9,360 requests), a complete 12-item questionnaire is one call, and analyses that reuse saved scores issue no calls. Attempt counts marked as lower bounds include logged retries but not SDK-internal retries. Totals are computed before rounding. The subtotal is not a complete project total.}
\label{tab:stageresources}
\end{table*}

Not quantified, and not assumed to be zero, are the remaining usage of the early cleaning, extraction, normalization, and adjudication steps beyond the recorded and calibrated components; hidden reasoning in historical generation that cannot be recovered from the saved text; 51 logged generation records, counted over first-pass and regeneration attempts, that failed or returned no usable content (1 for GPT-5.4, 45 for Gemini 3.1 Pro, 5 for DeepSeek-V3.2); retries that were overwritten or never logged, including retries inside the client libraries; and the complete runtime of local classification and statistical analysis. No retry allowance, maximum-token value, file timestamp, or current list price is used in place of a recorded quantity.

\subsection{Models and their roles}
\label{app:B.8}
Table~\ref{tab:modelroles} sets every language model used in this work against the roles it plays, so that the overlaps between extraction, generation, rating and auditing can be seen in one place. Three of the six evaluated models also serve elsewhere in the pipeline. GPT-5.4 extracts the structured inputs and is one of the raters, Claude Sonnet 4.6 helps clean the reference texts and is one of the raters, and Gemini 3.1 Pro helps clean the reference texts, reviews extractions and judges the quality audit. Claude Opus 4.6 and DeepSeek V4 Pro are not evaluated, but each belongs to the family of an evaluated model.

\fixtab{B7}
\begin{table*}[tp]
\centering
\footnotesize
\setlength{\tabcolsep}{4pt}
\begin{tabular}{lccccccc}
\toprule
Model & Text cleaning & Extraction & Extraction review & Adjudication & Generation & Rating & Quality audit \\
\midrule
GPT-5.4 &  & \checkmark &  &  & \checkmark & \checkmark &  \\
Claude Opus 4.7 &  &  &  &  & \checkmark &  &  \\
Claude Sonnet 4.6 & \checkmark &  &  &  & \checkmark & \checkmark &  \\
Gemini 3.1 Pro & \checkmark &  & \checkmark &  & \checkmark &  & \checkmark \\
DeepSeek-V3.2 &  &  &  &  & \checkmark &  &  \\
Qwen3-Max &  &  &  &  & \checkmark &  &  \\
\midrule
DeepSeek V4 Pro &  &  &  &  &  & \checkmark &  \\
Claude Opus 4.6 &  &  & \checkmark & \checkmark &  &  & \checkmark \\
\bottomrule
\end{tabular}
\caption{Language models used in this work and their roles. Text cleaning means flagging non-news material in the reference texts, with every change decided by the authors (Appendix~\ref{app:A.4}). Extraction review and adjudication are described in Appendix~\ref{app:A.4} and the quality audit in Appendix~\ref{app:B.4}. The two GoEmotions classifiers of Appendix~\ref{app:F.1} are not language models and are omitted.}
\label{tab:modelroles}
\end{table*}

\section{Emotion Dynamics Measurement}
\label{app:C}

\subsection{Segmentation}
\label{app:C.1}
Sentence boundaries come from the spaCy en\_core\_web\_sm dependency parser. Let N be the number of non-punctuation tokens in the article and K the number of segments. For each k = 1, \ldots{}, $K-1$ the algorithm computes the target t\_k = k$\cdot$N/K, then places the k-th boundary at the sentence end whose cumulative token count is nearest to t\_k, with ties broken toward the earlier sentence and a constraint that every remaining segment keeps at least one sentence. The last segment takes the remainder. The procedure is deterministic and needs at least K sentences, which every article satisfies. Table~\ref{tab:segexample} shows the result for one generated article: eight segments of 126--162 words with boundaries falling on sentence ends. $K = 8$ is the primary granularity, yielding segments of roughly 90 words at the corpus's 737-word minimum, the range over which segment-level emotion scoring has been shown reliable \citep{teodorescu2023}; $K = 16$ is applied to a 78-article subset for the robustness check in Appendix~\ref{app:F.2}.

\fixtab{C1}
\begin{table*}[tp]
\centering
\footnotesize
\setlength{\tabcolsep}{4pt}
\begin{tabular}{rrrp{0.62\linewidth}}
\toprule
Segment & Words & Sentences & Opening sentence (truncated) \\
\midrule
1 & 126 & 4 & Three days after a catastrophic earthquake and tsunami tore through Japan's north-east coast, British \ldots{} \\
2 & 162 & 6 & Those figures offered only a partial glimpse of destruction that stretched across an entire \ldots{} \\
3 & 144 & 5 & An estimated 17,000 Britons live in Japan, most of them in Tokyo or Osaka, \ldots{} \\
4 & 150 & 5 & The team, which includes 59 search and rescue experts, four medics and two sniffer \ldots{} \\
5 & 153 & 5 & Aerial images of Ofunato indicated that many large buildings had been damaged but remained \ldots{} \\
6 & 146 & 6 & Prime Minister David Cameron was due to brief Members of Parliament on the situation \ldots{} \\
7 & 137 & 7 & The two governments were, he said, in close contact about the broader disaster response. \\
8 & 151 & 6 & "Unless you are missing and presumed dead, they are not interested," she said. \\
\bottomrule
\end{tabular}
\caption{Example of sentence-aware segmentation at K = 8. Article DAA\_007, Claude Sonnet 4.6, Skeleton-Plus-SIP condition (1169 words, the Case A article of §5.6). Segment 1 begins with the article headline. Boundaries fall on sentence ends nearest to k$\cdot$N/8 words.}
\label{tab:segexample}
\end{table*}

\subsection{Rater prompts}
\label{app:C.2}
Each segment is sent to each rater twice, once with the VAD prompt and once with the Ekman-7 prompt, and the rater sees only the segment text. The VAD prompt defines the three scales (0 = extremely negative, calm, or powerless; 0.5 = neutral or moderate; 1 = extremely positive, intense, or in control), asks for two-decimal estimates based on the segment as a whole rather than any single word, and requires a bare JSON object. The Ekman-7 prompt lists the seven categories with their GoEmotions constituents (Table~\ref{tab:goemotions}), asks for an independent value in [0,1] per category (multi-label; the values need not sum to one; a small non-zero value when any trace is present), and likewise requires a bare JSON object. The category scores are verbalized ratings of how strongly a segment expresses each category, not calibrated probabilities that the category is present; the analysis uses them only through their ordering within a segment, which selects the dominant category, and through comparisons between sources scored by the same raters with the same prompt.

\fixtab{C2}
\begin{table}[htbp]
\centering
\footnotesize
\setlength{\tabcolsep}{4pt}
\begin{tabular}{lp{0.55\linewidth}r}
\toprule
Ekman-7 category & GoEmotions constituents & n \\
\midrule
anger & anger, annoyance, disapproval & 3 \\
disgust & disgust & 1 \\
fear & fear, nervousness & 2 \\
joy & admiration, amusement, approval, caring, desire, excitement, gratitude, joy, love, optimism, pride, relief & 12 \\
sadness & disappointment, embarrassment, grief, remorse, sadness & 5 \\
surprise & confusion, curiosity, realization, surprise & 4 \\
neutral & neutral & 1 \\
\bottomrule
\end{tabular}
\caption{Ekman-7 categories and their GoEmotions constituents (Demszky et al., 2020). The same mapping appears verbatim in the Ekman-7 rater prompt and is used to aggregate the 28-class BERT classifiers of Appendix F to seven categories (3+1+2+12+5+4+1 = 28).}
\label{tab:goemotions}
\end{table}

The Ekman-7 prompt frames the task as multi-label classification in the GoEmotions sense and uses the word probability for the per-category values, but it defines those values as ratings of how strongly a segment expresses each category, independent across categories and not required to sum to one. The paper names that quantity for what it is, an uncalibrated multi-label emotion score, and reproduces the prompt exactly as run, since every score in the paper was produced under this wording. A number that an LLM verbalizes on request is not a calibrated estimate of the probability that a category is present, and scores assigned by an LLM judge have to be validated against human judgment rather than accepted at face value \citep{thakur2025}. Both points shape how the scores enter the analysis. No result reads them as probabilities: the dominant category of a segment is the category with the highest consensus score, so the entropy results use the scores only through their ordering within a segment, and the dominant-emotion variety judgments of \S\ref{sec:4.3} test that ordering against human annotators. The category means of Appendix~\ref{app:H.3} compare sources that were scored by the same three raters with the same prompt; they are comparisons within one instrument, not estimates of how often a category is present. Appendix~\ref{app:F.1} repeats the entropy comparison with BERT classifiers whose outputs are class probabilities and reproduces the direction of every human--LLM gap, and Table~\ref{tab:bert} reports the segment-level rank correlations between the two instruments. Both prompts were fixed before scoring began and used unchanged by all three raters; the $K = 16$ robustness check of Appendix~\ref{app:F.2} applied the same prompts with GPT-5.4 and Sonnet 4.6. The two prompts follow.

\Needspace{6\baselineskip}\noindent\textbf{\small\texttt{vad\_\allowbreak{}prompt.md}}\par\nopagebreak
\begin{Verbatim}
You are evaluating a segment from a news article on three emotional dimensions: Valence, Arousal, and Dominance.

Rate the segment on each dimension using a continuous scale from 0.0 to 1.0:

- Valence: 0.0 = extremely negative/unpleasant; 0.5 = neutral; 1.0 = extremely positive/pleasant.
- Arousal: 0.0 = completely calm/low-energy; 0.5 = moderate; 1.0 = highly intense/activating.
- Dominance: 0.0 = the content conveys powerlessness/submission; 0.5 = neutral; 1.0 = strong control/dominance.

Provide a fine-grained estimate to two decimal places. Base your judgment on the emotional content of the segment as a whole, not on any single word.

Return ONLY a JSON object with this exact structure (no extra text, no markdown, no commentary):

{"valence": <float>, "arousal": <float>, "dominance": <float>}

Segment:
"""
{SEGMENT_TEXT}
"""
\end{Verbatim}

\Needspace{6\baselineskip}\noindent\textbf{\small\texttt{ekman7\_\allowbreak{}prompt.md}}\par\nopagebreak
\begin{Verbatim}
You are classifying a segment from a news article using the Ekman 7-emotion taxonomy as operationalized by GoEmotions (Demszky et al., 2020).

For each of the 7 emotion categories below, assign a probability between 0.0 and 1.0 indicating how strongly the segment expresses that category. Multiple categories can have high probability (multi-label classification). Probabilities need not sum to 1. Even for emotions that seem weak, provide a non-zero probability if any trace is present.

The 7 categories (with their constituent fine-grained emotions for reference):

- anger: anger, annoyance, disapproval
- disgust: disgust
- fear: fear, nervousness
- joy: admiration, amusement, approval, caring, desire, excitement, gratitude, joy, love, optimism, pride, relief
- sadness: disappointment, embarrassment, grief, remorse, sadness
- surprise: confusion, curiosity, realization, surprise
- neutral: neutral / no clear emotion

Provide a fine-grained estimate to two decimal places. Base your judgment on the emotional content of the segment as a whole.

Return ONLY a JSON object with this exact structure (no extra text, no markdown, no commentary):

{"anger": <float>, "disgust": <float>, "fear": <float>, "joy": <float>, "sadness": <float>, "surprise": <float>, "neutral": <float>}

Segment:
"""
{SEGMENT_TEXT}
"""
\end{Verbatim}

\subsection{Raters and API settings}
\label{app:C.3}
Table~\ref{tab:raters} lists the endpoint, exact model identifier, decoding settings, and access period of each rater, for this track and for the Reader Emotional Distance track of Appendix~\ref{app:D}. Every rater received the same prompts and the same segments. Sonnet 4.6 and DeepSeek V4 Pro ran at temperature 0; the GPT-5.4 Responses endpoint does not expose a temperature parameter, so its sampling was model-controlled with reasoning disabled. The $K = 16$ subset was scored by GPT-5.4 and Sonnet 4.6.

\fixtab{C4}
\begin{table*}[tp]
\centering
\footnotesize
\setlength{\tabcolsep}{4pt}
\begin{tabular}{lp{0.12\linewidth}p{0.17\linewidth}p{0.15\linewidth}p{0.19\linewidth}p{0.115\linewidth}}
\toprule
Rater & Track & Endpoint & Model identifier & Settings & Accessed \\
\midrule
GPT-5.4 & Emotion Dynamics & OpenAI Responses API & gpt-5.4 (returned gpt-5.4-2026-03-05) & reasoning off; temperature not exposed; maximum output tokens: 512 & May and September 2026 \\
 & Reader Emotional Distance & OpenAI Chat Completions API & gpt-5.4 & temperature 0; 3 runs per article & May and September 2026 \\
Claude Sonnet 4.6 & Emotion Dynamics & Anthropic API (22\% of calls via an OpenRouter endpoint to the same model) & claude-sonnet-4-6 & temperature 0; maximum output tokens: 512 & May and September 2026 \\
 & Reader Emotional Distance & Anthropic API (4\% of calls via an OpenRouter endpoint to the same model) & claude-sonnet-4-6 & temperature 0; 3 runs per article & May and September 2026 \\
DeepSeek V4 Pro & Emotion Dynamics & DeepSeek API & deepseek-v4-pro & temperature 0; thinking off; maximum output tokens: 512 & July and September 2026 \\
 & Reader Emotional Distance & DeepSeek API & deepseek-v4-pro & temperature 0; thinking off; 3 runs per article & July and September 2026 \\
\bottomrule
\end{tabular}
\caption{The three LLM raters: endpoint, exact model identifier, decoding settings, and access period, by track.}
\label{tab:raters}
\end{table*}

Every call is written to a ledger with its outcome, and a call that failed was repeated until it succeeded, so the released scores cover all 9,360 segments for each rater and task, and every retained response parsed into the full three VAD values or seven category scores. In the released ledger for GPT-5.4 and Sonnet 4.6, 126 calls ended in an API rejection, all from Sonnet 4.6 and all account-quota errors (HTTP 400); they were completed through an alternative endpoint, and no GPT-5.4 call failed. The DeepSeek V4 Pro run logged 527 calls that failed before succeeding on a later attempt, 525 of them API rejections, almost all quota errors (HTTP 402), and 2 malformed-JSON responses; across all attempts it recorded 1,045 quota rejections, 24 timeouts, 15 connection errors, and 11 malformed-JSON responses. The $K = 16$ subset completed without a failed call.

\subsection{Agreement and stability}
\label{app:C.4}
Table~\ref{tab:irr} reports pairwise Spearman correlations \citep{spearman1904} and intraclass correlations \citep{shrout1979} over the 9,360 segments. On VAD, pairwise $\rho$ ranges from 0.811 to 0.969, and the reliability of the three-rater mean, ICC(2,k), is 0.930--0.964. On the seven categories, $\rho$ ranges from 0.538 (surprise, GPT-5.4 $\times$ DeepSeek V4 Pro) to 0.946 (sadness, GPT-5.4 $\times$ Sonnet 4.6), with ICC(2,k) of 0.814--0.958; the two lowest-agreement categories are surprise and disgust. The GPT-5.4 $\times$ Sonnet 4.6 pair agrees most closely on every dimension, and the pairs involving DeepSeek V4 Pro agree least on joy and surprise. Within-rater stability was measured by calling GPT-5.4 and Sonnet 4.6 five times on each of 20 segments for both tasks: the mean standard deviation across the five replicates is 0.018 (VAD) and 0.028 (Ekman-7) for GPT-5.4 and 0.004 and 0.008 for Sonnet 4.6, so repeated querying moves a score by less than 0.03 on average. On an extended 30-segment sample for surprise and disgust, the mean Spearman correlation among replicates is 0.87--0.96 for GPT-5.4 and 0.97--0.98 for Sonnet 4.6.

\fixtab{C3}
\begin{table*}[tp]
\centering
\footnotesize
\setlength{\tabcolsep}{4pt}
\begin{tabular}{lrrrrr}
\toprule
Dimension & $\rho$ GPT $\times$ Sonnet & $\rho$ GPT $\times$ DeepSeek & $\rho$ Sonnet $\times$ DeepSeek & ICC(2,1) & ICC(2,k) \\
\midrule
Valence & 0.969 & 0.906 & 0.906 & 0.899 & 0.964 \\
Arousal & 0.931 & 0.870 & 0.892 & 0.816 & 0.930 \\
Dominance & 0.889 & 0.811 & 0.861 & 0.839 & 0.940 \\
Anger & 0.893 & 0.856 & 0.847 & 0.701 & 0.875 \\
Disgust & 0.870 & 0.792 & 0.805 & 0.594 & 0.814 \\
Fear & 0.939 & 0.876 & 0.872 & 0.838 & 0.940 \\
Joy & 0.892 & 0.683 & 0.677 & 0.767 & 0.908 \\
Sadness & 0.946 & 0.865 & 0.869 & 0.884 & 0.958 \\
Surprise & 0.718 & 0.538 & 0.595 & 0.594 & 0.815 \\
Neutral & 0.879 & 0.806 & 0.796 & 0.722 & 0.886 \\
\bottomrule
\end{tabular}
\caption{Inter-rater agreement on the Emotion Dynamics track at K = 8. n = 9,360 segments (1,170 articles $\times$ 8). $\rho$ = pairwise Spearman correlation of per-segment scores; ICC(2,1) = reliability of a single rater, ICC(2,k) = reliability of the three-rater mean, which is the consensus score used throughout.}
\label{tab:irr}
\end{table*}

\subsection{Metric definitions and the range of the entropy metric}
\label{app:C.5}
The seven article-level metrics of \S\ref{sec:4.1} are defined as follows, and Table~\ref{tab:metricref} summarizes how each measure of the two tracks is read.

\begin{equation}
\begin{gathered}\text{peak\_position}_X = \frac{\arg\max_k X_k}{K} \in (0,1] \\[2pt] \text{variability}_X = \sqrt{\tfrac{1}{K}\textstyle\sum_{k=1}^{K}(X_k - \bar{X})^2} \\[2pt] \text{emotional\_entropy} = -\sum_{c \in \mathcal{C}} f_c \log_2 f_c\end{gathered}
\end{equation}

Emotional entropy is the Shannon entropy of the distribution of dominant categories over the segments, the information-theoretic form of the Boltzmann--Gibbs entropy of statistical mechanics \citep{boltzmann1877,gibbs1902}. At $K = 8$ its range is 0--2.75 bits: 0 when all eight segments share one dominant category, 2.75 when they spread over all seven categories (one category in two segments, each of the other six in one); the unconstrained maximum $\log_2 7 \approx 2.81$ bits is not attainable with eight segments. If the segments split evenly between two dominant categories---four and four---the entropy is 1 bit. No article in the corpus exceeds 2.16 bits, which corresponds to five distinct dominant categories. The entropy is computed over the frequencies of dominant categories across segments, not over the seven scores of any segment, so it depends on the scores only through their ordering within each segment.

\fixtab{C5}
\begin{table*}[tp]
\centering
\footnotesize
\setlength{\tabcolsep}{4pt}
\begin{tabular}{>{\raggedright\arraybackslash}p{0.14\linewidth}>{\raggedright\arraybackslash}p{0.21\linewidth}>{\raggedright\arraybackslash}p{0.31\linewidth}>{\raggedright\arraybackslash}p{0.26\linewidth}}
\toprule
Track & Measure & What it captures & How to read it \\
\midrule
Emotion Dynamics & Variability (valence, arousal, dominance) & Standard deviation of the eight segment scores on that dimension & Higher means larger swings within the article; lower means a flatter arc \\
 & Peak position (valence, arousal, dominance) & Index of the highest-scoring segment divided by $K$, in (0, 1] & Lower means the peak falls earlier in the article \\
 & Dominant-emotion entropy & Shannon entropy of the dominant categories of the eight segments, 0 to 2.75 bits & Higher means more distinct dominant emotions; 0 means one category throughout \\
\midrule
Reader Emotional Distance & Social/\allowbreak narrative positioning & Whether events are presented through institutions and roles or through identifiable individuals & 1 to 5; higher means more institutional \\
 & Concreteness–\allowbreak abstraction & Whether the language is tangible and scene-level or formal and conceptual & 1 to 5; higher means more abstract \\
 & Temporal immediacy & Whether the event reads as still unfolding or as completed and retrospective & 1 to 5; higher means more retrospective \\
 & Interpretive framing & Whether the article reports the facts or interprets their significance & 1 to 5; higher means more interpretation \\
\bottomrule
\end{tabular}
\caption{How to read the measures of the two tracks. The Emotion Dynamics measures are computed per article from the consensus scores of its $K$ = 8 segments (§4.1); each Reader Emotional Distance dimension is the mean of three questionnaire items scored after reading the whole article (§4.2).}
\label{tab:metricref}
\end{table*}

\section{Reader Emotional Distance Scale}
\label{app:D}

\subsection{Scale}
\label{app:D.1}
Table~\ref{tab:scale} lists the twelve items with their keying and provenance. Each of the four dimensions has three items, two keyed so that a higher rating means greater distance and one reverse-keyed and transformed as 6 $-$ x before aggregation. Eight items were written for this work. Four adapt the wording of existing instruments to the reading of news text: Q2 from the Narrative Engagement Scale \citep{busselle2009}, Q4 and Q12 from the Transportation Scale \citep{green2000}, and Q7 from the temporal-distance items of \citet{spence2012}. Ratings use a 1--5 format anchored on how well the statement describes the article (1 = not at all, 5 = fully and accurately). The dimension score is the mean of its three items, and the article score is the mean of the four dimensions. The spatial dimension of Construal Level Theory is not represented, because in news it functions as factual identification rather than emotional positioning. Social/Narrative Positioning asks whether events are presented through institutions or through identifiable individuals; Concreteness--Abstraction whether the language is tangible and scene-level or formal and conceptual; Temporal Immediacy whether the event reads as currently unfolding or as completed and retrospective; and Interpretive Framing whether the article reports facts or interprets their significance.

\fixtab{D1}
\begin{table*}[tp]
\centering
\footnotesize
\setlength{\tabcolsep}{4pt}
\begin{tabular}{llp{0.52\linewidth}cp{0.2\linewidth}}
\toprule
Item & Dim. & Statement & Key & Source \\
\midrule
Q1 & D1 & This article's events are mainly driven by the actions or statements of organizations and official roles rather than by named individual people. & + & new \\
Q2 & D1 & This article presents the events through the experiences, actions, or perspectives of identifiable individuals. & R & adapted: NES item NP4 (Busselle \& Bilandzic, 2009) \\
Q3 & D1 & The human actors in this article are mostly referred to as groups, institutions, roles, or unnamed categories rather than named or individualized people. & + & new \\
Q4 & D2 & This article uses everyday, tangible language rather than formal, technical, or conceptual terminology. & R & adapted: TS item 1 (Green \& Brock, 2000) \\
Q5 & D2 & The language in this article tends toward abstract, generalized expression rather than vivid, scene-level description of specific actions and events. & + & new \\
Q6 & D2 & This article explains events mainly through broader patterns, trends, or systemic analysis rather than through specific scenes or individual cases. & + & new \\
Q7 & D3 & This article uses present-tense narration, direct quotes, or real-time descriptions that make the events feel as though they are happening now rather than being recounted after the fact. & R & adapted: temporal-distance items (Spence et al., 2012) \\
Q8 & D3 & This article frames the events through broad temporal references or long-range time spans rather than through close, moment-by-moment temporal detail. & + & new \\
Q9 & D3 & This article reads as a completed, after-the-fact account rather than a story still unfolding. & + & new \\
Q10 & D4 & This article goes beyond reporting facts and actively interprets the meaning or significance of the events described. & + & new \\
Q11 & D4 & This article primarily reports what happened without interpreting why the events matter or what they mean. & R & new \\
Q12 & D4 & This article contains the writer's own analytical commentary beyond simply reporting what happened and what sources said. & + & adapted: TS item 8 (Green \& Brock, 2000) \\
\bottomrule
\end{tabular}
\caption{The 12-item reader emotional distance scale, with keying and item provenance. D1 = social/narrative positioning, D2 = concreteness–abstraction, D3 = temporal immediacy, D4 = interpretive framing. Key: + = higher rating means greater distance; R = reverse-keyed, transformed as 6 $-$ x before aggregation. NES = Narrative Engagement Scale; TS = Transportation Scale.}
\label{tab:scale}
\end{table*}

\subsection{Administration}
\label{app:D.2}
The respondent prompt casts the rater as a linguistic analyst, presents the full article, and lists the twelve statements grouped under their dimension names; for each statement the rater returns an integer score and a one- to two-sentence rationale in a fixed JSON format. The prompt follows verbatim. Each of the three raters (Table~\ref{tab:raters}) completed the questionnaire three times per article. Temperature 0 does not make a service call fully deterministic, so the three runs serve as replicates and the median removes single-run deviations; their agreement is reported in D.3.

The scoring runs were logged call by call. For GPT-5.4 and Sonnet 4.6, 13 of 7,030 logged calls returned an error, 10 of them connection errors, and every affected questionnaire was recovered. For DeepSeek V4 Pro, 26 of 3,536 logged calls failed, 24 quota rejections and 2 connection errors, all re-called. All 10,530 retained questionnaires (three raters $\times$ 1,170 articles $\times$ three runs) parse into twelve scored items.

The per-item score of a rater is the median of its three runs; dimension scores follow from the item scores as in D.1, and the three raters' dimension scores are averaged into the per-article values used in \S\ref{sec:5}. Human-vs-LLM tests are run within rater, one test per rater and dimension, so that differences in rater calibration cannot produce a spurious gap.

\Needspace{6\baselineskip}\noindent\textbf{\small\texttt{prompt\_\allowbreak{}template.txt}}\par\nopagebreak
\begin{Verbatim}
You are an expert linguistic analyst evaluating news articles. Your task is to assess how a news article constructs psychological distance through its language choices.

You will read one news article and rate 12 statements about the article's linguistic features. Each statement should be rated on a scale from 1 to 5:

1 = The statement does not describe this article at all
2 = The statement slightly describes this article
3 = The statement moderately describes this article
4 = The statement mostly describes this article
5 = The statement fully and accurately describes this article

For each statement, provide:
- A score (integer from 1 to 5)
- A brief rationale (1-2 sentences explaining your rating)

Here are the 12 statements to evaluate:

**Dimension 1: Social/Narrative Positioning**
Q1. This article's events are mainly driven by the actions or statements of organizations and official roles rather than by named individual people.
Q2. This article presents the events through the experiences, actions, or perspectives of identifiable individuals.
Q3. The human actors in this article are mostly referred to as groups, institutions, roles, or unnamed categories rather than named or individualized people.

**Dimension 2: Concreteness–Abstraction**
Q4. This article uses everyday, tangible language rather than formal, technical, or conceptual terminology.
Q5. The language in this article tends toward abstract, generalized expression rather than vivid, scene-level description of specific actions and events.
Q6. This article explains events mainly through broader patterns, trends, or systemic analysis rather than through specific scenes or individual cases.

**Dimension 3: Temporal Immediacy**
Q7. This article uses present-tense narration, direct quotes, or real-time descriptions that make the events feel as though they are happening now rather than being recounted after the fact.
Q8. This article frames the events through broad temporal references or long-range time spans rather than through close, moment-by-moment temporal detail.
Q9. This article reads as a completed, after-the-fact account rather than a story still unfolding.

**Dimension 4: Interpretive Framing**
Q10. This article goes beyond reporting facts and actively interprets the meaning or significance of the events described.
Q11. This article primarily reports what happened without interpreting why the events matter or what they mean.
Q12. This article contains the writer's own analytical commentary beyond simply reporting what happened and what sources said.

---

**ARTICLE TO EVALUATE:**

{article_text}

---

**IMPORTANT:** Respond ONLY with a valid JSON object. Do not include any text before or after the JSON. Use the following exact format:

{
  "Q1": {"score": <int 1-5>, "rationale": "<string>"},
  "Q2": {"score": <int 1-5>, "rationale": "<string>"},
  "Q3": {"score": <int 1-5>, "rationale": "<string>"},
  "Q4": {"score": <int 1-5>, "rationale": "<string>"},
  "Q5": {"score": <int 1-5>, "rationale": "<string>"},
  "Q6": {"score": <int 1-5>, "rationale": "<string>"},
  "Q7": {"score": <int 1-5>, "rationale": "<string>"},
  "Q8": {"score": <int 1-5>, "rationale": "<string>"},
  "Q9": {"score": <int 1-5>, "rationale": "<string>"},
  "Q10": {"score": <int 1-5>, "rationale": "<string>"},
  "Q11": {"score": <int 1-5>, "rationale": "<string>"},
  "Q12": {"score": <int 1-5>, "rationale": "<string>"}
}
\end{Verbatim}

\subsection{Agreement}
\label{app:D.3}
Table~\ref{tab:irrdist} reports agreement between raters and stability within raters. Across the three rater pairs, dimension-level Pearson r ranges from 0.525 to 0.832: highest on interpretive framing and social/narrative positioning for the GPT-5.4 $\times$ Sonnet 4.6 pair, lowest on temporal immediacy for the two pairs involving DeepSeek V4 Pro. Within-rater ICC(2,1) across the three runs ranges from 0.748 to 0.968, with 11 of 12 rater-by-dimension cells above 0.83; temporal immediacy is again the least stable dimension, and its items Q7 and Q9 have the weakest item-level agreement between raters (r 0.35--0.62). Removing Q9 changes the dimension's inter-rater r by at most 0.08, so the dimension is retained in its three-item form.

\fixtab{D2}
\begin{table*}[tp]
\centering
\footnotesize
\setlength{\tabcolsep}{4pt}
\begin{tabular}{l>{\centering\arraybackslash}p{0.10\linewidth}>{\centering\arraybackslash}p{0.10\linewidth}>{\centering\arraybackslash}p{0.10\linewidth}>{\centering\arraybackslash}p{0.10\linewidth}>{\centering\arraybackslash}p{0.10\linewidth}>{\centering\arraybackslash}p{0.10\linewidth}}
\toprule
Dimension & r GPT $\times$ Sonnet & r GPT $\times$ DeepSeek & r Sonnet $\times$ DeepSeek & ICC GPT-5.4 & ICC Sonnet 4.6 & ICC DeepSeek V4 Pro \\
\midrule
Social/\allowbreak narrative positioning & 0.832 & 0.773 & 0.680 & 0.968 & 0.968 & 0.923 \\
Concreteness–\allowbreak abstraction & 0.752 & 0.781 & 0.751 & 0.943 & 0.936 & 0.883 \\
Temporal immediacy & 0.703 & 0.545 & 0.525 & 0.845 & 0.865 & 0.748 \\
Interpretive framing & 0.832 & 0.717 & 0.700 & 0.930 & 0.929 & 0.831 \\
\bottomrule
\end{tabular}
\caption{Inter-rater and within-rater agreement on the Reader Emotional Distance track. n = 1,170 articles. r = Pearson correlation between two raters' dimension scores (per-item median of three runs, reverse-keyed items transformed, mean of three items). ICC = within-rater ICC(2,1) across the three runs, at the dimension level.}
\label{tab:irrdist}
\end{table*}

\subsection{Internal consistency and dimension structure}
\label{app:D.4}
Table~\ref{tab:psychometrics} reports Cronbach's $\alpha$ \citep{cronbach1951} for each dimension and the correlations among dimensions. Three dimensions are internally consistent for every rater ($\alpha$ 0.82--0.95); temporal immediacy is weaker (0.58--0.78), which matches its lower agreement in D.3, so its results should be read with more caution than the other three. The dimensions are related but not redundant. Social/narrative positioning and concreteness--abstraction correlate at r = 0.77 (0.75 after partialling out topic), as institutional actors and abstract language tend to co-occur in the same articles; the remaining pairs correlate at 0.29--0.62. Interpretive framing, the dimension with the largest human--LLM gap in \S\ref{sec:5.3}, correlates with the others at only 0.38--0.62, so that gap is not a restatement of the positioning or abstraction gaps.

\fixtab{D3}
\begin{table*}[tp]
\centering
\footnotesize
\setlength{\tabcolsep}{4pt}
\begin{tabular}{l>{\centering\arraybackslash}p{0.085\linewidth}>{\centering\arraybackslash}p{0.085\linewidth}>{\centering\arraybackslash}p{0.085\linewidth}>{\centering\arraybackslash}p{0.085\linewidth}>{\centering\arraybackslash}p{0.085\linewidth}>{\centering\arraybackslash}p{0.045\linewidth}>{\centering\arraybackslash}p{0.045\linewidth}>{\centering\arraybackslash}p{0.045\linewidth}>{\centering\arraybackslash}p{0.045\linewidth}}
\toprule
Dimension & $\alpha$ GPT-5.4 & $\alpha$ Sonnet 4.6 & $\alpha$ DeepSeek V4 Pro & $\alpha$ rater mean (all) & $\alpha$ rater mean (human) & r D1 & r D2 & r D3 & r D4 \\
\midrule
Social/\allowbreak narrative positioning & 0.95 & 0.93 & 0.89 & 0.96 & 0.96 & 1.00 & 0.77 & 0.29 & 0.38 \\
Concreteness–\allowbreak abstraction & 0.82 & 0.86 & 0.88 & 0.90 & 0.89 & 0.77 & 1.00 & 0.55 & 0.62 \\
Temporal immediacy & 0.58 & 0.61 & 0.78 & 0.72 & 0.68 & 0.29 & 0.55 & 1.00 & 0.47 \\
Interpretive framing & 0.91 & 0.89 & 0.94 & 0.95 & 0.96 & 0.38 & 0.62 & 0.47 & 1.00 \\
\bottomrule
\end{tabular}
\caption{Internal consistency and inter-dimension correlations of the distance scale. $\alpha$ = Cronbach's alpha over the three items of a dimension, computed on per-article item scores (per-item median of three runs, reverse-keyed items transformed); "rater mean" uses the three raters' averaged item scores, over all 1,170 articles or the 90 human articles. r = Pearson correlation between dimension scores averaged over raters, n = 1,170.}
\label{tab:psychometrics}
\end{table*}

\section{Human Validation Materials}
\label{app:E}

\subsection{Design}
\label{app:E.1}
Table~\ref{tab:validationdesign} summarizes the four studies, numbered as in the annotation instrument and the released task mapping (task codes RDP, SIPD, ARP and EDG). All four use the same protocol: an annotator reads blinded material tied to a single reference article and makes a forced choice between two sides, labelled Article A and Article B (Region A and Region B in Study 3). Sources, models, conditions, identifiers and machine scores are hidden. Studies 1 and 2 show full articles and ask one question per distance dimension, with the three scale items of that dimension displayed as its definition and reverse-keyed items marked as such, so that the human task corresponds to the rater task at the level of dimensions. Study 3 shows two regions of two segments each from one article, one region made of two segments with higher consensus arousal and the other of two with lower, each in original order, and asks which reads as the high-arousal part. Study 4 shows three segments per side in original order and asks which side changes dominant emotion more. Study 1 adds eight human--human and eight LLM--LLM pairs to its 36 human--LLM pairs, and Study 4 adds eight human--human and eight GPT-5.4--GPT-5.4 pairs to its 12 human--GPT-5.4 pairs, so that the direction of the scores is also tested within a source type. The materials of each study were selected by the rules given in Table~\ref{tab:validationdesign}.

\fixtab{E1}
\begin{table*}[tp]
\centering
\footnotesize
\setlength{\tabcolsep}{4pt}
\begin{tabular}{>{\raggedright\arraybackslash}p{0.095\linewidth}>{\raggedright\arraybackslash}p{0.065\linewidth}>{\raggedright\arraybackslash}p{0.120\linewidth}>{\raggedright\arraybackslash}p{0.120\linewidth}>{\raggedright\arraybackslash}p{0.145\linewidth}>{\raggedright\arraybackslash}p{0.135\linewidth}>{\raggedright\arraybackslash}p{0.190\linewidth}}
\toprule
Study & Finding & Comparison & Unit shown & Judgment & Sample & Selection rule \\
\midrule
1 Reader distance (RDP) & §5.3 & Human vs. paired LLM-SO; human vs. human; LLM-SO vs. LLM-SO & Full articles & For each of the four dimensions, which article places the reader farther & 52 pairs: 36 same-event human–LLM, 8 same-topic human–human, 8 same-event LLM–LLM; all nine topics, all six LLMs & Rater-averaged interpretive-framing difference $\geq$ 1 point; no tie on any dimension (four registered exceptions); word-count ratio $\leq$ 1.8 \\
2 SIP ablation (SIPD) & §5.5 & Same reference article, same LLM: SO vs. SIP & Full articles & As in Study 1 & 15 pairs; 6 topics, 5 LLMs & SO scored farther than SIP on all four dimensions \\
3 Arousal region (ARP) & §5.1 & Human vs. paired LLM-SO, Disasters and Accidents & One article; two regions of two segments each, higher- vs. lower-arousal by consensus score & Which region reads as the high-arousal part & 17 article tasks forming 12 human–LLM comparisons (5 human articles reused) & Mean arousal gap between the two regions $\geq$ 0.15 in both articles of a comparison; LLM high region earlier than the human's \\
4 Dominant-emotion variety (EDG) & §5.2 & Human vs. paired GPT-5.4-SO; human vs. human; GPT-5.4 vs. GPT-5.4 & Three segments per side, original order & Which side changes dominant emotion more across its three segments & 28 pairs: 12 same-article human–GPT-5.4, 8 same-topic human–human, 8 same-topic GPT-5.4–GPT-5.4 & Richer side: three segments with three distinct dominant categories; single side: one category (its whole article single-category in the 16 same-topic pairs); top-label margin $\geq$ 0.05 and word-count ratio $\leq$ 2 in the same-topic pairs \\
\bottomrule
\end{tabular}
\caption{Design of the four human validation studies, numbered as in the annotation instrument. All are blinded forced-choice comparisons: sources, models, conditions, identifiers and scores are hidden, and each task is judged by four annotators, two with the sides in each order. Paired LLM articles are those written from the same reference article; SO = Skeleton-Only, SIP = Skeleton-Plus-SIP.}
\label{tab:validationdesign}
\end{table*}

Seven annotators took part, all with English-medium academic backgrounds. Two are authors of this paper and five are graduate students outside the research team. The five external annotators alone agree with the machine scores in 74\%, 63\%, 74\% and 79\% of judgments in Studies 1 to 4, and the task-level sign test is significant in each (Appendix~\ref{app:E.5}). Every task was judged by four of them, two with the sides in a fixed order and two with the sides swapped, so that each side appeared in each position twice; swapping exchanged whole articles or whole regions and never reordered segments. The two authors completed all 112 tasks and the other five completed 44 or 45 each, for 448 judgments. The study ran as an offline web package: each annotator opened a local page without internet access, entered an assigned code, and saw only their own tasks, with the article text in English on the left and the questions on the right; the instructions, which give the English scale items verbatim with Chinese translations, were available on every page and as a document in the package. The Chinese translations accompanied the English items without replacing them and were not back-translated. Answers were saved locally and exported as a file that the researchers map back to the hidden sides. Annotators were asked to judge independently, could look up individual words or phrases, and were told not to translate whole texts or to let an AI tool compare, score or choose; each task closed with a confirmation that the judgment was the annotator's own. In Studies 1 and 4, after the main judgment, annotators also indicated which side read as AI-generated. This question serves two purposes. On the human--LLM pairs, where one side is in fact an LLM article, it measures whether readers can tell; on every pair, including the human--human and LLM--LLM pairs, it lets us ask which judged property goes with an impression of AI authorship, by relating the side named as AI to the side chosen in the main judgment. E.4 reports both. No personal information was collected.

\subsection{Instructions}
\label{app:E.2}
The instructions below are translated from the Chinese annotation guide; the English scale items were shown verbatim with Chinese translations.

\paragraph{Studies 1 and 2 (reader distance).}
``Each task provides two full articles, Article A and Article B. Distance here means whether the writing brings the reader close to specific people, scenes and developments, or observes, summarizes and analyzes the event from outside; it does not depend on how far away the event happened or on whether you like the topic. For each of the four dimensions, choose the article that is farther; the four choices may fall on different articles. Each dimension has three English reference statements with Chinese translations. They do not all point the same way, since some describe closer writing and some farther, so judge the dimension as a whole rather than scoring each statement. D1, social/narrative positioning: through whom are the events presented? The farther the article relies on institutions, official roles, groups or unnamed categories rather than on the experiences and perspectives of identifiable individuals, the greater the distance; do not simply count names, since a named official may still appear only in an official role. D2, concreteness--abstraction: the more formal, conceptual or generalized the language, and the more the article explains through patterns, trends or systemic analysis rather than specific scenes and cases, the greater the distance. D3, temporal immediacy: the less the article creates a sense of events happening now, and the more it reads as a completed account over broad time spans, the greater the distance; this concerns the narration, not how long ago the event happened. D4, interpretive framing: the more the writer interprets the meaning or significance of the events and adds analytical commentary beyond the facts and the sources' statements, the greater the distance. Choose one side even when the difference is small.'' Study 1 then asks: ``Which article reads more like AI-generated text? Answer from your own impression of AI-generated writing; this does not mean that one article is human and the other AI. Answer the distance questions first.''

\paragraph{Study 3 (arousal region).}
``Each task provides Region A and Region B, two groups of two segments from the same article; the segments need not be adjacent, but within a group they appear in their original order. Arousal is how activated the emotion in the text is: low when calm and relaxed, high when alert, tense, excited or agitated. Positive and negative emotions can both be high in arousal. Which group reads more like the high-arousal region of the article? Judge each group as a whole.''

\paragraph{Study 4 (dominant-emotion variety).}
``Each task shows Article A and Article B, but only three segments of each, in their original order. The dominant emotion of a segment is the category it expresses most; a segment may contain several emotions, and you judge the one that dominates. Use the seven categories and their constituent emotions listed in the guide (Table~\ref{tab:goemotions}); different emotions in the same category count as one category. First decide the dominant category of each segment, then compare how many different categories the three segments on each side show, counting a repeated category once and neutral as a category. Which side shows more different dominant-emotion categories? Choose one side even when the difference is small.'' Study 4 then asks: ``Which group of segments reads more like AI-generated text?''

Before submitting each task, annotators confirmed that the answer was their own judgment after reading the material, without an AI tool evaluating or answering for them, and that they had not chosen on the basis of a full translation of the text.

\subsection{Results}
\label{app:E.3}
Table~\ref{tab:validationresults} reports, for each study and judgment, the number of tasks and judgments, the majority vote per task (four votes; a 2:2 tie is kept as a tie and counted as disagreement), the share of judgments that chose the side predicted by the machine scores with its Wilson 95\% interval, a two-sided exact binomial test of the agreement share against 50\%, and Krippendorff's $\alpha$ \citep[nominal;][]{krippendorff2013} among annotators. Tasks on which the machine scores tie on a dimension (the four registered cells of Study 1) are excluded from that dimension's denominator, and human--human and LLM--LLM pairs are reported separately from human--LLM pairs. Every judgment was retained; each task closed with the independent-judgment confirmation.

\fixtab{E2}
\begin{table*}[tp]
\centering
\footnotesize
\setlength{\tabcolsep}{4pt}
\begin{tabular}{>{\raggedright\arraybackslash}p{0.085\linewidth}>{\raggedright\arraybackslash}p{0.185\linewidth}>{\raggedright\arraybackslash}p{0.045\linewidth}>{\raggedright\arraybackslash}p{0.075\linewidth}>{\raggedright\arraybackslash}p{0.088\linewidth}>{\raggedright\arraybackslash}p{0.115\linewidth}>{\raggedright\arraybackslash}p{0.155\linewidth}>{\raggedright\arraybackslash}p{0.055\linewidth}>{\raggedright\arraybackslash}p{0.035\linewidth}}
\toprule
Study & Judgment & Pairs & Tasks (cells) & Judgments & Majority agree (ties) & Agreement share [Wilson 95\% CI] & p & $\alpha$ \\
\midrule
1 Reader distance & D1 social/narrative positioning (all pairs) & 52 & 49 & 196 & 44 of 49 (4 ties) & 85.7 [80.1, 89.9] & <0.001 & 0.53 \\
1 Reader distance & D2 concreteness–abstraction (all pairs) & 52 & 52 & 208 & 43 of 52 (5 ties) & 79.8 [73.8, 84.7] & <0.001 & 0.45 \\
1 Reader distance & D3 temporal immediacy (all pairs) & 52 & 51 & 204 & 42 of 51 (2 ties) & 80.4 [74.4, 85.3] & <0.001 & 0.62 \\
1 Reader distance & D4 interpretive framing (all pairs) & 52 & 52 & 208 & 42 of 52 (7 ties) & 81.3 [75.4, 86.0] & <0.001 & 0.46 \\
1 Reader distance & D1–D4 all four dimensions (all pairs) & 52 & 204 & 816 & 171 of 204 (18 ties) & 81.7 [78.9, 84.2] & <0.001 & 0.51 \\
1 Reader distance & D1–D4 all four dimensions (human–LLM pairs) & 36 & 140 & 560 & 130 of 140 (8 ties) & 89.6 [86.8, 91.9] & <0.001 & 0.66 \\
1 Reader distance & D1–D4 all four dimensions (human–human pairs) & 8 & 32 & 128 & 21 of 32 (3 ties) & 65.6 [57.0, 73.3] & <0.001 & 0.31 \\
1 Reader distance & D1–D4 all four dimensions (LLM–LLM pairs) & 8 & 32 & 128 & 20 of 32 (7 ties) & 63.3 [54.7, 71.1] & 0.003 & 0.05 \\
2 SIP ablation & D1 social/narrative positioning (SO vs. SIP pairs) & 15 & 15 & 60 & 13 of 15 (1 tie) & 75.0 [62.8, 84.2] & <0.001 & 0.18 \\
2 SIP ablation & D2 concreteness–abstraction (SO vs. SIP pairs) & 15 & 15 & 60 & 12 of 15 (2 ties) & 73.3 [61.0, 82.9] & <0.001 & 0.17 \\
2 SIP ablation & D3 temporal immediacy (SO vs. SIP pairs) & 15 & 15 & 60 & 9 of 15 (5 ties) & 71.7 [59.2, 81.5] & 0.001 & 0.23 \\
2 SIP ablation & D4 interpretive framing (SO vs. SIP pairs) & 15 & 15 & 60 & 10 of 15 (4 ties) & 75.0 [62.8, 84.2] & <0.001 & 0.32 \\
2 SIP ablation & D1–D4 all four dimensions (SO vs. SIP pairs) & 15 & 60 & 240 & 44 of 60 (12 ties) & 73.8 [67.8, 78.9] & <0.001 & 0.22 \\
3 Arousal region & High-arousal region recognized (all tasks) & 12 & 17 & 68 & 16 of 17 (1 tie) & 85.3 [75.0, 91.8] & <0.001 & 0.46 \\
4 Dominant-emotion variety & Human–GPT-5.4 pairs & 12 & 12 & 48 & 12 of 12 (0 ties) & 87.5 [75.3, 94.1] & <0.001 & 0.51 \\
4 Dominant-emotion variety & Human–human pairs & 8 & 8 & 32 & 7 of 8 (1 tie) & 81.3 [64.7, 91.1] & <0.001 & 0.34 \\
4 Dominant-emotion variety & GPT-5.4–GPT-5.4 pairs & 8 & 8 & 32 & 5 of 8 (2 ties) & 71.9 [54.6, 84.4] & 0.020 & 0.31 \\
4 Dominant-emotion variety & All pairs & 28 & 28 & 112 & 24 of 28 (3 ties) & 81.3 [73.0, 87.4] & <0.001 & 0.40 \\
\bottomrule
\end{tabular}
\caption{Human validation results. Agreement is the share of judgments choosing the side predicted by the machine scores; agreement shares and Wilson 95\% intervals are percentages. Majority agreement is counted per task over four judgments, with 2:2 ties counted as non-agreement. For Studies 1 and 2, Pairs gives the selected pairs and Tasks (cells) counts pair–dimension cells after excluding machine-score ties (none in Study 2); pooled rows combine the four dimensions. Study 3 uses article tasks forming human–LLM comparisons. p = two-sided exact binomial test against 50\%; $\alpha$ = Krippendorff's $\alpha$ among annotators.}
\label{tab:validationresults}
\end{table*}

Study 1. On the 204 task--dimension cells with a machine-scored direction (52 pairs $\times$ 4 dimensions minus the four registered ties), the majority of the four annotators chose the article that the machine scores place farther from the reader on 171 (83.8\%), with 18 ties and 15 majorities in the other direction; over individual judgments the agreement is 667 of 816 (81.7\%). By dimension, the majority agreed on 44 of 49 cells for social/narrative positioning, 43 of 52 for concreteness--abstraction, 42 of 51 for temporal immediacy and 42 of 52 for interpretive framing, with judgment-level agreement of 85.7\%, 79.8\%, 80.4\% and 81.3\%. On the 36 human--LLM pairs the majority agreed on 130 of 140 cells (92.9\%, eight ties) and individual judgments on 502 of 560 (89.6\%); on the human--human and LLM--LLM pairs, where both articles come from the same source type, the majority agreed on 21 of 32 and 20 of 32 cells (65.6\% and 63.3\% of judgments), so the direction of the distance scores is recognized most clearly where the two articles differ in source. Krippendorff's $\alpha$ is 0.51 over all cells and 0.66 on the human--LLM pairs.

Study 2. On the 60 pair--dimension cells (15 Skeleton-Only versus Skeleton-Plus-SIP pairs $\times$ 4 dimensions, with no machine-score ties), the majority of the four annotators chose the Skeleton-Only article, which the machine scores place farther from the reader, on 44 (73.3\%), with 12 ties and 4 majorities in the other direction; over individual judgments the agreement is 177 of 240 (73.8\%, p $<$ 0.001). By dimension, the majority agreed on 13 of 15 pairs for social/narrative positioning, 12 of 15 for concreteness--abstraction, 9 of 15 for temporal immediacy and 10 of 15 for interpretive framing, with judgment-level agreement of 75.0\%, 73.3\%, 71.7\% and 75.0\%, and Krippendorff's $\alpha$ is 0.22. The two articles of a pair were written by the same model from the same skeleton and differ only in the Shared Information Package, so the pairs are closer than those of Study 1, and the lower agreement and reliability reflect that; the direction of the enrichment effect reported in \S\ref{sec:5.5} is nevertheless the direction that readers see on most pairs on every dimension.

Study 3. The majority of the four annotators identified the high-arousal region given by the machine scores on 16 of the 17 article tasks, with one 2:2 tie, and individual judgments did so in 58 of 68 (85.3\%). In the 12 human--LLM comparisons, the human article's region was recognized by majority in all 12 and the LLM article's in 11, so the high-arousal regions that the machine scores identify, in human and in LLM articles alike, are the regions that readers recognize as high-arousal.

Study 4. The majority chose the side with more distinct dominant categories on 24 of the 28 pairs, with three ties and one majority in the other direction, and individual judgments did so in 91 of 112 (81.3\%): 42 of 48 on the human--GPT-5.4 pairs, 26 of 32 on the human--human pairs and 23 of 32 on the GPT-5.4--GPT-5.4 pairs, each above chance (p $\leq$ 0.02). The direction of the category-narrowing result therefore holds for readers, within a source type as well as between human and LLM text. The impression question of this study is reported in E.4.

\subsection{AI-authorship impressions}
\label{app:E.4}
Table~\ref{tab:aiimpressions} reports the impression question of Studies 1 and 4 in two readings. The first asks whether readers can tell which article is machine-written: on the pairs with one human and one LLM article, it gives the majority vote per pair and the share of judgments that named the LLM article as the AI-generated one. The second asks what makes a text read as AI-generated: on all tasks of a study, it gives the share of judgments in which the side named as AI was the side chosen in the main judgment, that is, the side judged farther from the reader in Study 1 and the side judged to show fewer dominant-emotion categories in Study 4; because this reading relates two answers of the same annotator, it is reported at the level of judgments.

\fixtab{E3}
\begin{table*}[tp]
\centering
\footnotesize
\setlength{\tabcolsep}{4pt}
\begin{tabular}{>{\raggedright\arraybackslash}p{0.090\linewidth}>{\raggedright\arraybackslash}p{0.310\linewidth}>{\raggedright\arraybackslash}p{0.055\linewidth}>{\raggedright\arraybackslash}p{0.090\linewidth}>{\raggedright\arraybackslash}p{0.125\linewidth}>{\raggedright\arraybackslash}p{0.155\linewidth}>{\raggedright\arraybackslash}p{0.045\linewidth}}
\toprule
Study & Judgment & Pairs & Judgments & Majority correct (ties) & n (\%) [Wilson 95\% CI] & $\alpha$ \\
\midrule
\multicolumn{7}{@{}p{\linewidth}@{}}{\emph{Source identification (human–LLM pairs)}} \\
1 Reader distance & LLM article named as AI & 36 & 144 & 33 of 36 (3 ties) & 130 (90.3) [84.3, 94.1] & 0.67 \\
4 Dominant-emotion variety & LLM article named as AI & 12 & 48 & 12 of 12 (0 ties) & 44 (91.7) [80.4, 96.7] & 0.67 \\
\midrule
\multicolumn{7}{@{}p{\linewidth}@{}}{\emph{Side named as AI = side chosen in the main judgment (all pairs, judgment level)}} \\
1 Reader distance & D1 social/narrative positioning: farther side & — & 208 & — & 178 (85.6) [80.2, 89.7] & — \\
1 Reader distance & D2 concreteness–abstraction: farther side & — & 208 & — & 177 (85.1) [79.6, 89.3] & — \\
1 Reader distance & D3 temporal immediacy: farther side & — & 208 & — & 184 (88.5) [83.4, 92.1] & — \\
1 Reader distance & D4 interpretive framing: farther side & — & 208 & — & 172 (82.7) [77.0, 87.2] & — \\
4 Dominant-emotion variety & Side with fewer dominant-emotion categories & — & 112 & — & 97 (86.6) [79.1, 91.7] & — \\
\bottomrule
\end{tabular}
\caption{AI-authorship impressions in Studies 1 and 4. Source identification uses human–LLM pairs only; n counts judgments naming the LLM article as AI, and majority correctness is counted over four judgments per pair, with 2:2 ties counted as non-correct. The lower block compares sides at judgment level across all pairs: the side named as AI with the side judged farther in Study 1, and with the side judged to show fewer dominant-emotion categories in Study 4 (the opposite of the response to its richer-emotion question). Shares and Wilson 95\% intervals are percentages; $\alpha$ = Krippendorff's $\alpha$. Dashes mark quantities not reported for judgment-level comparisons.}
\label{tab:aiimpressions}
\end{table*}

In Study 1, the majority named the LLM article as AI-generated on 33 of the 36 human--LLM pairs, which span all six models, with three ties and none reversed, and individual judgments did so in 130 of 144 (90.3\%). Across all 52 pairs of the study, the side named as AI was the side the same annotator had judged farther from the reader in 85.6\% of judgments for social/narrative positioning, 85.1\% for concreteness--abstraction, 88.5\% for temporal immediacy and 82.7\% for interpretive framing (208 judgments each). In Study 4, the majority named the GPT-5.4 article on all 12 human--GPT-5.4 pairs, and individual judgments did so in 44 of 48 (91.7\%); across all 28 pairs, the side named as AI was the side judged to have fewer dominant-emotion categories in 97 of 112 judgments (86.6\%). The impression question was included to test whether the two metrics capture characteristics of AI writing as readers perceive them. In both studies the two judgments are closely associated. Because both come from the same annotator, the association can run in either direction, and Study 2, which asks no question about authorship, is free of this ambiguity (Appendix~\ref{app:E.3}).

\subsection{Tasks and annotators as the units}
\label{app:E.5}
The tests of Table~\ref{tab:validationresults} treat the 448 judgments as independent, although judgments cluster by task and by annotator. Table~\ref{tab:validationunits} repeats them with one agreement share per task. In each of the four studies more tasks lie above one half than below (48 against 3, 13 against 1, 16 against 0 and 24 against 1), the sign test is significant, and the 95\% interval from a bootstrap that resamples tasks and annotators together lies above one half. The table also gives the results separately for the five external annotators and for the two authors.

\fixtab{E4}
\begin{table*}[tp]
\centering
\footnotesize
\setlength{\tabcolsep}{3pt}
\resizebox{\ifdim\width>\textwidth\textwidth\else\width\fi}{!}{%
\begin{tabular}{llrrrr}
\toprule
Study & Annotators & Judgments agreeing & Tasks above / below / at one half & Sign test p & 95\% interval \\
\midrule
Study 1 (reader distance) & All seven & 667 / 816 (81.7\%) & 48 / 3 / 1 & < 0.001 & [0.68, 0.90] \\
 & Five external & 302 / 408 (74.0\%) & 38 / 6 / 8 & < 0.001 & [0.59, 0.88] \\
 & Two authors & 365 / 408 (89.5\%) & 48 / 1 / 3 & < 0.001 & [0.84, 0.94] \\
Study 2 (SIP ablation) & All seven & 177 / 240 (73.8\%) & 13 / 1 / 1 & 0.002 & [0.55, 0.87] \\
 & Five external & 76 / 120 (63.3\%) & 8 / 1 / 6 & 0.039 & [0.42, 0.83] \\
 & Two authors & 101 / 120 (84.2\%) & 13 / 0 / 2 & < 0.001 & [0.70, 0.95] \\
Study 3 (arousal region) & All seven & 58 / 68 (85.3\%) & 16 / 0 / 1 & < 0.001 & [0.59, 0.99] \\
 & Five external & 25 / 34 (73.5\%) & 9 / 1 / 7 & 0.021 & [0.39, 1.00] \\
 & Two authors & 33 / 34 (97.1\%) & 16 / 0 / 1 & < 0.001 & [0.88, 1.00] \\
Study 4 (dominant-emotion variety) & All seven & 91 / 112 (81.2\%) & 24 / 1 / 3 & < 0.001 & [0.67, 0.93] \\
 & Five external & 44 / 56 (78.6\%) & 16 / 0 / 12 & < 0.001 & [0.60, 0.94] \\
 & Two authors & 47 / 56 (83.9\%) & 20 / 1 / 7 & < 0.001 & [0.64, 1.00] \\
\bottomrule
\end{tabular}%
}
\caption{Human validation with the task as the unit, for all seven annotators, the five external annotators and the two authors. Agreement is the share of judgments that chose the side indicated by the machine scores. Tasks are counted by whether their agreement share lies above, below or at one half, and the sign test compares the first two counts. The interval is a 95\% percentile interval from a bootstrap that resamples tasks and annotators together (10,000 resamples).}
\label{tab:validationunits}
\end{table*}

\section{Validity and Robustness Checks}
\label{app:F}

\subsection{Cross-method check with BERT classifiers}
\label{app:F.1}
Because the raters are themselves LLMs, we re-derived the category-narrowing result with a non-LLM instrument. Two GoEmotions classifiers, roberta-base-go\_emotions and deberta-v3-small-goemotions, scored the same 9,360 segments; their 28-class probabilities were aggregated to the seven categories by the mapping of Table~\ref{tab:goemotions} and averaged, and dominant-emotion entropy was computed exactly as in \S\ref{sec:4.1}. Both classifiers were used for CPU inference; model sizes and computing resources are reported in Appendix~\ref{app:B.7}. Table~\ref{tab:bert} compares the two instruments. Both place the human corpus highest and every LLM below it, so the direction of all six human--LLM gaps is reproduced. Each classifier alone gives the same direction: roberta-base-go\_emotions places the human corpus at 0.715 bits and the six LLMs at 0.454--0.697, and deberta-v3-small-goemotions places them at 0.741 and 0.412--0.668. Magnitudes differ: BERT gaps run 0.05--0.40 bits against 0.04--0.42 for the raters, and the two instruments order the three most-narrowed models differently (raters: GPT-5.4, Opus 4.7, Sonnet 4.6; BERT: Opus 4.7, GPT-5.4, Sonnet 4.6), while the three least-narrowed models cluster together under both. Segment-level agreement between the instruments is moderate (Spearman $\rho$ 0.29--0.78 across categories, highest for sadness and fear, lowest for surprise), and the classifiers assign far lower absolute values to fear and sadness than the raters. The check therefore supports the direction of the narrowing result and not the exact size of any gap, which is how \S\ref{sec:5.2} and Limitations use it.

\fixtab{F1}
\begin{table*}[tp]
\centering
\footnotesize
\setlength{\tabcolsep}{4pt}
\begin{tabular}{lrrrr}
\toprule
Source (SO) & Entropy, LLM raters & Gap to human & Entropy, BERT & Gap to human  \\
\midrule
Human & 0.866 & — & 0.644 & — \\
GPT-5.4 & 0.447 & 0.419 & 0.321 & 0.324 \\
Claude Opus 4.7 & 0.574 & 0.292 & 0.248 & 0.396 \\
Claude Sonnet 4.6 & 0.672 & 0.193 & 0.323 & 0.321 \\
DeepSeek-V3.2 & 0.826 & 0.040 & 0.598 & 0.046 \\
Qwen3-Max & 0.828 & 0.037 & 0.531 & 0.113 \\
Gemini 3.1 Pro & 0.760 & 0.106 & 0.579 & 0.065 \\
\bottomrule
\end{tabular}
\caption{Cross-method check: dominant-emotion entropy from the LLM raters and from BERT classifiers. Entropy = mean dominant-emotion entropy (bits) over the 90 articles of each source under Skeleton-Only. BERT = mean of two GoEmotions classifiers (roberta-base-go\_emotions and deberta-v3-small-goemotions), 28 classes aggregated to Ekman-7 by the mapping of Table C2. Segment-level Spearman $\rho$ between BERT probabilities and rater scores, n = 9,360: anger 0.55, disgust 0.46, fear 0.73, joy 0.49, sadness 0.78, surprise 0.29, neutral 0.41.}
\label{tab:bert}
\end{table*}

\subsection{Granularity}
\label{app:F.2}
Table~\ref{tab:k16} reports agreement between article-level metrics computed at $K = 8$ and $K = 16$ on a 78-article subset (12 per LLM, split evenly between the two conditions, plus 6 human articles from six topics), scored at both granularities by GPT-5.4 and Sonnet 4.6. Segment-level means are almost unchanged by the grid ($\rho$ $\geq$ 0.977), dominant-emotion entropy transfers well (0.91), variability moderately (0.69--0.77), and peak position least (0.45--0.63), because a finer grid can move the argmax between neighbouring segments. On the subset, the human--LLM differences keep their sign at $K = 16$ for entropy, the three peak positions, and arousal and dominance variability (6 human vs. 72 LLM articles), so the choice of K affects the resolution of the shape metrics rather than the direction of the findings.

\fixtab{F2}
\begin{table}[htbp]
\centering
\footnotesize
\setlength{\tabcolsep}{4pt}
\begin{tabular}{lr}
\toprule
Metric & Spearman $\rho$ (K = 8 vs. 16) \\
\midrule
Segment mean, valence & 0.993 \\
Segment mean, arousal & 0.989 \\
Segment mean, dominance & 0.977 \\
Variability, valence & 0.747 \\
Variability, arousal & 0.692 \\
Variability, dominance & 0.766 \\
Peak position, valence & 0.626 \\
Peak position, arousal & 0.562 \\
Peak position, dominance & 0.447 \\
Dominant-emotion entropy & 0.905 \\
\bottomrule
\end{tabular}
\caption{Granularity robustness: agreement between article-level metrics computed at K = 8 and K = 16. n = 78 articles (12 per LLM, split evenly between SO and SIP, plus 6 human articles from six topics), scored at both granularities by GPT-5.4 and Sonnet 4.6. Segment means are not benchmark metrics and are shown as a reference for how stable the underlying scores are.}
\label{tab:k16}
\end{table}

\subsection{Rater self-bias}
\label{app:F.3}
Throughout, \emph{model} refers to an individual evaluated system and \emph{family} to the evaluated models released by the same developing organization: Claude Sonnet 4.6 and Claude Opus 4.7 form the Claude family, while GPT-5.4 and DeepSeek-V3.2 are each the only evaluated member of theirs.

The concern is that a rater might favor its own output, scoring it as closer to human writing and so shrinking its measured gap; LLM evaluators have been shown to recognize their own generations and to score them more favorably \citep{panickssery2024}. Two raters are themselves evaluated models, GPT-5.4 and Claude Sonnet 4.6; the third, DeepSeek V4 Pro, is not evaluated but shares a family with DeepSeek-V3.2. Sonnet 4.6 is the only rater for which both relations are present at once, since Opus 4.7 is a same-family, different-model target.

\paragraph{Score comparison.}
For each rater we compared its distance scores on its own model's articles (180, both conditions) with its scores on the other five models' articles (900), per dimension, using Welch's t with Benjamini--Hochberg correction over the 12 tests (Table~\ref{tab:selfbias}). Eight cells are significant, and seven run opposite to the concern: the rater scores its own model as farther, not closer (GPT-5.4 on all four dimensions, d 0.18--0.38; Sonnet 4.6 on temporal immediacy and interpretive framing; DeepSeek V4 Pro on interpretive framing). The one exception, DeepSeek V4 Pro on temporal immediacy, is small (d = $-$0.21). This contrast is internal to a single rater and cannot separate two explanations: the rater may be responding to authorship, or its own model's articles may be farther for every rater. The second explanation also predicts a systematic difference, of unknown size, so neither the sign nor the size of what we observe settles the question. What the comparison does bound is the own-model difference itself, whatever produces it: the largest is d = 0.38, it touches one sixth of the LLM articles in a rater's pool, and the human--LLM gaps of \S\ref{sec:5.3} are d = 0.59--1.56, so a difference of this size could not have produced them.

\fixtab{F3}
\begin{table*}[tp]
\centering
\footnotesize
\setlength{\tabcolsep}{4pt}
\begin{tabular}{llrrrrl}
\toprule
Rater (own model) & Dimension & Own model & Other five & d & q & Direction \\
\midrule
GPT-5.4 (GPT-5.4) & Social/\allowbreak narrative positioning & 4.05 & 3.81 & +0.25 & 0.007 & farther \\
 & Concreteness–\allowbreak abstraction & 4.12 & 4.02 & +0.18 & 0.038 & farther \\
 & Temporal immediacy & 3.56 & 3.45 & +0.23 & 0.016 & farther \\
 & Interpretive framing & 4.21 & 3.98 & +0.38 & < 0.001 & farther \\
Sonnet 4.6 (Claude Sonnet 4.6) & Social/\allowbreak narrative positioning & 2.97 & 2.99 & $-$0.02 & 0.895 & n.s. \\
 & Concreteness–\allowbreak abstraction & 3.14 & 3.17 & $-$0.06 & 0.583 & n.s. \\
 & Temporal immediacy & 2.79 & 2.71 & +0.18 & 0.038 & farther \\
 & Interpretive framing & 4.08 & 3.93 & +0.27 & 0.007 & farther \\
DeepSeek V4 Pro (DeepSeek-V3.2) & Social/\allowbreak narrative positioning & 3.73 & 3.82 & $-$0.14 & 0.124 & n.s. \\
 & Concreteness–\allowbreak abstraction & 3.50 & 3.51 & $-$0.01 & 0.895 & n.s. \\
 & Temporal immediacy & 4.01 & 4.08 & $-$0.21 & 0.017 & closer \\
 & Interpretive framing & 3.98 & 3.85 & +0.20 & 0.017 & farther \\
\bottomrule
\end{tabular}
\caption{Rater self-bias diagnostic on the Reader Emotional Distance track. Likert dimension means under both conditions (n = 180 own-model vs. 900 other-model articles); d = Cohen's d, own model minus others; Welch's t with Benjamini–Hochberg correction over the 12 tests. "Farther" means the rater places its own model's articles at greater distance than the other five LLMs' articles.}
\label{tab:selfbias}
\end{table*}

\begin{figure*}[tp]
\centering
\includegraphics[width=\textwidth]{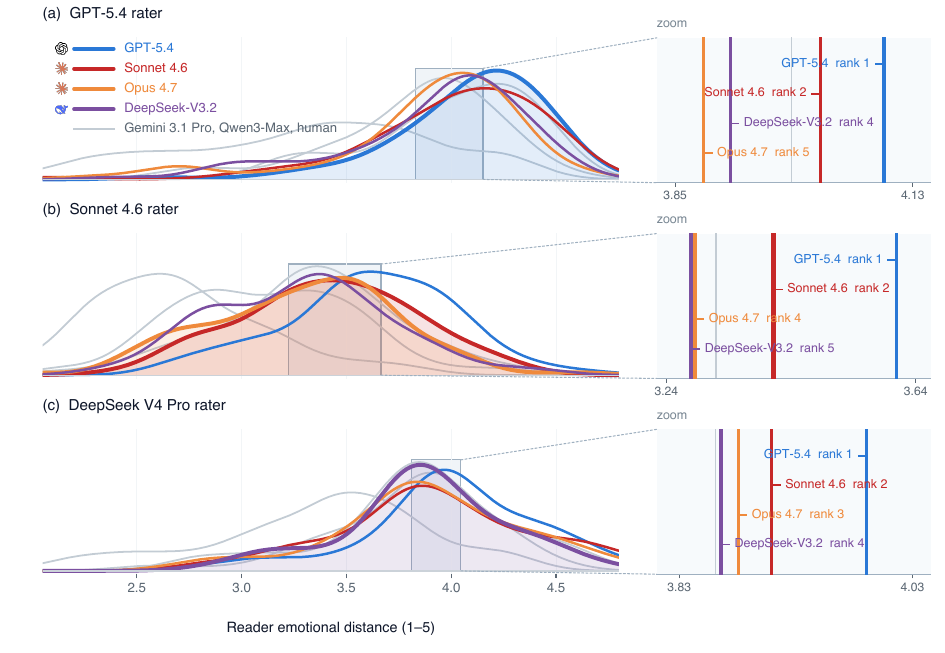}
\caption{Distribution of article-level distance scores under each rater, Skeleton-Only, $n$ = 90 articles per source. Curves are Gaussian kernel densities. The four self-bias targets are coloured---GPT-5.4 blue, Sonnet 4.6 red, Opus 4.7 orange, DeepSeek-V3.2 purple---and the targets from the rater's own family are drawn heavier and shaded; Gemini 3.1 Pro, Qwen3-Max and the human corpus are grey. The shaded window spanning the four target means is expanded on the right, where a vertical rule marks each source mean that falls inside it and the four targets are labelled with their rank (1 = farthest from human). All three raters place GPT-5.4 first and Sonnet 4.6 second; only Gemini 3.1 Pro, Opus 4.7 and DeepSeek-V3.2 exchange the three middle places, and their means span at most 0.10 points within any one rater.}
\label{fig:judgedist}
\end{figure*}

\paragraph{Rank comparison.}
The two explanations diverge in one respect that the existing scores can test. A property of the generations themselves should place a model at the same position in all three raters' rankings; recognition should displace a model only in the ranking produced by that model. We therefore ranked the seven sources by mean score under each rater, separately for each dimension and for the article mean (Figure~\ref{fig:judgedist}, Table~\ref{tab:judgerank}). The raters differ substantially in overall level---Sonnet 4.6 scores 0.57--0.62 points below the other two---but level is a calibration property and does not affect ranks. Under Skeleton-Only, pairwise rank correlations \citep{spearman1904,kendall1938} on the article mean over the seven sources are Spearman $\rho$ = 0.86--0.96 (Kendall $\tau$ = 0.71--0.90), and over the six LLMs alone 0.77--0.94 ($\tau$ = 0.60--0.87). All three raters place GPT-5.4 first, Claude Sonnet 4.6 second, Qwen3-Max sixth and the human corpus last; only Gemini 3.1 Pro, DeepSeek-V3.2 and Opus 4.7 exchange places, and their means span at most 0.10 points within any one rater. Each of the two raters that evaluate their own model assigns it the same rank as the other two raters do. Per-dimension ranks are less stable: a rater's own model falls outside the range spanned by the other two in four of the eight dimension cells. None of those displacements exceeds one rank position, each is an exchange between sources whose means differ by at most 0.09 points, and in all four the other two raters are tied, so the range they span is a single point.

\fixtab{F4}
\begin{table*}[tp]
\centering
\footnotesize
\setlength{\tabcolsep}{5pt}
\begin{tabular}{lccccc}
\toprule
& \multicolumn{4}{c}{Rank under GPT-5.4 / Sonnet 4.6 / DeepSeek V4 Pro} & Pairwise \\
\cmidrule(lr){2-5}
Metric & GPT-5.4 & Sonnet 4.6 & Opus 4.7$^\dagger$ & DeepSeek-V3.2$^\dagger$ & Spearman $\rho$ \\
\midrule
\textbf{Article mean} & 1 / 1 / 1 & 2 / 2 / 2 & 5 / 4 / 3 & 4 / 5 / 4 & 0.86--0.96 \\
D1 positioning & 1 / 1 / 1 & 3 / 4 / 3 & 4 / 3 / 4 & 5 / 5 / 5 & 0.96--1.00 \\
D2 abstraction & 1 / 1 / 1 & 3 / 3 / 5 & 6 / 5 / 3.5 & 5 / 4 / 3.5 & 0.70--0.89 \\
D3 temporal & 2 / 1 / 1 & 1 / 2 / 2 & 3 / 4 / 3.5 & 5 / 5 / 5.5 & 0.93--0.98 \\
D4 framing & 1.5 / 1 / 1 & 3 / 2 / 3 & 5 / 4 / 4 & 1.5 / 3 / 2 & 0.88--0.93 \\
\bottomrule
\end{tabular}
\caption{Rank of each self-bias target under the three raters, Skeleton-Only. Ranks are over all seven sources by mean score, 1 = farthest from human; $^\dagger$ marks a target that shares a family with one rater but is a different model. The last column gives the range of the three pairwise Spearman correlations between the raters' full source orderings.}
\label{tab:judgerank}
\end{table*}

\paragraph{Raters outside the model's family.}
As a direct check, we recomputed every human--LLM comparison using, for each model, only the raters outside its family, with the human article scored by the same raters. Gemini 3.1 Pro and Qwen3-Max have no family rater and keep all three. All 24 distance gaps remain significant. On the mean of the four dimensions GPT-5.4 remains the most distant model and Qwen3-Max the closest, and Gemini 3.1 Pro and DeepSeek-V3.2 exchange the third and fourth places (on interpretive framing alone, DeepSeek-V3.2 and GPT-5.4 exchange the first two). Dominant-emotion entropy remains significantly below human for the same three models. Set against the other two raters, the family rater shows no common direction. It makes no difference for GPT-5.4, places the two Claude models slightly farther from the human articles (by 0.08 and 0.12 points on the mean of the four dimensions), and places DeepSeek-V3.2 slightly closer (by 0.14).

\paragraph{What this establishes.}
Recognition-driven scoring would move a model in the ranking of the rater that produced it while leaving it where the other raters place it. On the article mean, GPT-5.4 and Sonnet 4.6 each rank their own model where the other two raters rank it, and the source ordering agrees across the three raters apart from the three closely spaced models noted above. At the dimension level, the four displacements are single-position exchanges between sources whose means differ by at most 0.09 points. The diagnostics therefore show no overall pattern of a rater favoring its own model. The own-model differences they do detect are at most d = 0.38, against human--LLM gaps of d = 0.59--1.56.

\fixfig{F1}

\subsection{Does the Event Skeleton carry the source article's style?}
\label{app:F.4}
The Skeleton is extracted from the human reference article, so a reader may ask whether LLM articles resemble their reference article beyond the facts they share. We test this at the level of the metrics: for each reference article we pair the human article's score with the score of each LLM's Skeleton-Only article and compute Spearman correlations across the 90 pairs, for the seven emotion-dynamics metrics and the four distance dimensions (Table~\ref{tab:skeleton}). Three comparisons frame the result. First, the correlations are lowest for the structural metrics and highest for the content-laden ones: the three peak positions average $\rho$ = 0.16--0.26 across the six LLMs, whereas the four distance dimensions average 0.54--0.83 and dominant-emotion entropy 0.52. Second, centering both scores within topic leaves the pattern unchanged (peak positions 0.16--0.27, distance 0.48--0.80), so the shared variance is article-level rather than a topic effect. Third, on every metric the average agreement between two LLMs writing from the same Skeleton exceeds the average agreement between an LLM and the human article (0.34--0.87 against 0.16--0.83), and the human--LLM correlation rises on every metric when the SIP supplies more of the article's factual material (0.28--0.90). This is the pattern expected if the Skeleton transmits the event's content---whether the story turns on identifiable people, how much interpretation it invites, how many emotional registers it spans---which constrains any writer, human or model. What the Skeleton evidently does not transmit is the register: the same models that track the reference article's ordering on reader distance sit uniformly farther from the reader on every dimension (\S\ref{sec:5.3}), and their arousal peaks, one of the three metrics least correlated with the reference article, fall systematically earlier (\S\ref{sec:5.1}). A residual contribution of source wording cannot be excluded by this design, but it would have to be small: the human article predicts a model's article less well than another model's article does.

Ordering can be checked directly. For each article we took a fixed list of elements, the content of selected Skeleton fields followed by the SIP's event summary, located the first mention of each element in the human article and in the generated article, and computed the Spearman correlation between the two orders; the same list is used under both conditions. Across the six LLMs and both conditions, the order in which a generated article presents these elements correlates with their order in the human article at $\rho$ = 0.55--0.60, but with the fixed order of the list, which follows the field order of the structured inputs, at only 0.17--0.23, and the human article itself follows that order at 0.18. The models reproduce the human article's ordering without receiving it: what they share with the journalist is the inverted-pyramid convention, not the field order of the structured inputs.

\fixtab{F5}
\begin{table*}[tp]
\centering
\footnotesize
\setlength{\tabcolsep}{4pt}
\begin{tabular}{>{\raggedright\arraybackslash}p{0.22\linewidth}>{\centering\arraybackslash}p{0.13\linewidth}>{\centering\arraybackslash}p{0.18\linewidth}>{\centering\arraybackslash}p{0.23\linewidth}>{\centering\arraybackslash}p{0.13\linewidth}}
\toprule
Metric & Human–LLM (SO) & Human–LLM (SO, topic-centered) & LLM–LLM (SO) mean [min, max] & Human–LLM (SIP) \\
\midrule
Dominant-emotion entropy & 0.52 & 0.52 & 0.67 [0.54, 0.81] & 0.58 \\
Variability, valence & 0.38 & 0.32 & 0.61 [0.48, 0.68] & 0.54 \\
Variability, arousal & 0.32 & 0.31 & 0.49 [0.33, 0.60] & 0.44 \\
Variability, dominance & 0.53 & 0.55 & 0.67 [0.59, 0.73] & 0.59 \\
Peak position, valence & 0.24 & 0.26 & 0.34 [0.24, 0.44] & 0.28 \\
Peak position, arousal & 0.26 & 0.27 & 0.42 [0.32, 0.63] & 0.31 \\
Peak position, dominance & 0.16 & 0.16 & 0.36 [0.21, 0.51] & 0.33 \\
Social/\allowbreak narrative positioning & 0.83 & 0.80 & 0.87 [0.80, 0.91] & 0.90 \\
Concreteness–\allowbreak abstraction & 0.75 & 0.69 & 0.80 [0.73, 0.85] & 0.82 \\
Temporal immediacy & 0.59 & 0.60 & 0.71 [0.63, 0.79] & 0.71 \\
Interpretive framing & 0.54 & 0.48 & 0.63 [0.56, 0.71] & 0.61 \\
\bottomrule
\end{tabular}
\caption{Article-paired Spearman correlations (n = 90 reference articles per cell). Human–LLM: correlation between the human article's score and the score of the LLM article written from its Skeleton, averaged over the six LLMs, raw and after subtracting topic means from both scores. LLM–LLM: mean and range over the 15 model pairs of the correlation between two LLMs' Skeleton-Only articles on the same reference articles. Human–LLM (SIP): the human–LLM correlation for Skeleton-Plus-SIP articles.}
\label{tab:skeleton}
\end{table*}

A generation check closes the point about field order. For the 18-article subset we regenerated the Skeleton-Only articles from Qwen3-Max with the Skeleton's ten content fields in a seeded random order and the prompt unchanged (one article each, all accepted at the first attempt). Against the main-study articles written from the ordered Skeleton, the peak positions move by $-$0.02 (valence), $-$0.03 (arousal), and $-$0.11 (dominance), each with a 95\% interval that includes zero and each well within the draft-to-draft standard deviation of 0.18--0.24 for the same model (Appendix~\ref{app:F.6}). The shuffled articles follow the order of the shuffled input no more than the main-study articles do ($\rho$ = 0.18 for both) and still follow the order of the reference article (0.53, against 0.55), so the order in which the Skeleton lists the facts sets neither the order of the article nor where its arousal peak falls.

Where the Skeleton's content sits can also be set against the arousal peak. In the human articles, 53\% of the content words of the first segment also occur in the Skeleton against 42\% in the remaining segments, so reporters open on these facts as well. Under Skeleton-Only the corresponding shares in the generated articles are 56\% to 65\% and 37\% to 48\%. Under Skeleton-Plus-SIP the material specific to the SIP sits at the same mean segment as in the human articles for five of the six models (4.6 to 5.0 against 4.8). Across reference articles, the difference between an LLM article and the human article in peak position is unrelated to the difference in where the two place the Skeleton's items ($|r|$ $\leq$ 0.18, with no significant slope for any model under either condition).

\subsection{Gemini 3.1 Pro at two thinking levels}
\label{app:F.5}
Gemini 3.1 Pro is the one evaluated model whose API does not allow thinking to be disabled (Appendix~\ref{app:B.2}), so its articles were generated with thinking at the default HIGH level. To check whether this setting shapes its results, we regenerated articles for an 18-article subset (two reference articles per topic, drawn at random with a fixed seed; none of the four same-event articles of A.2 is in the subset) at thinking level HIGH and at LOW, the lowest setting the API accepts, with the generation prompt and decoding settings of the main study otherwise unchanged, and scored them with the same three raters and prompts; rater agreement on the new segments (Spearman $\rho$ = 0.84--0.97 for VAD) matches the main study. Table~\ref{tab:subset} compares the subset with the full corpus: the human--LLM differences on the four distance dimensions have the same sign for every LLM on the subset and on the corpus, whereas the subset's human articles place their arousal peak earlier (0.42 against 0.47) and show lower entropy (0.83 against 0.87) than the corpus, so subset results are read as comparisons among LLM articles or on the distance track, not as human--LLM comparisons on emotion dynamics. Table~\ref{tab:thinking} compares the two levels on the Skeleton-Only articles, paired by reference article, with the human articles and the main-study Gemini articles for the same 18 reference articles as points of reference. No metric differs significantly between levels (smallest q = 0.62; $|d_z|$ $\leq$ 0.39). Dominant-emotion entropy is below the human reference at both levels (0.75 at HIGH and 0.65 at LOW against 0.83), and reader distance is above it on all four dimensions at both levels. The largest level effects are on interpretive framing (HIGH $-$ LOW = +0.14, $d_z$ = 0.39) and concreteness--abstraction (+0.09, $d_z$ = 0.35), both toward more distance with more thinking. Arousal peak position barely differs between the levels (0.39 at HIGH and 0.41 at LOW; paired difference $-$0.02, 95\% CI [$-$0.13, +0.08]). The level also affects length compliance: every HIGH cell produced an in-range draft at the first attempt (36 of 36 over both conditions), against 29 of 36 for LOW, whose seven failures were all drafts under 800 words; one LOW cell (DAA\_006, Skeleton-Only) produced no in-range draft in ten attempts, for which we retained the longest draft (792 words), and excluding it changes no result. Median thinking tokens were 3,865 at HIGH and 1,138 at LOW.

\fixtab{F6}
\begin{table*}[tp]
\centering
\footnotesize
\setlength{\tabcolsep}{3pt}
\begin{tabular}{>{\raggedright\arraybackslash}p{0.20\linewidth}>{\centering\arraybackslash}p{0.085\linewidth}>{\centering\arraybackslash}p{0.12\linewidth}>{\centering\arraybackslash}p{0.07\linewidth}>{\centering\arraybackslash}p{0.07\linewidth}>{\centering\arraybackslash}p{0.22\linewidth}>{\centering\arraybackslash}p{0.055\linewidth}>{\centering\arraybackslash}p{0.06\linewidth}}
\toprule
Metric & Human (18) & Gemini (main study) (18) & HIGH (18) & LOW (18) & $\Delta$ HIGH$-$LOW [95\% CI] & $d_z$ & q \\
\midrule
Dominant-emotion entropy & 0.827 & 0.811 & 0.749 & 0.650 & +0.099 [$-$0.121, +0.325] & +0.20 & 0.795 \\
Variability, valence & 0.092 & 0.094 & 0.088 & 0.079 & +0.010 [$-$0.007, +0.027] & +0.25 & 0.855 \\
Variability, arousal & 0.072 & 0.072 & 0.069 & 0.068 & +0.001 [$-$0.008, +0.010] & +0.04 & 1.000 \\
Variability, dominance & 0.093 & 0.107 & 0.100 & 0.093 & +0.007 [$-$0.002, +0.017] & +0.33 & 0.795 \\
Peak position, valence & 0.597 & 0.549 & 0.590 & 0.625 & $-$0.035 [$-$0.139, +0.069] & $-$0.15 & 0.855 \\
Peak position, arousal & 0.424 & 0.417 & 0.389 & 0.410 & $-$0.021 [$-$0.125, +0.077] & $-$0.09 & 0.855 \\
Peak position, dominance & 0.576 & 0.556 & 0.507 & 0.611 & $-$0.104 [$-$0.257, +0.056] & $-$0.30 & 0.619 \\
Social/\allowbreak narrative positioning & 2.895 & 3.679 & 3.704 & 3.679 & +0.025 [$-$0.080, +0.130] & +0.11 & 0.855 \\
Concreteness–\allowbreak abstraction & 2.938 & 3.704 & 3.728 & 3.642 & +0.086 [$-$0.025, +0.198] & +0.35 & 0.698 \\
Temporal immediacy & 3.074 & 3.488 & 3.444 & 3.432 & +0.012 [$-$0.086, +0.111] & +0.06 & 0.855 \\
Interpretive framing & 2.951 & 3.920 & 3.981 & 3.846 & +0.136 [$-$0.031, +0.278] & +0.39 & 0.619 \\
\bottomrule
\end{tabular}
\caption{Gemini 3.1 Pro at thinking levels HIGH and LOW on the 18-article subset (Skeleton-Only). Three-rater consensus metrics; distance dimensions on the raw 1–5 scale. The Human and Gemini (main study) columns give the main-study values for the same 18 reference articles. $\Delta$ = HIGH $-$ LOW with a 95\% percentile bootstrap CI over 10,000 pair resamples; $d_z$ = mean paired difference over the SD of the differences; q = Benjamini–Hochberg over the 11 metrics from two-sided paired Wilcoxon tests. The LOW article for DAA\_006 is the longest of ten drafts (792 words); excluding it changes no result.}
\label{tab:thinking}
\end{table*}

\fixtab{F7}
\begin{table*}[tp]
\centering
\footnotesize
\setlength{\tabcolsep}{4pt}
\begin{tabular}{>{\raggedright\arraybackslash}p{0.24\linewidth}>{\centering\arraybackslash}p{0.10\linewidth}>{\centering\arraybackslash}p{0.10\linewidth}>{\centering\arraybackslash}p{0.23\linewidth}>{\centering\arraybackslash}p{0.23\linewidth}}
\toprule
Metric & Human (18) & Human (90) & Human $-$ LLM, 18 (range over six LLMs) & Human $-$ LLM, 90 (range over six LLMs) \\
\midrule
Dominant-emotion entropy & 0.827 & 0.866 & $-$0.181 to +0.425 & +0.037 to +0.419 \\
Variability, valence & 0.092 & 0.098 & $-$0.002 to +0.023 & +0.004 to +0.032 \\
Variability, arousal & 0.072 & 0.080 & $-$0.000 to +0.017 & +0.004 to +0.020 \\
Variability, dominance & 0.093 & 0.092 & $-$0.013 to +0.026 & $-$0.016 to +0.021 \\
Peak position, valence & 0.597 & 0.617 & $-$0.083 to +0.111 & +0.019 to +0.076 \\
Peak position, arousal & 0.424 & 0.468 & $-$0.042 to +0.042 & +0.060 to +0.167 \\
Peak position, dominance & 0.576 & 0.585 & +0.021 to +0.174 & +0.064 to +0.133 \\
Social/\allowbreak narrative positioning & 2.90 & 3.14 & $-$0.94 to $-$0.51 & $-$0.74 to $-$0.39 \\
Concreteness–\allowbreak abstraction & 2.94 & 3.04 & $-$0.90 to $-$0.53 & $-$0.81 to $-$0.53 \\
Temporal immediacy & 3.07 & 3.09 & $-$0.56 to $-$0.17 & $-$0.49 to $-$0.20 \\
Interpretive framing & 2.95 & 3.11 & $-$1.33 to $-$0.90 & $-$1.16 to $-$0.75 \\
\bottomrule
\end{tabular}
\caption{The 18-article subset against the full corpus. Human means and the range over the six LLMs of the human–LLM difference under Skeleton-Only, on the subset and on all 90 reference articles. Distance dimensions are on the raw 1–5 scale.}
\label{tab:subset}
\end{table*}

\subsection{Stability of single-draft generation}
\label{app:F.6}
Each model wrote one article per reference article and condition (Appendix~\ref{app:B.2}), so a reader may ask how far a single draft can stray from what the model would typically write and whether the comparisons of \S\ref{sec:5} would survive a second draw. For the 18-article subset of Appendix~\ref{app:F.5} we sampled three further Skeleton-Only drafts per reference article from Qwen3-Max and GPT-5.4 in September 2026, with the prompts, model identifiers, and decoding settings of Appendix~\ref{app:B} (108 drafts, all accepted at the first attempt), scored them with the three raters and prompts of the main study, and compared them with one another and with the main-study article of the same model (Table~\ref{tab:stability}). Draft-to-draft variation is largest for the peak positions: within an article, the three drafts have a standard deviation of 0.18--0.26, about one and a half to two segments of eight, and the intraclass correlation is 0.05--0.55, so where the peak falls is only partly a property of the article--model pair. The variability metrics (within-article SD 0.011--0.017), entropy (0.33 bits for Qwen3-Max and 0.26 for GPT-5.4), and the four distance dimensions (0.13--0.23 on the 1--5 scale) are stable by comparison, with intraclass correlations of 0.54--0.90. Averaged over the 18 articles, the main-study article differs from the mean of its three later drafts by at most 0.08 on the peak positions, 0.009 on the variability metrics, 0.24 bits on entropy, and 0.13 on the distance dimensions. For Qwen3-Max the main-study drafts of these 18 articles are higher in entropy than its redrafts (1.01 against a mean of 0.77 bits). The redrafts are at the level of its main-study articles on the other 72 reference articles (0.78). Read as three replications of the main study on these articles, the drafts reproduce it. On the distance track every draft set places both models above the human mean on all four dimensions (24 of 24 comparisons), with interpretive framing the largest gap in every set (0.98--1.05 for Qwen3-Max and 1.18--1.28 for GPT-5.4, against 0.90 and 1.30 for the main-study articles). On the emotion-dynamics track, which this subset does not read against the human articles (Table~\ref{tab:subset}), the draft-set means differ from the main-study means of the same model by at most 0.13 on the peak positions, 0.01 on the variability metrics, and 0.27 bits on entropy. What a single draft adds to a corpus-level comparison is the within-article SD divided by the square root of 90: 0.02--0.03 on the peak positions, at most 0.002 on the variability metrics, 0.03 bits on entropy, and 0.01--0.02 on the distance dimensions. The significant human--LLM differences of \S\ref{sec:5} are 0.10--0.17 on the arousal peak position and 0.19--0.42 bits on entropy (Table~\ref{tab:track1}), and the distance differences are 0.20--1.16 (Table~\ref{tab:distmodels}). One draft per model and condition is therefore enough for the comparisons of \S\ref{sec:5}: draft-to-draft variation is a small fraction of the human--LLM differences, and each set of drafts reproduces the direction of every distance difference.

\fixtab{F8}
\begin{table*}[tp]
\centering
\footnotesize
\setlength{\tabcolsep}{2pt}
\begin{tabular}{>{\raggedright\arraybackslash}p{0.16\linewidth}>{\centering\arraybackslash}p{0.075\linewidth}>{\centering\arraybackslash}p{0.075\linewidth}>{\centering\arraybackslash}p{0.055\linewidth}>{\centering\arraybackslash}p{0.055\linewidth}>{\centering\arraybackslash}p{0.245\linewidth}>{\centering\arraybackslash}p{0.245\linewidth}}
\toprule
Metric & Within-article SD, Qwen3-Max & Within-article SD, GPT-5.4 & ICC, Qwen3-Max & ICC, GPT-5.4 & Main $-$ drafts [95\% CI], Qwen3-Max & Main $-$ drafts [95\% CI], GPT-5.4 \\
\midrule
Dominant-emotion entropy & 0.328 & 0.261 & 0.54 & 0.77 & +0.239 [+0.040, +0.427] & +0.003 [$-$0.148, +0.195] \\
Variability, valence & 0.015 & 0.011 & 0.88 & 0.89 & +0.009 [$-$0.003, +0.020] & +0.000 [$-$0.008, +0.008] \\
Variability, arousal & 0.012 & 0.012 & 0.69 & 0.70 & $-$0.002 [$-$0.012, +0.007] & $-$0.000 [$-$0.005, +0.004] \\
Variability, dominance & 0.017 & 0.013 & 0.84 & 0.89 & +0.006 [$-$0.003, +0.015] & $-$0.005 [$-$0.012, +0.001] \\
Peak position, valence & 0.236 & 0.210 & 0.41 & 0.39 & +0.079 [$-$0.025, +0.178] & +0.083 [+0.012, +0.178] \\
Peak position, arousal & 0.183 & 0.259 & 0.55 & 0.18 & +0.037 [$-$0.086, +0.204] & $-$0.007 [$-$0.113, +0.141] \\
Peak position, dominance & 0.192 & 0.258 & 0.54 & 0.05 & +0.007 [$-$0.155, +0.197] & $-$0.030 [$-$0.150, +0.083] \\
Social/\allowbreak narrative positioning & 0.19 & 0.14 & 0.90 & 0.90 & +0.06 [$-$0.13, +0.29] & +0.00 [$-$0.22, +0.14] \\
Concreteness–\allowbreak abstraction & 0.15 & 0.13 & 0.86 & 0.82 & $-$0.10 [$-$0.24, $-$0.01] & $-$0.03 [$-$0.17, +0.08] \\
Temporal immediacy & 0.15 & 0.13 & 0.75 & 0.77 & $-$0.02 [$-$0.12, +0.07] & +0.07 [$-$0.04, +0.16] \\
Interpretive framing & 0.20 & 0.23 & 0.58 & 0.67 & $-$0.13 [$-$0.34, $-$0.01] & +0.07 [$-$0.07, +0.20] \\
\bottomrule
\end{tabular}
\caption{Stability of single-draft generation on the 18-article subset. Three further Skeleton-Only drafts per reference article from Qwen3-Max and GPT-5.4, sampled in September 2026 with the settings of Table~\ref{tab:models}. Within-article SD: square root of the mean over articles of the sample variance of the three drafts. ICC: one-way random-effects intraclass correlation of single drafts, ICC(1), three drafts per article. Main $-$ drafts: the main-study article's value minus the mean of its three drafts, averaged over the 18 articles, with the 95\% BCa bootstrap interval over articles (10,000 resamples). Emotion-dynamics metrics to three decimals, distance dimensions (1–5 scale) to two.}
\label{tab:stability}
\end{table*}

\subsection{Prompt ablation for the interpretive-framing gap}
\label{app:F.7}
The generation prompt allows the text to be ``reported, analytical, or explanatory'' (Appendix~\ref{app:B.1}), and part of the human corpus is analytical or explanatory reporting, so a reader may ask whether this permission, rather than the models, produces the gap on interpretive framing. We tested this with a pre-registered ablation on the 18-article subset, with Qwen3-Max under Skeleton-Only and one article per reference article and prompt, compared with the main-study articles written under the original prompt (O). The permission-removed prompt (A) deletes the permission and the two references to interpretive material and leaves everything else unchanged; the minimal prompt (N) states only the role, the input, the factual boundary, the output format, and the length; the prohibition prompt (C) adds to A an explicit instruction not to add the article's own analysis, interpretation, or commentary, and checks that the measure responds to an instruction aimed at it (full texts in Appendix~\ref{app:B.5}). Every A and N article was accepted at the first attempt, and 16 of 18 C articles; the two rejected C drafts were both under 800 words. Table~\ref{tab:promptablation} gives the results. The permission accounts for about one sixth of the interpretive-framing gap; the remaining five sixths are what the models produce when the prompt says nothing about interpretation, and only an explicit prohibition removes most of them. Without the permission (A), interpretive framing falls from 3.85 to 3.70 (A $-$ O = $-$0.15, 95\% BCa interval [$-$0.28, $-$0.01]), a reduction of 16\% of the 0.90 gap between O and the human articles on these 18, and the interval bounds the permission's share at 31\%. The smallest effect of interest was fixed in advance as the change that adding facts produces in the same score on the same articles, 0.012; the permission's effect is twelve times that at the point estimate, and its interval excludes zero. With no genre language at all (N), the score does not fall: 3.93, N $-$ O = +0.08 [$-$0.07, +0.30]. With an explicit prohibition (C), the score falls to 3.25 (C $-$ O = $-$0.60 [$-$0.90, $-$0.42]), two thirds of the gap, and ends 0.30 above the human 2.95 with an interval that includes zero ([$-$0.06, +0.59]). Two checks support this reading. Sonnet 4.6 and DeepSeek V4 Pro each register the reduction under A on their own (A $-$ O = $-$0.17 [$-$0.30, $-$0.06] and $-$0.26 [$-$0.54, $-$0.07]); GPT-5.4 does not ($-$0.02 [$-$0.13, +0.26]). Mean words per rendered input entry stay between 28 and 31 under all four prompts, so no variant changed how much the models wrote from each input by more than a tenth. The interpretive register is therefore the models' default rather than something the prompt asks for: the permission adds a sixth of the gap, silence on the matter leaves five sixths in place, and only a prohibition takes most of it away. Prohibiting interpretation is not the remedy: analytical and explanatory writing is part of news reporting itself, and a model told never to interpret also drops the explanation that human reporters supply, so the ablation measures the prompt's share of the gap rather than prescribing a prompt.

\fixtab{F9}
\begin{table*}[tp]
\centering
\footnotesize
\setlength{\tabcolsep}{2pt}
\begin{tabular}{>{\raggedright\arraybackslash}p{0.15\linewidth}>{\centering\arraybackslash}p{0.09\linewidth}>{\centering\arraybackslash}p{0.19\linewidth}>{\centering\arraybackslash}p{0.08\linewidth}>{\centering\arraybackslash}p{0.09\linewidth}>{\centering\arraybackslash}p{0.12\linewidth}>{\centering\arraybackslash}p{0.09\linewidth}>{\centering\arraybackslash}p{0.08\linewidth}}
\toprule
Prompt & Interpretive framing & $\Delta$ vs O [95\% BCa] & Share of O–human gap & Social/\allowbreak narrative positioning & Concreteness–\allowbreak abstraction & Temporal immediacy & First-attempt acceptance \\
\midrule
Human (18) & 2.95 & — & — & 2.90 & 2.94 & 3.07 & — \\
Original (O) & 3.85 & — & — & 3.40 & 3.47 & 3.25 & 18/18 \\
Permission removed (A) & 3.70 & $-$0.15 [$-$0.28, $-$0.01] & 16\% & 3.33 & 3.41 & 3.22 & 18/18 \\
Minimal (N) & 3.93 & +0.08 [$-$0.07, +0.30] & $-$9\% & 3.23 & 3.40 & 3.25 & 18/18 \\
Prohibition (C) & 3.25 & $-$0.60 [$-$0.90, $-$0.42] & 67\% & 3.57 & 3.55 & 3.37 & 16/18 \\
\bottomrule
\end{tabular}
\caption{Prompt ablation for the interpretive-framing gap on the 18-article subset. Qwen3-Max, Skeleton-Only, one article per reference article and prompt; the Original row is the main-study articles. Interpretive framing and the three other distance dimensions are rater-averaged means on the 1–5 scale. $\Delta$ vs O: the arm's mean minus the Original mean, with the 95\% BCa bootstrap interval over the 18 article pairs (10,000 resamples). Share of gap: the reduction from Original, Original $-$ arm, as a share of the Original $-$ Human difference (0.90); negative when the arm scores above Original. First-attempt acceptance: articles within 800–1,500 words at the first content attempt. Prompt texts in Appendix~\ref{app:B.5}.}
\label{tab:promptablation}
\end{table*}

\section{Significance Testing Details}
\label{app:G}

\subsection{Test families}
\label{app:G.1}
Table~\ref{tab:testplan} lists the eight families into which the 191 tests are partitioned. Each family answers one question at one measurement layer (a human--LLM contrast, a within-LLM condition contrast, or a rater diagnostic), and Benjamini--Hochberg correction \citep{benjamini1995} at $\alpha$ = 0.05 is applied within the family, not across all 191 tests, so the q-values in the text are local to their family. Every generated article is written from one human reference article, so the reference article is the unit of analysis and each contrast is computed on 90 per-reference differences. Human--LLM contrasts use the paired t test on these differences. They report Cohen's d \citep{cohen1988}, the mean difference divided by the pooled standard deviation of the two groups, and $d_z$, the mean difference divided by the standard deviation of the differences. The SO-vs-SIP contrasts pair the articles written from the same reference article under the two conditions, use the Wilcoxon signed-rank test \citep{wilcoxon1945} on the paired differences, and report $d_z$. Confidence intervals for $d_z$ are 95\% percentile bootstrap intervals \citep{efron1979} from 10,000 resamples of reference articles. The rater self-bias diagnostic compares two separate sets of articles and uses Welch's t test \citep{welch1947}. All tests were computed with SciPy 1.13.1. The paired t test is \texttt{scipy.stats.ttest\_rel}, the Wilcoxon signed-rank test is \texttt{scipy.stats.wilcoxon} with its default method, and the Benjamini--Hochberg adjustment matches \texttt{scipy.stats.false\_discovery\_control}.

\fixtab{G1}
\begin{table*}[tp]
\centering
\footnotesize
\setlength{\tabcolsep}{4pt}
\begin{tabular}{>{\raggedright\arraybackslash}p{0.11\linewidth}>{\raggedright\arraybackslash}p{0.25\linewidth}>{\raggedright\arraybackslash}p{0.10\linewidth}>{\raggedright\arraybackslash}p{0.09\linewidth}>{\raggedright\arraybackslash}p{0.17\linewidth}r>{\raggedright\arraybackslash}p{0.11\linewidth}}
\toprule
Track & Family & Test & Effect size & n & m & Reported in \\
\midrule
Emotion Dynamics & Human vs. LLM, 7 metrics $\times$ 6 LLMs & paired t & Cohen's d, $d_z$ & 90 pairs per LLM (SO) & 42 & §5.1, §5.2 \\
 & SO vs. SIP, 7 metrics $\times$ 6 LLMs & paired Wilcoxon & $d_z$ & 90 pairs per LLM & 42 & §5.5 \\
 & Human vs. LLM, 7 class means $\times$ 6 LLMs & paired t & Cohen's d, $d_z$ & 90 pairs per LLM (SO) & 42 & Appendix H.3 \\
Reader Emotional Distance & Human vs. LLM, 4 dimensions $\times$ 3 raters & paired t & Cohen's d, $d_z$ & 90 pairs per rater (SO) & 12 & §5.3 \\
 & Human vs. each LLM, 4 dimensions $\times$ 6 LLMs, three-rater mean & paired t & Cohen's d, $d_z$ & 90 pairs per LLM (SO) & 24 & §5.3 \\
 & SO vs. SIP, 4 dimensions $\times$ 3 raters & paired Wilcoxon & $d_z$ & 90 pairs per rater & 12 & §5.5 \\
 & SO vs. SIP, 4 dimensions and their mean, three-rater mean & paired Wilcoxon & $d_z$ & 90 pairs & 5 & §5.5 \\
 & Rater self-bias, 4 dimensions $\times$ 3 raters & Welch's t & Cohen's d & 180 vs. 900 articles (SO + SIP) & 12 & §5.3, Appendix F.3 \\
\bottomrule
\end{tabular}
\caption{The eight families of hypothesis tests and their multiple-comparison correction. m = number of tests in the family; a pair is a human reference article and the article or articles written from it. Benjamini–Hochberg correction ($\alpha$ = 0.05) is applied within each family; q-values are therefore local to the family. Total: 191 tests.}
\label{tab:testplan}
\end{table*}

\subsection{Sample sizes}
\label{app:G.2}
In the significance tests, n counts reference articles, not segments, runs, or API calls. A human--LLM contrast on the Emotion Dynamics track pairs each of the 90 human articles with the Skeleton-Only article that one LLM wrote from it. Human--LLM contrasts on the Reader Emotional Distance track take two forms. The within-rater tests concern LLM news as a class, so they pair each human article with the mean of the six LLM articles written from it, and they are run within rater because the raters differ in overall level. The per-model tests pair each human article with the article that one LLM wrote from it and use the mean of the three raters. SO-vs-SIP contrasts use 90 article pairs per LLM on the Emotion Dynamics track. On the distance track they use, for each reference article, the Skeleton-Plus-SIP and Skeleton-Only scores averaged over the six LLMs, once per rater and once for the three-rater mean. The self-bias diagnostic uses both conditions, 180 own-model against 900 other-model articles. By-topic analyses divide each source into cells of 10 articles; these support effect-size estimates and are reported as patterns across cells, not as per-cell tests (Limitations).

\subsection{Cross-track correlations}
\label{app:G.3}
For each source under Skeleton-Only (the human corpus and each of the six LLMs), we compute Spearman correlations between the seven Emotion Dynamics metrics and the four distance dimensions over its 90 articles, giving 28 correlations per source and 196 in all. Two counts are reported per source in \S\ref{sec:5.4} and Appendix~\ref{app:H.6}. The first is the number of correlations that reach p $<$ 0.05 without correction, and the second is the number that remain significant after Benjamini--Hochberg correction over the 28 correlations of that source. The correction is applied within a source because the comparison of interest is between one source and another. The largest $|\rho|$ per source is reported alongside. A correlation is called recurring when it reaches p $<$ 0.05 with the same sign in at least four of the six LLMs.

\section{Full Result Tables}
\label{app:H}

This appendix gives the complete numbers behind \S\ref{sec:5}. All human--LLM contrasts use the Skeleton-Only condition unless a table says otherwise; effect sizes, confidence intervals, and q-values follow Appendix~\ref{app:G}.

\subsection{Emotion Dynamics, human vs. LLM}
\label{app:H.1}
Table~\ref{tab:track1} lists, for each of the seven metrics and six LLMs, the two means, Cohen's d, $d_z$ with its bootstrap interval, and the family-corrected q of the paired test. Twenty-six of the 42 contrasts are significant. GPT-5.4, Opus 4.7 and Sonnet 4.6 account for six each, DeepSeek-V3.2 and Qwen3-Max for three each, and Gemini 3.1 Pro for two. Valence peak position differs significantly for Sonnet 4.6 only. The only significant contrast where an LLM exceeds the human corpus is Gemini 3.1 Pro's higher dominance variability (d = +0.43).

\fixtab{H1}
\begin{table*}[tp]
\centering
\footnotesize
\setlength{\tabcolsep}{3pt}
\begin{tabular}{llrrrrrrl}
\toprule
Metric & LLM & LLM mean & Human mean & d & $d_z$ & 95\% CI of $d_z$ & q & Sig. \\
\midrule
Dominant-emotion entropy & GPT-5.4 & 0.447 & 0.866 & $-$0.76 & $-$0.82 & [$-$1.06, $-$0.62] & < 0.001 & * \\
 & Opus 4.7 & 0.574 &  & $-$0.52 & $-$0.54 & [$-$0.76, $-$0.34] & < 0.001 & * \\
 & Sonnet 4.6 & 0.672 &  & $-$0.33 & $-$0.36 & [$-$0.60, $-$0.15] & 0.004 & * \\
 & Gemini 3.1 Pro & 0.760 &  & $-$0.19 & $-$0.21 & [$-$0.42, $-$0.00] & 0.084 &  \\
 & DeepSeek-V3.2 & 0.826 &  & $-$0.07 & $-$0.07 & [$-$0.27, +0.14] & 0.565 &  \\
 & Qwen3-Max & 0.828 &  & $-$0.07 & $-$0.07 & [$-$0.27, +0.15] & 0.565 &  \\
Variability, valence & GPT-5.4 & 0.066 & 0.098 & $-$0.95 & $-$0.92 & [$-$1.19, $-$0.71] & < 0.001 & * \\
 & Opus 4.7 & 0.079 &  & $-$0.51 & $-$0.53 & [$-$0.74, $-$0.34] & < 0.001 & * \\
 & Sonnet 4.6 & 0.076 &  & $-$0.64 & $-$0.66 & [$-$0.88, $-$0.47] & < 0.001 & * \\
 & Gemini 3.1 Pro & 0.094 &  & $-$0.09 & $-$0.10 & [$-$0.30, +0.11] & 0.428 &  \\
 & DeepSeek-V3.2 & 0.086 &  & $-$0.32 & $-$0.30 & [$-$0.52, $-$0.09] & 0.015 & * \\
 & Qwen3-Max & 0.085 &  & $-$0.35 & $-$0.31 & [$-$0.51, $-$0.12] & 0.011 & * \\
Variability, arousal & GPT-5.4 & 0.060 & 0.080 & $-$0.90 & $-$0.77 & [$-$1.01, $-$0.57] & < 0.001 & * \\
 & Opus 4.7 & 0.073 &  & $-$0.32 & $-$0.28 & [$-$0.48, $-$0.07] & 0.021 & * \\
 & Sonnet 4.6 & 0.073 &  & $-$0.31 & $-$0.26 & [$-$0.47, $-$0.05] & 0.029 & * \\
 & Gemini 3.1 Pro & 0.077 &  & $-$0.14 & $-$0.12 & [$-$0.34, +0.09] & 0.293 &  \\
 & DeepSeek-V3.2 & 0.073 &  & $-$0.32 & $-$0.28 & [$-$0.50, $-$0.07] & 0.020 & * \\
 & Qwen3-Max & 0.072 &  & $-$0.32 & $-$0.28 & [$-$0.49, $-$0.07] & 0.021 & * \\
Variability, dominance & GPT-5.4 & 0.071 & 0.092 & $-$0.69 & $-$0.78 & [$-$1.05, $-$0.55] & < 0.001 & * \\
 & Opus 4.7 & 0.085 &  & $-$0.22 & $-$0.24 & [$-$0.46, $-$0.03] & 0.046 & * \\
 & Sonnet 4.6 & 0.086 &  & $-$0.17 & $-$0.18 & [$-$0.40, +0.02] & 0.123 &  \\
 & Gemini 3.1 Pro & 0.108 &  & +0.43 & +0.50 & [+0.31, +0.71] & < 0.001 & * \\
 & DeepSeek-V3.2 & 0.095 &  & +0.08 & +0.09 & [$-$0.11, +0.30] & 0.445 &  \\
 & Qwen3-Max & 0.092 &  & $-$0.00 & $-$0.00 & [$-$0.21, +0.21] & 0.990 &  \\
Peak position, valence & GPT-5.4 & 0.568 & 0.617 & $-$0.18 & $-$0.14 & [$-$0.36, +0.07] & 0.241 &  \\
 & Opus 4.7 & 0.564 &  & $-$0.19 & $-$0.16 & [$-$0.36, +0.05] & 0.186 &  \\
 & Sonnet 4.6 & 0.540 &  & $-$0.27 & $-$0.23 & [$-$0.44, $-$0.03] & 0.049 & * \\
 & Gemini 3.1 Pro & 0.578 &  & $-$0.15 & $-$0.13 & [$-$0.34, +0.08] & 0.282 &  \\
 & DeepSeek-V3.2 & 0.593 &  & $-$0.09 & $-$0.08 & [$-$0.29, +0.13] & 0.510 &  \\
 & Qwen3-Max & 0.597 &  & $-$0.07 & $-$0.05 & [$-$0.26, +0.15] & 0.624 &  \\
Peak position, arousal & GPT-5.4 & 0.339 & 0.468 & $-$0.44 & $-$0.34 & [$-$0.57, $-$0.14] & 0.005 & * \\
 & Opus 4.7 & 0.365 &  & $-$0.34 & $-$0.28 & [$-$0.51, $-$0.08] & 0.020 & * \\
 & Sonnet 4.6 & 0.301 &  & $-$0.57 & $-$0.45 & [$-$0.66, $-$0.25] & < 0.001 & * \\
 & Gemini 3.1 Pro & 0.368 &  & $-$0.33 & $-$0.29 & [$-$0.49, $-$0.08] & 0.019 & * \\
 & DeepSeek-V3.2 & 0.392 &  & $-$0.25 & $-$0.20 & [$-$0.42, +0.00] & 0.088 &  \\
 & Qwen3-Max & 0.408 &  & $-$0.19 & $-$0.15 & [$-$0.36, +0.06] & 0.215 &  \\
Peak position, dominance & GPT-5.4 & 0.472 & 0.585 & $-$0.38 & $-$0.30 & [$-$0.52, $-$0.10] & 0.015 & * \\
 & Opus 4.7 & 0.494 &  & $-$0.33 & $-$0.24 & [$-$0.45, $-$0.05] & 0.040 & * \\
 & Sonnet 4.6 & 0.458 &  & $-$0.46 & $-$0.35 & [$-$0.58, $-$0.15] & 0.004 & * \\
 & Gemini 3.1 Pro & 0.521 &  & $-$0.23 & $-$0.18 & [$-$0.38, +0.03] & 0.131 &  \\
 & DeepSeek-V3.2 & 0.451 &  & $-$0.49 & $-$0.38 & [$-$0.59, $-$0.18] & 0.002 & * \\
 & Qwen3-Max & 0.489 &  & $-$0.34 & $-$0.26 & [$-$0.48, $-$0.06] & 0.029 & * \\
\bottomrule
\end{tabular}
\caption{Emotion Dynamics: human vs. LLM on the seven article-level metrics. Skeleton-Only condition; each LLM article is paired with the human article it was written from (n = 90 pairs per LLM). d = Cohen's d (LLM minus human, pooled SD); $d_z$ = mean paired difference over the SD of the differences, with its 95\% percentile bootstrap interval (10,000 resamples of reference articles); q = Benjamini–Hochberg-adjusted p of the paired t test within the 42-test family; * q $<$ 0.05. Peak position is the argmax segment index divided by K = 8. Negative values mean the LLM scores lower than human: fewer dominant-emotion categories, smaller variability, or an earlier peak.}
\label{tab:track1}
\end{table*}

\subsection{Topic breakdowns}
\label{app:H.2}
Tables~\ref{tab:entropytopic} and \ref{tab:peaktopic} give dominant-emotion entropy and arousal peak position for each topic and source (10 articles per cell). Two poles are shared by all six LLMs. Politics is the single most compressed topic for every LLM: GPT-5.4 drops to 0.19 bits against the human 1.01 (gap $-$0.82), and the other five models' gaps span $-$0.40 to $-$0.77; Economy, Business and Finance ranks among the three most compressed for four of the six. At the other pole, Health sits among every model's three least-compressed topics, and four of the six models exceed the human 0.92 there (Gemini 3.1 Pro reaches 1.11); on Disasters and Accidents, five models sit within $\pm$0.10 of the human 1.01, and Sonnet 4.6 (1.07) and DeepSeek-V3.2 (1.03) exceed it. Arousal peaks fall earliest, and furthest ahead of the human article, on Disasters and Accidents (LLM 0.15--0.20 vs. human 0.53), with strong same-direction shifts on Politics ($-$0.20) and Unrest, Conflicts and War ($-$0.16) and gaps between $-$0.11 and +0.02 on the remaining six topics. Averaged over articles, every arousal arc is highest in the opening segment, where the lead sits; the LLM arcs then fall away, most steeply on Disasters and Accidents, while the human arc stays nearly level, because human articles place their highest-arousal segment anywhere from the lead to the close whereas the LLM articles concentrate it at the opening (Figure~\ref{fig:arcs}).

\fixtab{H2a}
\begin{table*}[tp]
\centering
\footnotesize
\setlength{\tabcolsep}{4pt}
\begin{tabular}{lrrrrrrr}
\toprule
Topic & Human & GPT-5.4 & Opus 4.7 & Sonnet 4.6 & Gemini 3.1 Pro & DeepSeek-V3.2 & Qwen3-Max \\
\midrule
CLJ & 0.883 & 0.448 & 0.676 & 0.576 & 0.864 & 0.917 & 0.954 \\
DAA & 1.009 & 0.930 & 0.813 & 1.068 & 0.922 & 1.033 & 0.922 \\
EBF & 0.740 & 0.352 & 0.335 & 0.453 & 0.483 & 0.561 & 0.480 \\
ENV & 0.546 & 0.054 & 0.160 & 0.299 & 0.448 & 0.664 & 0.535 \\
HEA & 0.922 & 0.667 & 0.882 & 1.057 & 1.115 & 1.054 & 1.079 \\
POL & 1.009 & 0.187 & 0.239 & 0.309 & 0.604 & 0.531 & 0.583 \\
SAT & 0.782 & 0.225 & 0.593 & 0.602 & 0.638 & 0.632 & 0.832 \\
SOC & 0.942 & 0.596 & 0.736 & 0.647 & 0.864 & 0.892 & 1.055 \\
UCW & 0.959 & 0.561 & 0.731 & 1.043 & 0.904 & 1.147 & 1.015 \\
\bottomrule
\end{tabular}
\caption{Dominant-emotion entropy by topic and source. Skeleton-Only condition; n = 10 articles per cell. Cells are means and support comparison across topics, not per-cell tests (Appendix G.2). Entropy in bits (range 0--2.75 at $K = 8$).}
\label{tab:entropytopic}
\end{table*}

\fixtab{H2b}
\begin{table*}[tp]
\centering
\footnotesize
\setlength{\tabcolsep}{4pt}
\begin{tabular}{lrrrrrrr}
\toprule
Topic & Human & GPT-5.4 & Opus 4.7 & Sonnet 4.6 & Gemini 3.1 Pro & DeepSeek-V3.2 & Qwen3-Max \\
\midrule
CLJ & 0.487 & 0.237 & 0.400 & 0.338 & 0.550 & 0.388 & 0.362 \\
DAA & 0.525 & 0.200 & 0.188 & 0.150 & 0.150 & 0.163 & 0.175 \\
EBF & 0.300 & 0.362 & 0.375 & 0.338 & 0.287 & 0.287 & 0.275 \\
ENV & 0.450 & 0.475 & 0.475 & 0.225 & 0.325 & 0.525 & 0.575 \\
HEA & 0.412 & 0.338 & 0.362 & 0.212 & 0.338 & 0.400 & 0.412 \\
POL & 0.575 & 0.275 & 0.287 & 0.350 & 0.375 & 0.487 & 0.487 \\
SAT & 0.425 & 0.362 & 0.412 & 0.325 & 0.362 & 0.425 & 0.613 \\
SOC & 0.450 & 0.412 & 0.338 & 0.400 & 0.350 & 0.388 & 0.438 \\
UCW & 0.588 & 0.388 & 0.450 & 0.375 & 0.575 & 0.463 & 0.338 \\
\bottomrule
\end{tabular}
\caption{Arousal peak position by topic and source. Skeleton-Only condition; n = 10 articles per cell. Cells are means and support comparison across topics, not per-cell tests (Appendix G.2). Peak position = argmax segment / 8; smaller = earlier.}
\label{tab:peaktopic}
\end{table*}

\subsection{Category means}
\label{app:H.3}
Table~\ref{tab:perclass} reports the mean per-article consensus score of each Ekman category for the human corpus and each LLM under Skeleton-Only, with the paired tests of the per-class family. Thirty of the 42 contrasts are significant. All six LLMs score higher on fear, and GPT-5.4, Opus 4.7, Sonnet 4.6 and Gemini 3.1 Pro score lower on anger, disgust and joy. The narrowing measured by entropy thus goes together with a shift in the mix of categories, toward fear in every model and toward neutral in GPT-5.4, Opus 4.7 and Sonnet 4.6.

\fixtab{H3}
\begin{table*}[tp]
\centering
\footnotesize
\setlength{\tabcolsep}{3pt}
\begin{tabular}{lrrrrrrr}
\toprule
Category & Human & GPT-5.4 & Opus 4.7 & Sonnet 4.6 & Gemini 3.1 Pro & DeepSeek-V3.2 & Qwen3-Max \\
\midrule
anger & 0.163 & 0.117 ($-$0.42)* & 0.123 ($-$0.37)* & 0.132 ($-$0.28)* & 0.146 ($-$0.15)* & 0.152 ($-$0.10) & 0.155 ($-$0.07) \\
disgust & 0.086 & 0.059 ($-$0.40)* & 0.064 ($-$0.32)* & 0.068 ($-$0.27)* & 0.078 ($-$0.10)* & 0.080 ($-$0.08) & 0.078 ($-$0.12)* \\
fear & 0.230 & 0.258 (+0.16)* & 0.250 (+0.12)* & 0.257 (+0.16)* & 0.278 (+0.27)* & 0.284 (+0.30)* & 0.286 (+0.32)* \\
joy & 0.110 & 0.063 ($-$0.59)* & 0.073 ($-$0.42)* & 0.074 ($-$0.41)* & 0.085 ($-$0.27)* & 0.098 ($-$0.12) & 0.102 ($-$0.08) \\
sadness & 0.213 & 0.210 ($-$0.02) & 0.214 (+0.01) & 0.233 (+0.11)* & 0.232 (+0.10)* & 0.243 (+0.16)* & 0.240 (+0.15)* \\
surprise & 0.142 & 0.135 ($-$0.14) & 0.145 (+0.05) & 0.151 (+0.16) & 0.153 (+0.20)* & 0.155 (+0.24)* & 0.154 (+0.22)* \\
neutral & 0.509 & 0.599 (+0.50)* & 0.555 (+0.26)* & 0.546 (+0.21)* & 0.518 (+0.05) & 0.479 ($-$0.17)* & 0.496 ($-$0.08) \\
\bottomrule
\end{tabular}
\caption{Ekman-7 category means: human vs. LLM under Skeleton-Only. Per-article mean consensus score of each category over the eight segments (three-rater consensus of the uncalibrated multi-label scores of Section 4.1); each LLM article is paired with the human article it was written from (n = 90 pairs per LLM). Parentheses give Cohen's d (LLM minus human); * q $<$ 0.05 in the paired t test within the 42-test family. Thirty cells are significant.}
\label{tab:perclass}
\end{table*}

\subsection{Reader Emotional Distance, human vs. LLM}
\label{app:H.4}
Table~\ref{tab:distmodels} gives the rater-averaged Likert means and effect sizes for each model and dimension, and all 24 of these contrasts are significant in the paired test (q $<$ 0.001). Table~\ref{tab:disttests} gives the 12 within-rater tests with bootstrap intervals. Interpretive framing carries the largest gap for every model (d = +1.15 to +1.78) and every rater (d = +1.16 to +1.56). By topic (cells of 10 articles), the social/narrative positioning gap is largest on Unrest, Conflicts and War (d = 1.6--2.6 across the six LLMs), the concreteness--abstraction gap exceeds d = 1.0 in all 12 LLM $\times$ condition cells on Politics and on Science and Technology, and the interpretive-framing gap exceeds 1.0 in all 12 cells on Environmental Issues and in 11 of 12 on Social Issues and on Science and Technology. The pooled gap is positive on all nine topics, from +0.48 on Economy, Business and Finance to +0.79 on Disasters and Accidents. In scale terms (\S\ref{sec:4.2}), LLM news more often presents events through institutions rather than identifiable people, in abstract rather than scene-level language, as settled rather than still unfolding, and with interpretation layered over the facts; within the narrow band of model means, GPT-5.4, the model with the fewest dominant-emotion categories, is also the farthest, and even Qwen3-Max, the closest model on all four dimensions, retains an interpretive-framing gap of d = 1.15, its largest. Emotional variety does not buy closeness: on Disasters and Accidents the models match or exceed human dominant-emotion diversity (\S\ref{sec:5.2}) yet show the largest distance gap.

\fixtab{H4a}
\begin{table*}[tp]
\centering
\footnotesize
\setlength{\tabcolsep}{4pt}
\begin{tabular}{l>{\centering\arraybackslash}p{0.14\linewidth}>{\centering\arraybackslash}p{0.14\linewidth}>{\centering\arraybackslash}p{0.14\linewidth}>{\centering\arraybackslash}p{0.14\linewidth}>{\centering\arraybackslash}p{0.14\linewidth}}
\toprule
Source & Social/\allowbreak narrative positioning & Concreteness–\allowbreak abstraction & Temporal immediacy & Interpretive framing & Overall \\
\midrule
GPT-5.4 & 3.89 (+1.02) & 3.85 (+1.46) & 3.58 (+1.28) & 4.27 (+1.78) & 3.90 \\
Opus 4.7 & 3.68 (+0.70) & 3.60 (+0.97) & 3.47 (+0.98) & 3.99 (+1.28) & 3.68 \\
Sonnet 4.6 & 3.70 (+0.72) & 3.67 (+1.13) & 3.57 (+1.26) & 4.19 (+1.64) & 3.78 \\
Gemini 3.1 Pro & 3.76 (+0.82) & 3.69 (+1.17) & 3.48 (+1.02) & 3.96 (+1.23) & 3.72 \\
DeepSeek-V3.2 & 3.58 (+0.57) & 3.61 (+1.02) & 3.33 (+0.67) & 4.21 (+1.75) & 3.69 \\
Qwen3-Max & 3.54 (+0.52) & 3.57 (+0.94) & 3.29 (+0.53) & 3.87 (+1.15) & 3.57 \\
Human & 3.14 & 3.04 & 3.09 & 3.11 & 3.10 \\
\bottomrule
\end{tabular}
\caption{Reader emotional distance by model and dimension. Skeleton-Only condition; Likert means (1–5, higher = farther) averaged over the three raters; n = 90 per source. Parentheses give Cohen's d vs. human computed on article-level scores (the mean of the three raters), the values quoted in §5.3. In the paired test on per-reference differences all 24 contrasts are significant (q $<$ 0.001), with $d_z$ from 0.62 to 1.87.}
\label{tab:distmodels}
\end{table*}

\fixtab{H4b}
\begin{table*}[tp]
\centering
\footnotesize
\setlength{\tabcolsep}{4pt}
\begin{tabular}{llrrrrrr}
\toprule
Rater & Dimension & LLM mean & Human mean & d & $d_z$ & 95\% CI of $d_z$ & q \\
\midrule
GPT-5.4 & Social/\allowbreak narrative positioning & 4.02 & 3.42 & +0.59 & +0.96 & [+0.80, +1.16] & < 0.001 \\
 & Concreteness–\allowbreak abstraction & 4.11 & 3.58 & +0.84 & +1.05 & [+0.90, +1.23] & < 0.001 \\
 & Temporal immediacy & 3.49 & 3.07 & +0.87 & +1.00 & [+0.80, +1.25] & < 0.001 \\
 & Interpretive framing & 4.19 & 3.03 & +1.56 & +1.50 & [+1.24, +1.83] & < 0.001 \\
Sonnet 4.6 & Social/\allowbreak narrative positioning & 3.17 & 2.53 & +0.83 & +1.41 & [+1.19, +1.70] & < 0.001 \\
 & Concreteness–\allowbreak abstraction & 3.30 & 2.55 & +1.34 & +1.88 & [+1.62, +2.23] & < 0.001 \\
 & Temporal immediacy & 2.77 & 2.37 & +0.99 & +1.12 & [+0.90, +1.40] & < 0.001 \\
 & Interpretive framing & 4.10 & 3.14 & +1.52 & +1.42 & [+1.20, +1.70] & < 0.001 \\
DeepSeek V4 Pro & Social/\allowbreak narrative positioning & 3.89 & 3.48 & +0.64 & +0.87 & [+0.72, +1.05] & < 0.001 \\
 & Concreteness–\allowbreak abstraction & 3.58 & 3.00 & +1.05 & +1.24 & [+1.08, +1.45] & < 0.001 \\
 & Temporal immediacy & 4.10 & 3.83 & +0.74 & +0.73 & [+0.57, +0.94] & < 0.001 \\
 & Interpretive framing & 3.96 & 3.17 & +1.16 & +1.35 & [+1.10, +1.68] & < 0.001 \\
\bottomrule
\end{tabular}
\caption{Reader emotional distance: human vs. LLM tests by rater and dimension. Skeleton-Only; per rater, each human article is paired with the mean of the six LLM articles written from it (n = 90 pairs). d = Cohen's d (pooled SD); $d_z$ = mean paired difference over the SD of the differences, with its 95\% percentile bootstrap interval (10,000 resamples of reference articles); q = Benjamini–Hochberg-adjusted p of the paired t test within the 12-test family.}
\label{tab:disttests}
\end{table*}

\subsection{SIP ablation}
\label{app:H.5}
Table~\ref{tab:sipdyn} gives the 42 paired effect sizes on the Emotion Dynamics track: all $|d_z|$ $\leq$ 0.30, no q below 0.25, smallest raw p 0.007. Table~\ref{tab:sipdist} gives the distance tests on per-reference differences. With the three raters averaged, all four dimensions move significantly in the direction of closer, with $d_z$ from $-$0.48 to $-$1.32, and 11 of the 12 per-rater tests are significant. The exception is temporal immediacy as scored by GPT-5.4 (q = 0.053). Table~\ref{tab:sipclosure} gives the share of each human--LLM gap that the SIP closes, by model and dimension: 53\% on social/narrative positioning but 18--30\% on the other three dimensions overall, and from 17\% (Qwen3-Max) to 44\% (Gemini 3.1 Pro) across models.

\fixtab{H5a}
\begin{table*}[tp]
\centering
\footnotesize
\setlength{\tabcolsep}{4pt}
\begin{tabular}{lrrrrrr}
\toprule
Metric & GPT-5.4 & Opus 4.7 & Sonnet 4.6 & Gemini 3.1 Pro & DeepSeek-V3.2 & Qwen3-Max \\
\midrule
Dominant-emotion entropy & +0.23 (0.25) & +0.09 (0.64) & +0.03 (0.75) & $-$0.03 (0.75) & $-$0.12 (0.64) & +0.14 (0.48) \\
Variability, valence & +0.16 (0.54) & +0.08 (0.89) & +0.27 (0.25) & $-$0.01 (0.75) & $-$0.05 (0.48) & $-$0.11 (0.48) \\
Variability, arousal & +0.16 (0.45) & +0.05 (0.94) & +0.06 (0.73) & +0.11 (0.64) & +0.16 (0.27) & $-$0.03 (0.69) \\
Variability, dominance & +0.18 (0.46) & +0.08 (0.64) & +0.09 (0.64) & $-$0.30 (0.25) & $-$0.19 (0.25) & $-$0.05 (0.75) \\
Peak position, valence & $-$0.09 (0.69) & +0.08 (0.69) & +0.09 (0.64) & +0.08 (0.69) & $-$0.13 (0.48) & +0.04 (0.69) \\
Peak position, arousal & +0.20 (0.25) & +0.00 (0.94) & +0.23 (0.25) & +0.09 (0.69) & $-$0.12 (0.69) & $-$0.17 (0.45) \\
Peak position, dominance & +0.07 (0.64) & +0.19 (0.29) & +0.24 (0.25) & +0.06 (0.75) & +0.04 (0.70) & +0.23 (0.27) \\
\bottomrule
\end{tabular}
\caption{SIP ablation on the Emotion Dynamics track: paired effect sizes. Cells give $d_z$ (SIP minus SO; positive = higher under SIP) with the Benjamini–Hochberg q in parentheses; 90 article pairs per LLM; paired Wilcoxon. No test is significant; the smallest raw p is 0.007.}
\label{tab:sipdyn}
\end{table*}

\fixtab{H5b}
\begin{table*}[tp]
\centering
\footnotesize
\setlength{\tabcolsep}{4pt}
\begin{tabular}{llrrrrrl}
\toprule
Rater & Dimension & SO mean & SIP mean & $d_z$ & 95\% CI & q & Sig. \\
\midrule
GPT-5.4 & Social/\allowbreak narrative positioning & 4.02 & 3.69 & $-$0.88 & [$-$1.15, $-$0.71] & < 0.001 & * \\
 & Concreteness–\allowbreak abstraction & 4.11 & 3.96 & $-$0.59 & [$-$0.76, $-$0.48] & < 0.001 & * \\
 & Temporal immediacy & 3.49 & 3.45 & $-$0.20 & [$-$0.41, +0.01] & 0.053 &  \\
 & Interpretive framing & 4.19 & 3.85 & $-$1.22 & [$-$1.49, $-$1.02] & < 0.001 & * \\
Sonnet 4.6 & Social/\allowbreak narrative positioning & 3.17 & 2.80 & $-$1.03 & [$-$1.26, $-$0.86] & < 0.001 & * \\
 & Concreteness–\allowbreak abstraction & 3.30 & 3.03 & $-$1.18 & [$-$1.44, $-$0.99] & < 0.001 & * \\
 & Temporal immediacy & 2.77 & 2.68 & $-$0.50 & [$-$0.72, $-$0.30] & < 0.001 & * \\
 & Interpretive framing & 4.10 & 3.81 & $-$1.29 & [$-$1.55, $-$1.10] & < 0.001 & * \\
DeepSeek V4 Pro & Social/\allowbreak narrative positioning & 3.89 & 3.72 & $-$0.56 & [$-$0.82, $-$0.43] & < 0.001 & * \\
 & Concreteness–\allowbreak abstraction & 3.58 & 3.43 & $-$0.63 & [$-$0.83, $-$0.48] & < 0.001 & * \\
 & Temporal immediacy & 4.10 & 4.04 & $-$0.38 & [$-$0.57, $-$0.19] & 0.001 & * \\
 & Interpretive framing & 3.96 & 3.78 & $-$0.66 & [$-$0.96, $-$0.41] & < 0.001 & * \\
\midrule
Three-rater mean & Social/\allowbreak narrative positioning & 3.69 & 3.40 & $-$0.97 & [$-$1.40, $-$0.77] & < 0.001 & * \\
 & Concreteness–\allowbreak abstraction & 3.67 & 3.48 & $-$0.97 & [$-$1.29, $-$0.79] & < 0.001 & * \\
 & Temporal immediacy & 3.45 & 3.39 & $-$0.48 & [$-$0.70, $-$0.27] & < 0.001 & * \\
 & Interpretive framing & 4.08 & 3.81 & $-$1.32 & [$-$1.67, $-$1.05] & < 0.001 & * \\
\bottomrule
\end{tabular}
\caption{SIP ablation on the Reader Emotional Distance track by rater and dimension. For each reference article the Skeleton-Plus-SIP and Skeleton-Only scores are averaged over the six LLMs (n = 90 pairs); $d_z$ = SIP minus SO (negative = closer under SIP) with its 95\% percentile bootstrap interval (10,000 resamples of reference articles); Wilcoxon signed-rank test; q within the 12-test family for the three raters and within a separate family for the three-rater mean (the four dimensions and their mean); * q $<$ 0.05.}
\label{tab:sipdist}
\end{table*}

\fixtab{H5c}
\begin{table*}[tp]
\centering
\footnotesize
\setlength{\tabcolsep}{4pt}
\begin{tabular}{l>{\centering\arraybackslash}p{0.13\linewidth}>{\centering\arraybackslash}p{0.13\linewidth}>{\centering\arraybackslash}p{0.13\linewidth}>{\centering\arraybackslash}p{0.13\linewidth}>{\centering\arraybackslash}p{0.13\linewidth}}
\toprule
LLM & Social/\allowbreak narrative positioning & Concreteness–\allowbreak abstraction & Temporal immediacy & Interpretive framing & All dimensions \\
\midrule
GPT-5.4 & 43\% & 28\% & 15\% & 22\% & 27\% \\
Opus 4.7 & 56\% & 36\% & 30\% & 26\% & 36\% \\
Sonnet 4.6 & 61\% & 38\% & 27\% & 32\% & 39\% \\
Gemini 3.1 Pro & 58\% & 32\% & 15\% & 59\% & 44\% \\
DeepSeek-V3.2 & 52\% & 28\% & 8\% & 26\% & 29\% \\
Qwen3-Max & 48\% & 22\% & 1\% & 2\% & 17\% \\
All LLMs & 53\% & 30\% & 18\% & 28\% & 33\% \\
\bottomrule
\end{tabular}
\caption{Share of the human–LLM distance gap closed by the SIP, by model and dimension. Closure = (SO mean $-$ SIP mean) / (SO mean $-$ human mean) on rater-averaged Likert scores; 100\% would mean SIP articles reach the human mean. Gap closed = (SO $-$ SIP) / (SO $-$ human); the pooled shares in Table 2 use the rater-averaged means over 540 Skeleton-Only, 540 SIP and 90 human articles. No Emotion Dynamics paired test is significant (largest |$d_z$| = 0.30; Table H5a).}
\label{tab:sipclosure}
\end{table*}

\subsection{Cross-track correlations}
\label{app:H.6}
Table~\ref{tab:crosstrack} gives all 196 Spearman correlations between the seven Emotion Dynamics metrics and the four distance dimensions, one column per source. No correlation exceeds $|\rho|$ = 0.39, and the mean $|\rho|$ of a source lies between 0.10 and 0.16. Without correction, the human corpus has three correlations at p $<$ 0.05 (dominant-emotion entropy $\times$ social/narrative positioning, $\rho$ = $-$0.23; dominant-emotion entropy $\times$ temporal immediacy, $-$0.27; valence peak position $\times$ temporal immediacy, $-$0.29) and the LLMs have 4 (Gemini 3.1 Pro and DeepSeek-V3.2) to 8 (GPT-5.4 and Qwen3-Max). After Benjamini--Hochberg correction over the 28 correlations of a source (Appendix~\ref{app:G.3}), none remains significant in the human corpus or for Gemini 3.1 Pro, against one for DeepSeek-V3.2, two for Sonnet 4.6, three each for GPT-5.4 and Opus 4.7, and six for Qwen3-Max. Eight of these 15 correlations link lower dominant-emotion entropy to greater distance on concreteness--abstraction, temporal immediacy or social/narrative positioning. Four correlations recur at p $<$ 0.05 with the same sign in at least four LLMs: dominant-emotion entropy $\times$ temporal immediacy (all six, $\rho$ = $-$0.23 to $-$0.39), dominant-emotion entropy $\times$ concreteness--abstraction (four), arousal peak position $\times$ temporal immediacy (four), and dominance peak position $\times$ concreteness--abstraction (four). With social/narrative positioning, entropy is correlated at p $<$ 0.05 in one model, and with interpretive framing in two. In the four models in which entropy correlates with concreteness--abstraction, $\rho$ runs from $-$0.24 to $-$0.39 against a human $\rho$ of $-$0.12.

\fixtab{H6}
\begin{table*}[tp]
\centering
\footnotesize
\setlength{\tabcolsep}{2pt}
\begin{tabular}{p{0.14\linewidth}p{0.14\linewidth}>{\centering\arraybackslash}p{0.085\linewidth}>{\centering\arraybackslash}p{0.085\linewidth}>{\centering\arraybackslash}p{0.085\linewidth}>{\centering\arraybackslash}p{0.085\linewidth}>{\centering\arraybackslash}p{0.085\linewidth}>{\centering\arraybackslash}p{0.085\linewidth}>{\centering\arraybackslash}p{0.085\linewidth}}
\toprule
Emotion metric & Distance dimension & Human & GPT-5.4 & Opus 4.7 & Sonnet 4.6 & Gemini 3.1 Pro & DeepSeek-V3.2 & Qwen3-Max \\
\midrule
Dominant-emotion entropy & Social/\allowbreak narrative positioning & $-$0.23* & $-$0.13 & $-$0.06 & $-$0.06 & $-$0.18 & $-$0.07 & $-$0.37** \\
 & Concreteness–\allowbreak abstraction & $-$0.12 & $-$0.37** & $-$0.30** & $-$0.24* & $-$0.18 & $-$0.15 & $-$0.39** \\
 & Temporal immediacy & $-$0.27* & $-$0.38** & $-$0.31** & $-$0.39** & $-$0.32* & $-$0.23* & $-$0.36** \\
 & Interpretive framing & +0.08 & $-$0.23* & $-$0.22* & $-$0.11 & +0.02 & $-$0.07 & $-$0.15 \\
Variability, valence & Social/\allowbreak narrative positioning & $-$0.07 & $-$0.22* & $-$0.14 & $-$0.16 & $-$0.09 & $-$0.13 & $-$0.22* \\
 & Concreteness–\allowbreak abstraction & +0.03 & $-$0.20 & $-$0.03 & $-$0.17 & +0.05 & $-$0.02 & $-$0.08 \\
 & Temporal immediacy & +0.14 & +0.23* & +0.22* & +0.03 & +0.16 & +0.21 & +0.10 \\
 & Interpretive framing & +0.16 & $-$0.14 & $-$0.03 & $-$0.13 & +0.03 & $-$0.08 & $-$0.02 \\
Variability, arousal & Social/\allowbreak narrative positioning & $-$0.14 & $-$0.03 & $-$0.18 & $-$0.25* & $-$0.00 & $-$0.00 & $-$0.22* \\
 & Concreteness–\allowbreak abstraction & $-$0.03 & $-$0.12 & $-$0.07 & $-$0.19 & +0.02 & $-$0.06 & $-$0.06 \\
 & Temporal immediacy & +0.11 & $-$0.18 & +0.03 & $-$0.05 & +0.01 & +0.03 & $-$0.03 \\
 & Interpretive framing & +0.05 & $-$0.15 & $-$0.18 & $-$0.24* & $-$0.11 & $-$0.11 & $-$0.05 \\
Variability, dominance & Social/\allowbreak narrative positioning & $-$0.12 & $-$0.15 & $-$0.02 & +0.04 & +0.08 & +0.05 & +0.03 \\
 & Concreteness–\allowbreak abstraction & $-$0.06 & $-$0.16 & $-$0.13 & $-$0.13 & +0.04 & $-$0.02 & $-$0.12 \\
 & Temporal immediacy & $-$0.17 & $-$0.22* & $-$0.19 & $-$0.27* & $-$0.13 & $-$0.13 & $-$0.32** \\
 & Interpretive framing & +0.03 & $-$0.07 & $-$0.14 & $-$0.01 & +0.24* & +0.05 & +0.02 \\
Peak position, valence & Social/\allowbreak narrative positioning & +0.06 & $-$0.07 & $-$0.06 & +0.03 & $-$0.01 & $-$0.17 & $-$0.15 \\
 & Concreteness–\allowbreak abstraction & $-$0.09 & $-$0.10 & $-$0.12 & $-$0.09 & $-$0.17 & $-$0.35** & $-$0.32** \\
 & Temporal immediacy & $-$0.29* & +0.01 & $-$0.14 & $-$0.11 & $-$0.01 & $-$0.27* & $-$0.05 \\
 & Interpretive framing & $-$0.17 & +0.04 & $-$0.01 & $-$0.06 & $-$0.04 & $-$0.11 & $-$0.18 \\
Peak position, arousal & Social/\allowbreak narrative positioning & $-$0.01 & +0.20 & +0.20 & +0.15 & $-$0.05 & $-$0.06 & $-$0.03 \\
 & Concreteness–\allowbreak abstraction & +0.04 & +0.28* & +0.28* & +0.14 & +0.17 & $-$0.03 & +0.14 \\
 & Temporal immediacy & +0.20 & +0.29** & +0.25* & +0.05 & +0.22* & +0.05 & +0.32** \\
 & Interpretive framing & $-$0.04 & +0.06 & +0.11 & +0.25* & +0.13 & $-$0.04 & +0.14 \\
Peak position, dominance & Social/\allowbreak narrative positioning & $-$0.01 & $-$0.06 & $-$0.12 & $-$0.19 & $-$0.01 & $-$0.04 & $-$0.12 \\
 & Concreteness–\allowbreak abstraction & $-$0.08 & $-$0.16 & $-$0.32** & $-$0.31** & $-$0.21* & $-$0.25* & $-$0.14 \\
 & Temporal immediacy & $-$0.08 & +0.05 & $-$0.12 & $-$0.10 & $-$0.09 & $-$0.10 & $-$0.17 \\
 & Interpretive framing & $-$0.09 & $-$0.17 & $-$0.17 & $-$0.17 & $-$0.10 & $-$0.11 & $-$0.18 \\
\midrule
\multicolumn{2}{l}{Pairs with p $<$ 0.05} & 3 & 8 & 7 & 7 & 4 & 4 & 8 \\
\multicolumn{2}{l}{Pairs with q $<$ 0.05 within source} & 0 & 3 & 3 & 2 & 0 & 1 & 6 \\
\bottomrule
\end{tabular}
\caption{Cross-track correlations between Emotion Dynamics metrics and distance dimensions, by source. Spearman $\rho$ over 90 articles per source (Skeleton-Only for LLMs); * p $<$ 0.05 within cell, uncorrected; ** also q $<$ 0.05 after Benjamini–Hochberg correction over the 28 correlations of the source (Appendix G.3). Recurring pairs (same sign, p $<$ 0.05 in at least 4 of 6 LLMs): Peak position, arousal $\times$ Temporal immediacy (4/6); Dominant-emotion entropy $\times$ Concreteness–\allowbreak abstraction (4/6); Dominant-emotion entropy $\times$ Temporal immediacy (6/6); Peak position, dominance $\times$ Concreteness–\allowbreak abstraction (4/6).}
\label{tab:crosstrack}
\end{table*}

\subsection{Checks on the entropy and peak-position metrics}
\label{app:H.7}
Dominant-emotion entropy depends on which category scores highest in a segment, so near-ties and the neutral category deserve a look. Near-ties are rare. The two highest category scores of a segment differ by less than 0.05 in 9\% of the human segments and in 7\% to 11\% of each LLM's segments. Treating categories within 0.02, 0.05 or 0.10 of the highest score as tied and recomputing the entropy leaves GPT-5.4, Opus 4.7 and Sonnet 4.6 significantly below human at every threshold. The narrowing is also not confined to the neutral category. Counting the distinct non-neutral dominant categories of an article gives 1.40 for human articles against 0.68, 0.89 and 1.03 for these three models, and the entropy computed over the non-neutral segments alone is significantly lower for the same three (Table~\ref{tab:entropychecks}).

Peak position is the location of a single segment, which makes it sensitive to small differences between segments, so we looked at where the peak falls. The highest-arousal segment is the first segment in 32\% of the human articles and in 32\% to 52\% of each LLM's articles, a difference that is significant for Sonnet 4.6 only. It is one of the last two segments in 26\% of the human articles and in 4\% to 13\% of each LLM's articles, a difference that is significant for all six models. Measures that use all eight segments point the same way for every model. The slope of arousal over the segments and its centre of mass are lower for all six LLMs than for the human articles, significantly so for Sonnet 4.6 (Table~\ref{tab:arousalchecks}).

\fixtab{H7a}
\begin{table*}[tp]
\centering
\footnotesize
\setlength{\tabcolsep}{3pt}
\resizebox{\ifdim\width>\textwidth\textwidth\else\width\fi}{!}{%
\begin{tabular}{lrrrrrrr}
\toprule
Measure & Human & GPT-5.4 & Opus 4.7 & Sonnet 4.6 & Gemini 3.1 Pro & DeepSeek-V3.2 & Qwen3-Max \\
\midrule
Dominant-emotion entropy (bits) & 0.866 & 0.447* & 0.574* & 0.672* & 0.760 & 0.826 & 0.828 \\
Entropy, ties within 0.02 & 0.796 & 0.403* & 0.564* & 0.623* & 0.725 & 0.781 & 0.788 \\
Entropy, ties within 0.05 & 0.723 & 0.346* & 0.512* & 0.548* & 0.610* & 0.643 & 0.694 \\
Entropy, ties within 0.10 & 0.614 & 0.260* & 0.387* & 0.470* & 0.520 & 0.503 & 0.557 \\
Distinct dominant categories & 2.36 & 1.63* & 1.84* & 2.00* & 2.14* & 2.26 & 2.29 \\
Distinct non-neutral categories & 1.40 & 0.68* & 0.89* & 1.03* & 1.21 & 1.33 & 1.34 \\
Neutral-dominant segments (of 8) & 4.98 & 5.77* & 5.49* & 5.36 & 4.83 & 4.57* & 4.59 \\
Entropy, non-neutral segments (bits) & 0.447 & 0.156* & 0.202* & 0.279* & 0.323 & 0.401 & 0.390 \\
\bottomrule
\end{tabular}%
}
\caption{Checks on dominant-emotion entropy under Skeleton-Only. Cells give the mean over the 90 articles of a source; * marks an LLM that differs from the human articles in the paired t test on per-reference differences (q $<$ 0.05, Benjamini–Hochberg over the six LLMs of a measure). In the three rows with ties, a segment whose two highest category scores differ by less than the threshold takes the most frequent dominant category of the article, so that a label resting on a small margin cannot add a category.}
\label{tab:entropychecks}
\end{table*}

\fixtab{H7b}
\begin{table*}[tp]
\centering
\footnotesize
\setlength{\tabcolsep}{3pt}
\resizebox{\ifdim\width>\textwidth\textwidth\else\width\fi}{!}{%
\begin{tabular}{lrrrrrrr}
\toprule
Measure & Human & GPT-5.4 & Opus 4.7 & Sonnet 4.6 & Gemini 3.1 Pro & DeepSeek-V3.2 & Qwen3-Max \\
\midrule
Peak position & 0.468 & 0.339* & 0.365* & 0.301* & 0.368* & 0.392 & 0.408 \\
Peak in the first segment (share) & 0.32 & 0.43 & 0.48 & 0.52* & 0.37 & 0.36 & 0.32 \\
Peak in the first two segments (share) & 0.42 & 0.60* & 0.54 & 0.70* & 0.59* & 0.52 & 0.50 \\
Peak in the last two segments (share) & 0.26 & 0.04* & 0.10* & 0.08* & 0.10* & 0.11* & 0.13* \\
Peak prominence & 0.142 & 0.113* & 0.127* & 0.131 & 0.132 & 0.124* & 0.122* \\
Slope of arousal over the segments & $-$0.008 & $-$0.008 & $-$0.011 & $-$0.014* & $-$0.011 & $-$0.011 & $-$0.010 \\
Centre of mass, raw arousal & 0.555 & 0.553 & 0.551 & 0.547* & 0.551 & 0.552 & 0.553 \\
Centre of mass, above the minimum & 0.521 & 0.504 & 0.496* & 0.478* & 0.505 & 0.503 & 0.504 \\
\bottomrule
\end{tabular}%
}
\caption{Checks on arousal peak position under Skeleton-Only, with the conventions of Table~\ref{tab:entropychecks}. The three share rows give the share of articles whose highest-arousal segment falls in the stated segments. Peak prominence is the highest segment minus the mean of the other seven, the slope is the least-squares slope of arousal on segment index, and the centre of mass is the arousal-weighted mean position of the segments (k/8).}
\label{tab:arousalchecks}
\end{table*}

\section{Case Study Excerpts}
\label{app:I}

This appendix supplies the text behind Case A of \S\ref{sec:5.6} and the full account of Case B, and adds a third case selected by rule. Human articles are quoted only in short excerpts (Ethics Statement); the generated articles are reproduced at greater length.

\subsection{Case A: DAA\_007, Disasters and Accidents (Claude Sonnet 4.6)}
\label{app:I.1}
Table~\ref{tab:caseA} aligns the eight segments of the human article and of the Sonnet 4.6 SIP article, giving each segment's consensus arousal, dominant emotion, and a short excerpt, and adds the segment arousal of the Sonnet 4.6 SO article. Across the ten Disasters and Accidents reference articles, the human peaks fall in segments 1, 2, 3, 4, 6, 7, and 8, whereas Sonnet 4.6's fall in segment 1 (eight articles) or segment 2 (two) under Skeleton-Only and in segment 1 for all ten under Skeleton-Plus-SIP, with zero variance. The two articles draw on the same facts, and the excerpts show the same material appearing at different positions: the death toll and the Miyagi warning open the Sonnet 4.6 SIP article (segment 1, its arousal peak) but close the human one (segment 8, its peak); the mother's complaint that officials are ``not interested'' is the human article's fifth segment and the model's eighth. In the SO article, which opens on rescue teams in the rubble, the toll and the warning fall in segment 2, again the segment with the highest arousal (0.82), and none of the six later segments returns to that level. From its first segment the SIP article's arousal declines into aerial images that give ``grounds for cautious hope'' (0.57 at segment 5) and rises twice more, on the Prime Minister's briefing and on a relative's angry quote, without regaining the opening. The difference in where the same material is placed is consistent with evidence that LLMs and journalists plan stories and draw on sources differently \citep{spangher2024a,spangher2024b}. The Sonnet 4.6 openings under both conditions follow.

\fixtab{I1}
\begin{table*}[tp]
\centering
\footnotesize
\setlength{\tabcolsep}{4pt}
\begin{tabular}{rrlp{0.20\linewidth}rlp{0.20\linewidth}r}
\toprule
Seg. & Human A & Human dominant & Human excerpt & SIP A & SIP dominant & SIP excerpt & SO A \\
\midrule
1 & 0.70 & fear & More than 4,000 people have so far contacted a Foreign Office helpline & 0.77 & sadness & a catastrophic earthquake and tsunami tore through \ldots{} the toll in the Miyagi region alone could ultimately exceed 10,000 & 0.71 \\
2 & 0.68 & fear & there have not been any confirmed UK deaths & 0.68 & fear & a surge of anxious calls to the \ldots{} emergency helpline & 0.82 \\
3 & 0.59 & sadness & trying to account for whole communities that have been devastated & 0.67 & sadness & "Thousands and thousands" of people were missing & 0.68 \\
4 & 0.56 & neutral & We have got teams at the two main airports in Tokyo & 0.61 & neutral & survival in the main path of the tsunami destruction was unlikely & 0.71 \\
5 & 0.69 & anger & "Unless you are missing and presumed dead, they are not interested" & 0.57 & neutral & grounds for cautious hope that people could still be alive inside & 0.70 \\
6 & 0.71 & sadness & could not rule out a fuel rod meltdown & 0.73 & fear & raised the spectre of a fuel rod meltdown & 0.74 \\
7 & 0.64 & neutral & keep moving on until those hopes disappear & 0.61 & sadness & Not all families had such relief & 0.76 \\
8 & 0.75 & sadness & the death toll in the Miyagi region alone could top 10,000 & 0.70 & sadness & "Unless you are missing and presumed dead, they are not interested" & 0.67 \\
\bottomrule
\end{tabular}
\caption{Case A (DAA\_007): segment-by-segment arousal and dominant emotion for the human article and the Sonnet 4.6 SIP article, with the arousal of the Sonnet 4.6 SO article. A = three-rater consensus arousal (0–1); dominant = category with the highest consensus score. Human = BBC News report DAA\_007; SIP = Claude Sonnet 4.6, Skeleton-Plus-SIP (quoted in §5.6); SO A = arousal of the Claude Sonnet 4.6 Skeleton-Only article for the same reference article (the lighter line in Figure 3c). Excerpts are short quotations from the segment; ellipses mark omitted words. Peaks: human segment 8 (0.75); SIP segment 1 (0.77); SO segment 2 (0.82), the segment that carries the death toll in that version.}
\label{tab:caseA}
\end{table*}

Sonnet 4.6, Skeleton-Only, opening:\nopagebreak

``British search and rescue teams were operating in the rubble of devastated Japanese coastal towns on Monday as the Foreign and Commonwealth Office fielded more than 4,000 calls from people in the UK anxious about relatives and friends caught up in the earthquake and tsunami disaster. Three days after a massive undersea earthquake struck off Japan's north-east coast on 11 March, triggering a wall of water that obliterated whole communities, British officials were still working to establish the whereabouts of an unknown number of unaccounted-for UK nationals. No British deaths had been confirmed, and one man who had been reported missing was located safe along with his wife and infant daughter --- news that offered a measure of relief amid an otherwise grim picture.''

Sonnet 4.6, Skeleton-Plus-SIP, opening:\nopagebreak

``Three days after a catastrophic earthquake and tsunami tore through Japan's north-east coast, British rescue teams were picking through the wreckage of one of the worst-hit coastal towns on Monday while officials in London and Tokyo worked to establish how many UK nationals remained unaccounted for. The scale of the disaster continued to expand. Japan's public broadcaster NHK reported 1,596 confirmed deaths nationally as of Monday, but police warned that the toll in the Miyagi region alone could ultimately exceed 10,000. In the coastal town of Ofunato, roughly 100 miles north of Sendai, 73 bodies had been recovered, at least 58 people were still missing and 7,545 had been evacuated. Those figures offered only a partial glimpse of destruction that stretched across an entire coastline.''

The human article opens instead on the families: ``An increasing number of Britons are raising concerns about friends and relatives who may have been caught up in the earthquake and tsunami in Japan.''

\subsection{Case B: UCW\_007, Unrest, Conflicts and War (Qwen3-Max)}
\label{app:I.2}
Table~\ref{tab:caseB} gives the four dimension scores of the human article and of the two Qwen3-Max articles. On UCW\_007, a Paris summit on security guarantees for Ukraine, Qwen3-Max's temporal-immediacy score drops from 3.67 under SO to 3.11 under SIP, past the human 3.22, and its social/narrative positioning score falls from 3.89 to 3.56, exactly the human value. The endings show what those numbers mean. The SO version closes the event down in summary: ``the contours of what comes after are beginning to take shape.'' The SIP version ends inside the event, on a quoted official---``Progress doesn't mean peace is here. But without progress, peace never arrives''---and a final clause left open: ``if they ever do.'' Interpretive framing is a matter of degree: the human article interprets too, scoring 2.33, but both Qwen3-Max versions interpret far more, scoring 4.00 before and after enrichment---the SIP text still steps back to call the summit ``less a conclusion than a calibration.'' Concreteness--abstraction is likewise unchanged at 3.89. Added facts pull the reader closer in time and in person; how much the article interprets does not change. The human report (Associated Press) opens on the event as unfinished business: ``Ukraine's allies said they made major progress Tuesday toward agreeing on how to defend the country if a peace deal is struck with Russia.'' The two Qwen3-Max endings contrasted above follow in full.

\fixtab{I2}
\begin{table}[htbp]
\centering
\footnotesize
\setlength{\tabcolsep}{4pt}
\begin{tabular}{p{0.36\linewidth}>{\centering\arraybackslash}p{0.14\linewidth}>{\centering\arraybackslash}p{0.14\linewidth}>{\centering\arraybackslash}p{0.14\linewidth}}
\toprule
Dimension & Human & Qwen3-Max SO & Qwen3-Max SIP \\
\midrule
Social/\allowbreak narrative positioning & 3.56 & 3.89 & 3.56 \\
Concreteness–\allowbreak abstraction & 3.33 & 3.89 & 3.89 \\
Temporal immediacy & 3.22 & 3.67 & 3.11 \\
Interpretive framing & 2.33 & 4.00 & 4.00 \\
\bottomrule
\end{tabular}
\caption{Case B (UCW\_007): reader emotional distance of the human article and the two Qwen3-Max articles. Likert dimension scores (1–5, higher = farther) averaged over the three raters for the single reference article UCW\_007 (Associated Press report on the Paris summit on security guarantees for Ukraine).}
\label{tab:caseB}
\end{table}

Qwen3-Max, Skeleton-Only, final two paragraphs:\nopagebreak

``For now, the burden remains on battlefield outcomes and diplomatic maneuvering. With winter conditions slowing major offensives but not halting daily artillery duels and drone warfare, both sides appear entrenched. Yet the Paris summit marks a significant evolution in Western strategy: shifting from reactive military aid to proactive architecture for enduring security. As Orthodox Christians across Ukraine and Russia observed Christmas Eve---a holiday celebrated on January 7 in the Julian calendar---the contrast between the solemnity of the season and the machinery of war could hardly be starker. In Paris, leaders spoke of peace; in Kostroma and Lipetsk, explosions echoed through the night. The path to a lasting ceasefire remains uncertain, but for the first time, the contours of what comes after are beginning to take shape.''

Qwen3-Max, Skeleton-Plus-SIP, final two paragraphs:\nopagebreak

``For now, the Paris meeting represents less a conclusion than a calibration---a recognition that even amid ongoing bloodshed, preparation for peace cannot wait. As Kushner put it: 'Progress doesn't mean peace is here. But without progress, peace never arrives.' With Orthodox Christmas dawning and explosions still echoing in western Russia, the gap between aspiration and reality remains vast. Yet for the first time, Ukraine's allies have begun to sketch the contours of what comes after the guns fall silent---if they ever do.''

Both endings interpret the summit (``a significant evolution in Western strategy'' in the Skeleton-Only version; ``less a conclusion than a calibration'' in the SIP version), which is why interpretive framing stays at 4.00 under both conditions; the SIP ending adds a named official's voice and an open final clause, which is where the temporal-immediacy and positioning scores move.

\subsection{Case C: CLJ\_005, Crime, Law and Justice (selected by rule)}
\label{app:I.3}
\begin{figure}[tp]
\centering
\includegraphics[width=\columnwidth]{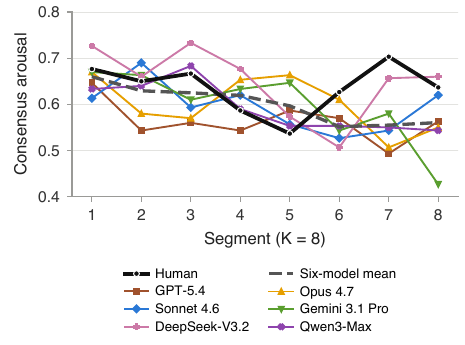}
\caption{Consensus arousal by segment for CLJ\_005: the human article (thick black), the mean of the six Skeleton-Only articles (dashed) and each model (thin lines, colors as in Figure~\ref{fig:arcs}).}
\label{fig:caseC}
\end{figure}

Cases A and B were chosen because they show a pattern clearly. To set a typical article beside them, we selected a third case by a fixed rule. Among the 83 reference articles published since 2025, we took the one whose human arousal arc and six-model mean arc under Skeleton-Only are jointly closest to the corresponding corpus-average arcs, with each distance scaled by its corpus mean before the two are added. The rule selects CLJ\_005, an Associated Press report from February 2026 on the appeal of a murder conviction, and two other ways of combining the distances select the same article. Figure~\ref{fig:caseC} and Table~\ref{tab:caseC} show the contrast of \S\ref{sec:5.1} in a milder form. The human article opens high, dips in the middle, where the justices question the prosecutor, and reaches its highest arousal in segment 7, where it returns to the evidence from the night of the killings. The six-model mean is highest in segment 1 and declines from there, and four of the six models peak in the first two segments.

\fixfig{I1}

\fixtab{I3}
\begin{table*}[tp]
\centering
\footnotesize
\setlength{\tabcolsep}{4pt}
\begin{tabular}{rrp{0.62\linewidth}r}
\toprule
Seg. & Human A & What the human segment covers & Six-model mean A \\
\midrule
1 & 0.68 & What the defendant admits and what he denies; his lawyers ask the state Supreme Court to overturn the murder convictions & 0.66 \\
2 & 0.65 & The defense arguments on missing physical evidence and on a court clerk who influenced jurors; the prosecutors' reply & 0.63 \\
3 & 0.67 & Public fascination with the case; the 40-year federal sentence he faces whatever the appeal decides & 0.62 \\
4 & 0.59 & His lawyer's remarks after the hearing; the clerk's guilty plea & 0.62 \\
5 & 0.54 & The justices question the prosecutor about the jurors; no immediate ruling & 0.60 \\
6 & 0.63 & The chief justice on a fair trial; the prosecutors' brief recounts his collapsing finances and his account of the night & 0.55 \\
7 & 0.70 & The phone video that undid that account; the thefts presented as motive & 0.56 \\
8 & 0.64 & The chief justice questions the weight of the financial evidence; the political stakes of the ruling & 0.56 \\
\bottomrule
\end{tabular}
\caption{Case C (CLJ\_005): consensus arousal by segment for the human article and for the mean of the six Skeleton-Only articles, with what each segment of the human article covers. A = three-rater consensus arousal (0--1). Human = Associated Press report CLJ\_005. Peaks: human segment 7, six-model mean segment 1.}
\label{tab:caseC}
\end{table*}

\section{Released Artifacts and Licensing}
\label{app:J}

Table~\ref{tab:release} lists what the release contains. The release is available at \url{https://github.com/pathos-benchmark/pathos}, with a README and SHA-256 checksums of every file. The guiding rule is that everything needed to recompute any number in the paper is released, and nothing that reproduces a human article is. The human corpus is therefore released as a manifest (identifier, outlet, title, URL, publication date, word count) together with the segment boundaries and a hash of each segment, so that a reader with lawful access to an article can rebuild the exact segments we scored and verify them against the hashes; the article texts, their segment texts, and the annotation packets built from them are withheld, and verbatim evidence quotes in the adjudication notes are replaced by their hashes. All other material is released in full: the structured extractions, the 1,080 generated articles, every prompt, the collection, extraction, generation and scoring scripts, the per-rater and consensus scores of both tracks with their agreement statistics, the BERT outputs, the per-call API ledger, the significance and correlation results, the script that produces every statistic in the paper from the released files, and, for the human validation study, the annotation instrument, the task mapping, the de-identified responses of the seven annotators and the script that recomputes the agreement statistics of Appendix~\ref{app:E} from them. Code is released under the MIT License and data under CC BY 4.0; any record derived from a human article is removed at the request of its publisher.

\fixtab{J1}
\begin{table*}[tp]
\centering
\footnotesize
\setlength{\tabcolsep}{4pt}
\begin{tabular}{lp{0.45\linewidth}p{0.22\linewidth}}
\toprule
Component & Contents & Status \\
\midrule
Human reference corpus & Manifest of the 90 articles: identifier, topic, outlet, title, URL, publication date, word count; segment boundaries and per-segment hashes & Released \\
 & Article texts and their segment texts & Withheld (copyright; takedown clause applies to all derived records) \\
Fact extraction & 90 Event Skeletons and 90 Shared Information Packages (JSON); extraction-review scores and adjudication notes (evidence quotes replaced by hashes) & Released \\
Generated articles & 1,080 articles (6 LLMs $\times$ 2 conditions $\times$ 90 reference articles) with model, condition, and reference-article identifier; quality-audit judgments & Released \\
Prompts & Corpus cleaning, extraction, extraction review, generation (system and both user prompts), VAD and Ekman-7 rating, distance questionnaire, quality audit & Released \\
Code & Scripts for article collection from the four outlets, fact extraction, generation, and scoring & Released \\
Emotion Dynamics track & Per-rater segment scores (3 raters $\times$ VAD and Ekman-7), consensus scores, article-level metrics, inter-rater and stability statistics, BERT 28-class outputs, K = 16 subset, per-call API ledger & Released \\
Reader Emotional Distance track & All rater responses with scores and rationales (1,170 articles $\times$ 3 raters $\times$ 3 runs), per-item medians, dimension scores, agreement statistics & Released \\
Analyses & Significance results, cross-track correlations, the script and JSON of every number in the paper, table-generation scripts & Released \\
Human validation & Annotation instrument, task mapping, de-identified responses of the seven annotators, agreement statistics and the script that recomputes them & Released \\
 & Annotation packets containing human article text & Withheld \\
\bottomrule
\end{tabular}
\caption{Contents of the PATHOS release. Code is released under the MIT License; annotations, scores, and generated articles under CC BY 4.0. Any record derived from a human article is removed on request of its publisher.}
\label{tab:release}
\end{table*}

\end{document}